\documentclass{article} 
\usepackage{iclr2027_conference,times}

\usepackage{amsmath,amsfonts,bm}

\def\eqref#1{equation~\ref{#1}}

\def\1{\bm{1}}

\DeclareMathAlphabet{\mathsfit}{\encodingdefault}{\sfdefault}{m}{sl}
\SetMathAlphabet{\mathsfit}{bold}{\encodingdefault}{\sfdefault}{bx}{n}

\usepackage{url}
\usepackage{booktabs}
\usepackage{multirow}
\usepackage{enumitem}
\usepackage{tcolorbox}
\usepackage{wrapfig}
\usepackage{needspace}
\usepackage{placeins}

\usepackage{graphicx}
\usepackage{booktabs}
\usepackage{amssymb}
\usepackage{tabularx}
\usepackage{array}
\usepackage{booktabs}
\usepackage{array}
\usepackage{graphicx}
\usepackage{multirow}
\usepackage[table]{xcolor}

\usepackage{amsmath,amssymb,amsfonts}
\usepackage{longtable}
\usepackage{booktabs}
\usepackage{bm}
\usepackage{xcolor}
\usepackage[hidelinks]{hyperref}
\usepackage{subcaption}
\usepackage{makecell}

\usepackage{algorithm}
\usepackage{algpseudocode}

\usepackage{wrapfig}

\usepackage{siunitx}

\newcommand{\bx}{\bm{x}}
\newcommand{\bv}{\bm{v}}

\newcommand{\complexa}{Proteína-Complexa}
\newcommand{\sarp}[1]{SARP}
\newcommand{\bmu}{\boldsymbol{\mu}}
\newcommand{\bs}{\boldsymbol{s}}

\usepackage{xcolor}
\newcommand{\rev}[1]{\textcolor{black}{#1}}

\definecolor{tablegray}{gray}{0.9}

\definecolor{boxcolor}{rgb}{0.5,0.5,0.8}
\newtcolorbox[auto counter, number within=section]{promptbox}[3][]{%
    colback=white,
    colframe=boxcolor,
    title=Box~\thetcbcounter: #2,
    label={#3},
    arc=2mm,
    boxrule=1pt,
    fontupper=\ttfamily\small,
    #1
}

\usepackage{tcolorbox}
\tcbuselibrary{breakable}

\usepackage{booktabs}
\usepackage{caption}
\usepackage{graphicx}

\newtcolorbox{reviewerresponse}[1]{
    breakable,
    colback=gray!3,
    colframe=gray!50,
    boxrule=0.5pt,
    arc=0mm,
    left=8pt,
    right=8pt,
    top=8pt,
    bottom=8pt,
    before upper={\textbf{#1}\par\smallskip}
}

\title{Online Search-Augmented Reinforcement Post-Training for All-Atom Protein Design}

\author{%
\makebox[\dimexpr\textwidth-2\tabcolsep\relax][c]{%
\begin{tabular}{@{}c@{}}
\\[0.6em]
\textbf{Yanjing Li}$^{1,2}$,
\textbf{Shayaan Uddin}$^{1,2}$,
\textbf{Kieran Didi}$^{2,3,4,*}$,
\textbf{Maxwell W. Kazman}$^{1,2,*}$ \\
\textbf{Nathaniel Corley}$^{1,2,*}$,
\textbf{Rafael I. Brent}$^{1,2,*}$,
\textbf{Rohith Krishna}$^{1,2}$,
\textbf{Fanglei Xue}$^{2,5}$ \\
\textbf{Hanqi Feng}$^{6}$,
\textbf{David Baker}$^{1,2}$ \\[0.6em]
{\small\normalfont
$^{1}$University of Washington \quad
$^{2}$Institute for Protein Design, University of Washington} \\
{\small\normalfont
$^{3}$NVIDIA \quad
$^{4}$University of Oxford \quad
$^{5}$University of Technology Sydney} \\
{\small\normalfont
$^{6}$Carnegie Mellon University} \\[0.3em]
{\footnotesize\normalfont
$^{*}$Equal contribution; listed in alphabetical order by first name.}
\end{tabular}%
}%
}

\iclrfinalcopy 
\begin{document}

\maketitle
\addtocontents{toc}{\protect\setcounter{tocdepth}{-1}}

\begin{abstract}
Improving pretrained all-atom protein generators toward downstream biophysical objectives remains challenging. Reinforcement-based post-training can adapt the generator but is expensive for long denoising trajectories, while inference-time search improves candidate quality without updating the model. We introduce Search-Augmented Reinforcement Post-Training (SARP), which combines trajectory-free endpoint-based reinforcement with temporary supervision on high-reward endpoints discovered through reward-guided search. Across small-molecule binder, enzyme-design, and \rev{DNA-binder design tasks}, SARP improves design quality under standard sampling. In small-molecule binder design, SARP decreases binding energy by up to 14.6 REU and RF3 min-iPAE by up to 2.2 \AA{} relative to the pretrained model in the standard benchmark and also generalizes to five more held-out ligand targets. Across five enzyme targets, SARP produces 42.2 unique successes per 100 designs, compared with 11.2 for the pretrained model and 35.6 for DGPO. \rev{On three held-out DNA-binding targets, SARP achieves the best average min-iPAE, DNA-aligned backbone RMSD threshold pass rate, and ipTM, increasing the unique pass rate to 8.33\%, compared with 3.33\% for the pretrained model and 6\% for DGPO.} Independent AlphaFold3 cross-evaluation supports the original design-task improvements. Gradient analysis reveals increasing conflict between search supervision and reinforcement, motivating adaptive supervision schedules. Overall, SARP provides an effective post-training framework for all-atom protein generation without additional inference-time search.
\end{abstract}

\section{Introduction}

Designing de novo proteins that satisfy functional and structural constraints remains a central challenge in protein engineering~\citep{yang2026past}. Recent all-atom generative models, including RFDiffusion3~\citep{butcher2025novo}, BoltzGen~\citep{stark2025boltzgen}, and \complexa{}~\citep{didi2026scaling}, can generate realistic protein structures and molecular complexes, yet designs with favorable binding, confident refolding, or precise active-site geometry remain rare under standard sampling. As a result, practical pipelines still rely heavily on generate-and-filter workflows that score large candidate pools using structural, confidence-based, or energy-based metrics~\citep{watson2023novo,butcher2025novo,stark2025boltzgen}. Improving the yield of high-quality samples directly from the generator is therefore important, but methods for post-training pretrained protein design models toward downstream biophysical objectives remain comparatively underexplored.

Reinforcement learning (RL) provides a natural mechanism for shifting generative models toward task-specific objectives and has been widely applied to protein sequence generation for fitness and functional optimization~\citep{subramanian2024reinforcement,wang2025proteinzero,xue2025improving}. In contrast, online post-training of 3D protein structural diffusion and flow models remains relatively underexplored, with PocketX~\citep{fan2025pocketx} as one recent example. Group-relative methods such as GRPO are attractive for conditional protein design because they compare samples under the same condition without requiring a separate value model~\citep{shao2024deepseekmath}. Recent work extends group-relative optimization to diffusion and flow generators~\citep{liu2026flow,xue2025dancegrpo} by treating denoising as a sequential decision process~\citep{mcallister2026finite}, but trajectory-based optimization like GRPO is costly for long-horizon all-atom generation (e.g. \complexa{} uses a 400 denoising step by default) and may provide weak learning signals when on-policy groups contain few high-quality samples.

Inference-time search provides a complementary way to obtain high-reward designs. For example, \complexa{} uses beam search to expand stochastic denoising continuations, score completed candidates with downstream metrics, and retain the most promising branches~\citep{didi2026scaling}. This can substantially improve the quality of the final candidate set compared with standard independent sampling, especially on hard targets. However, search acts only at inference time and leaves the underlying generator unchanged. The structures it discovers therefore remain one-off outputs rather than improvements to the model itself, so similar benefits require repeating the same search procedure and paying the associated computational cost for future generations.


These limitations suggest an endpoint-centric way to combine reinforcement and search. Completed structures provide a common interface for both objectives: on-policy rollout endpoints support trajectory-free group-relative reinforcement, avoiding backpropagation through the original long sampling trajectory, and high-reward structures discovered by search can serve as additional direct flow-matching targets. This allows improvements found through search to be distilled into the generator rather than remaining one-off inference-time gains. Reusing reward-selected samples as supervision is closely related to established policy-improvement and self-training approaches~\citep{silver2017mastering,anthony2017thinking,gulcehre2023reinforced,dong2023raft}.

\textbf{Our contributions.}
We introduce \textit{\textbf{Search-Augmented Reinforcement Post-Training (SARP)}}, an endpoint-centric approach for post-training long-horizon all-atom protein generators (Figure~\ref{fig:sarp_overview}). More specifically, we include (1) Trajectory-free reinforcement for coupled all-atom flows. We formulate endpoint-based DGPO~\citep{luo2025reinforcing} for a \complexa{}--style generator with coupled explicit $C_{\alpha}$ and non-$C_{\alpha}$ latent flows, avoiding full-trajectory storage and per-step importance ratios over the 400-step sampler. (2) Search-augmented endpoint supervision with controlled source and schedule. We jointly optimize DGPO with temporary supervision on reward-guided search endpoints, isolating the mechanism against two controls: a dose-matched variant that distills the best on-policy endpoints, and DGPO with a doubled rollout group. (3) Optimization analysis of this protein post-training. We show that search supervision and on-policy reinforcement pull in increasingly different directions as training proceeds, and that the two coupled flows receive asymmetric optimization pressure. These dynamics explain why the strength and duration of supervision matter, and motivate adaptive rather than fixed schedules for future studies.

{
\setlength{\textfloatsep}{1pt}
\begin{figure*}[t]
    \centering
    \includegraphics[width=\textwidth]{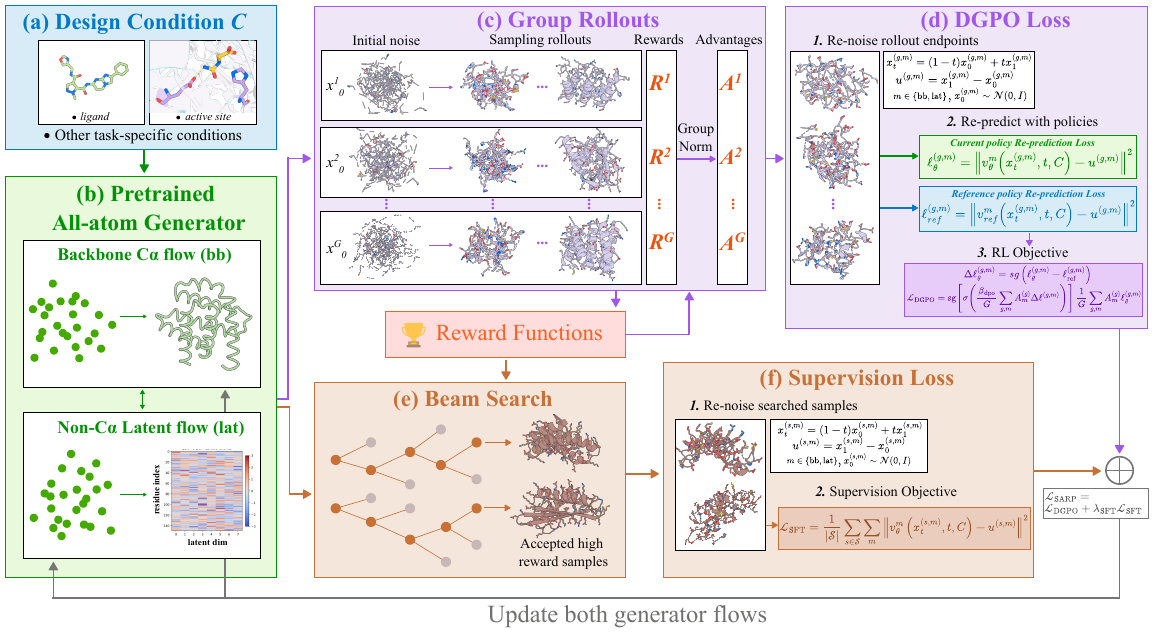}
    \caption{
    Overview of Search-Augmented Reinforcement Post-Training (SARP). On-policy rollouts are scored to form group-relative DGPO updates and reward-guided search provides additional high-reward endpoints for temporary supervised flow matching. Both objectives update the coupled backbone and latent flows.
    }
    \label{fig:sarp_overview}
    \vspace{-10pt}
\end{figure*}
}


Across \rev{three molecular} design settings, SARP substantially improves design quality under standard sampling for the partially latent protein design model. In small-molecule binder design, SARP improves binding energy by up to 14.6 REU and RF3 min-iPAE by up to 2.2 \AA{}. Across five enzyme targets, SARP yields 42.2 unique successful clusters per 100 designs, compared with 11.2 for the pretrained model and 35.6 for DGPO. 
\rev{On three held-out DNA-binding targets, SARP achieves the best average min-iPAE, DNA-aligned backbone RMSD threshold pass rate, and ipTM, improving the average unique pass rate to 8.33\%, compared with 3.33\% for the pretrained model and 6\% for DGPO.} Gradient analysis further reveals distinct optimization roles of reinforcement and endpoint supervision across the coupled backbone and latent flows.

\textbf{Related Work.}
We briefly review the most closely related work here and provide a more detailed discussion in Appendix~\ref{app:related_work}. Generative protein design has progressed from backbone generation~\citep{watson2023novo,ahern2026atom} to all-atom modeling of protein structures and molecular interactions~\citep{butcher2025novo,stark2025boltzgen,didi2026scaling}. Post-training for protein generation has primarily focused on discrete sequence and inverse-folding models~\citep{subramanian2024reinforcement,wang2025proteinzero,xue2025improving}\rev{~\citep{su2026iterative}}. Recent work has extended post-training to diffusion and flow generators through group-relative optimization~\citep{xue2025dancegrpo,liu2026flow,luo2025reinforcing}\rev{~\citep{zheng2026diffusionnft}} and reward-guided fine-tuning and distillation using high-reward samples and \rev{intermediate diffusion states}~\citep{fan2025online}\rev{~\citep{anil2026fine}}. In protein structure generation, PocketX provides one recent example of ligand-conditioned preference optimization~\citep{fan2025pocketx}. In parallel, inference-time search can improve generation quality through additional sampling and selection~\citep{didi2026scaling}, and related work in game playing and language-model alignment has explored distilling search- or reward-selected samples back into the policy~\citep{silver2017mastering,anthony2017thinking,gulcehre2023reinforced,dong2023raft,sessa2025bond}.

\section{Preliminaries}
\label{sec:preliminary}

\textbf{Flow matching.}
Flow Matching (FM) learns a time-dependent velocity field that transports samples from a simple prior to the data distribution~\citep{lipman2022flow,liu2022flow}. Given a clean sample $\mathbf{x}_1\sim q(\mathbf{x}_1)$ and Gaussian noise $\mathbf{x}_0\sim\mathcal{N}(0,I)$, we use the linear path $\mathbf{x}_t=(1-t)\mathbf{x}_0+t\mathbf{x}_1$ for $t\in[0,1]$, with target velocity $\mathbf{u}=\mathbf{x}_1-\mathbf{x}_0$. The velocity model is trained by
$
    \mathcal{L}_{\mathrm{FM}}(\theta)
    =
    \mathbb{E}_{t,\mathbf{x}_0,\mathbf{x}_1}
    \left[
    \left\|
    \mathbf{v}_{\theta}(\mathbf{x}_t,t)-\mathbf{u}
    \right\|^2
    \right].
$
Generation starts from $\mathbf{x}_0$ and integrates the learned velocity field from $t=0$ to $t=1$. Latent flow matching applies the same construction to an autoencoder latent $\mathbf{z}_1=E(\mathbf{x}_1)$, which is decoded back to the data space after generation~\citep{dao2023flow}.

\textbf{Coupled explicit--latent protein generation.}
We apply the post-training framework to the latest \complexa{}-style base model~\citep{didi2026scaling}, which represents a protein of length $L$ as $\mathbf{x}=(\mathbf{x}^{\mathrm{bb}},\mathbf{x}^{\mathrm{lat}})$, where $\mathbf{x}^{\mathrm{bb}}\in\mathbb{R}^{L\times 3}$ contains explicit $C_{\alpha}$ coordinates and $\mathbf{x}^{\mathrm{lat}}\in\mathbb{R}^{L\times d_z}$ contains per-residue latents encoding residue identity and the remaining non-$C_{\alpha}$ atomic geometry. A frozen decoder maps the coupled representation to a full all-atom protein. For modality $m\in\{\mathrm{bb},\mathrm{lat}\}$, $\mathbf{x}_0^m$ denotes Gaussian noise, $\mathbf{x}_1^m$ the clean endpoint, $\mathbf{x}_t^m=(1-t)\mathbf{x}_0^m+t\mathbf{x}_1^m$ the intermediate state, and $\mathbf{u}^m=\mathbf{x}_1^m-\mathbf{x}_0^m$ the target velocity. A shared network jointly predicts $\mathbf{v}^{\mathrm{bb}}_{\theta}$ and $\mathbf{v}^{\mathrm{lat}}_{\theta}$ from the coupled state, time $t$, and task condition $C$. Additional details are provided in Appendix~\ref{app:complexa_background}.

\textbf{Group-relative optimization.}
Given a condition $C$, the policy generates a group of rollouts $\{\mathbf{x}^{(g)}_1\}_{g=1}^{G}\sim\pi_{\theta}(\cdot\mid C)$, where $g$ indexes rollout-group members. Each sample receives reward $R^{(g)}=R(\mathbf{x}^{(g)}_1,C)$. Group-relative methods normalize rewards within the group~\citep{shao2024deepseekmath}:
$
    A^{(g)}
    =
    \frac{R^{(g)}-\mu_R}{\sigma_R+\epsilon},
    \qquad
    \mu_R
    =
    \frac{1}{G}
    \sum_{j=1}^{G}
    R^{(j)},
$
where $\sigma_R$ is the within-group reward standard deviation and $\epsilon$ is a small numerical-stability constant. This provides a condition-specific preference signal and avoids direct comparison across design targets with different reward scales.

\section{Method}
\label{sec:method}

We introduce \textbf{Search-Augmented Reinforcement Post-Training} (\sarp{}), an endpoint-centric framework for post-training the coupled backbone and latent flows for all-atom protein design. Given a design condition $\mathcal C$, SARP samples an on-policy rollout group, forms group-relative advantages from task rewards, and applies Direct Group Preference Optimization (DGPO)~\citep{luo2025reinforcing} to freshly re-noised rollout endpoints relative to a moving reference policy. Selected high-reward endpoints are additionally used as direct flow-matching targets. SARP constructs these high-reward targets through reward-guided beam search, and we study a matched rollout-derived variant that instead reuses high-reward endpoints from the on-policy group. Search-derived supervision is active only during an initial phase, after which optimization continues with on-policy DGPO alone. Figure~\ref{fig:sarp_overview} summarizes the framework, with details in Appendix~\ref{app:method_details}.

\subsection{Endpoint-Based Reinforcement Learning}
\label{sec:protein_rl}
We adapt DGPO~\citep{luo2025reinforcing} to the coupled explicit--latent protein representation by treating each final generated structure as an endpoint preference target. The endpoint is freshly re-noised to an intermediate flow-matching state, and the current policy is compared with a reference policy according to their denoising losses on that state. Consequently, the update does not require the original rollout trajectory, per-step importance ratios, or backpropagation through the sampling procedure.

\subsubsection{Stochastic Group Rollouts}
\label{sec:group_rollout}

At each optimization step, we sample a design condition $\mathcal C$ and generate a group of $G$ structures:
$
\left\{\mathbf{x}_1^{(g)}\right\}_{g=1}^{G}
\sim
\pi_\theta(\cdot\mid\mathcal C).
\label{eq:rollout_group}
$
All group members share the same condition but are initialized from independent noise and sampled with the stochastic \complexa{} sampler, which yields better post-training performance than deterministic ODE rollouts in our experiments.

\subsubsection{Reward and Group-Advantage Construction}
\label{sec:reward_advantage}

Each structure is evaluated using task-specific rewards and shared structural safeguards. Full definitions and thresholds are given in Section~\ref{sec:experiment} and Appendix~\ref{app:reward}.

Let $r_k^{(g)}$ denote reward component $k$ for rollout $g$. We first standardize each component within the ordinary rollout group:
\begin{equation}
    \widehat z_k^{(g)}
    =
    \frac{
        r_k^{(g)}-\mu_k
    }{
        \sigma_k+\epsilon
    },
    \qquad
    \mu_k
    =
    \frac{1}{G}
    \sum_{j=1}^{G}r_k^{(j)}.
    \label{eq:reward_normalization}
\end{equation}

The normalized rewards are combined and the scale-normalized structural-validity penalty $p^{(g)}$ is subtracted. We then standardize the combined score within the rollout group, clip extreme values for numerical stability, and re-center the clipped advantages to preserve the zero-mean group-relative weighting:
\begin{equation}
\label{eq:group_advantage}
    \widetilde S^{(g)}
    =
    \sum_k w_k\widehat z_k^{(g)}
    -
    \frac{
        p^{(g)}
    }{
        \sigma_p+\epsilon
    }.
    \qquad
    A^{(g)}
    =
    \operatorname{recenter}
    \left[
    \operatorname{clip}
    \left(
    \frac{
        \widetilde S^{(g)}-\mu_{\widetilde S}
    }{
        \sigma_{\widetilde S}+\epsilon
    },
    -A_{\max},
    A_{\max}
    \right)
    \right].
\end{equation}

Following DanceGRPO~\citep{xue2025dancegrpo}, we standardize individual reward components before aggregation. We then standardize, clip, and recenter the combined score within each rollout group. Although the implementation supports distinct modality-specific advantages, our rewards are defined on the jointly decoded all-atom structure, so we use $A_{\mathrm{bb}}^{(g)}=A_{\mathrm{lat}}^{(g)}=A^{(g)}$ in all reported experiments.

\subsubsection{DGPO for Coupled Protein Flows}
\label{sec:dgpo}
For rollout $g$ and modality $m\in\{\mathrm{bb},\mathrm{lat}\}$, let $\mathbf{x}_1^{(g,m)}$ denote the generated endpoint. We sample $t\sim\mathcal U[0.1,1.0)$ and construct a fresh prior state $\mathbf{x}_0^{(m)}$ in each modality space. For a fixed time and modality, the same prior state is shared across rollout-group members:
\begin{equation}
\mathbf{x}_t^{(g,m)}
=
(1-t)\mathbf{x}_0^{(m)}
+
t\mathbf{x}_1^{(g,m)},
\qquad
\mathbf{u}^{(g,m)}
=
\mathbf{x}_1^{(g,m)}
-
\mathbf{x}_0^{(m)}.
\label{eq:dgpo_renoise}
\end{equation}

We denote the complete coupled state by $\mathbf{x}_t^{(g)}=(\mathbf{x}_t^{(g,\mathrm{bb})},\mathbf{x}_t^{(g,\mathrm{lat})})$. Sharing the fresh corruption across group members reduces variation caused by re-noising and provides a more controlled comparison among rollout endpoints.

For each modality, the masked online and reference denoising losses are
\begin{equation}
\ell_{\theta}^{(g,m)}
=
\left\|
\mathbf{v}_{\theta}^{m}
\left(
\mathbf{x}_t^{(g)},t,\mathcal C
\right)
-
\mathbf{u}^{(g,m)}
\right\|_{\mathrm{mask},m}^{2},
\qquad
\ell_{\mathrm{ref}}^{(g,m)}
=
\left\|
\mathbf{v}_{\theta_{\mathrm{ref}}}^{m}
\left(
\mathbf{x}_t^{(g)},t,\mathcal C
\right)
-
\mathbf{u}^{(g,m)}
\right\|_{\mathrm{mask},m}^{2}.
\label{eq:online_reference_losses}
\end{equation}

The two modalities use different masks: the backbone loss is evaluated over generated, non-padded residues, whereas the latent loss is restricted to positions with valid latent-encoder representations. This excludes ligand and other non-protein atoms, as well as any protein positions without a valid latent encoding. We then aggregate the detached, advantage-weighted online--reference loss gaps over all rollout-group members and both modalities to construct a single bounded group-level modulation weight:
\begin{equation}
w_{\mathrm{DGPO}}
=
\sigma
\left(
\frac{\beta_{\mathrm{dpo}}}{G}
\sum_{g=1}^{G}
\sum_{m\in\{\mathrm{bb},\mathrm{lat}\}}
A_m^{(g)}
\operatorname{sg}
\left[
\ell_{\theta}^{(g,m)}
-
\ell_{\mathrm{ref}}^{(g,m)}
\right]
\right).
\label{eq:dgpo_group_weight}
\end{equation}

Here, $\sigma(\cdot)$ is the sigmoid function and $\operatorname{sg}(\cdot)$ denotes stop-gradient. The sigmoid produces one scalar weight over all samples and both modalities; no explicit clipping is applied to the denoising gaps.

The DGPO objective is
\begin{equation}
\mathcal L_{\mathrm{DGPO}}
=
\operatorname{sg}
\left(
w_{\mathrm{DGPO}}
\right)
\frac{1}{G}
\sum_{g=1}^{G}
\sum_{m\in\{\mathrm{bb},\mathrm{lat}\}}
A_m^{(g)}
\ell_{\theta}^{(g,m)}.
\label{eq:dgpo}
\end{equation}

Intuitively, the objective favors lower denoising loss on positive-advantage endpoints and higher loss on negative-advantage endpoints. Repeating this comparison across freshly re-noised flow states shifts the policy toward endpoints that receive higher reward under the same design condition. The objective is averaged over multiple sampled flow times, with the remaining implementation details provided in Appendix~\ref{app:masked_denoising}.

\subsubsection{Reference-Policy Regularization with EMA}

In addition to the DGPO preference update, we regularize the online
velocity field toward a slowly moving reference policy:
\begin{equation}
\mathcal{L}_{\mathrm{ref}}
=
\frac{1}{G}
\sum_{g=1}^{G}
\sum_{m\in\{\mathrm{bb},\mathrm{lat}\}}
\left\|
v_{\theta}^{m}
\left(
\mathbf{x}_{t}^{(g)},t,C
\right)
-
\operatorname{sg}
\left[
v_{\theta_{\mathrm{ref}}}^{m}
\left(
\mathbf{x}_{t}^{(g)},t,C
\right)
\right]
\right\|_{\mathrm{mask},m}^{2}.
\label{eq:reference_regularization}
\end{equation}

This reference-field consistency loss discourages abrupt changes to the denoising dynamics while allowing the preference objective to improve rewarded endpoints. It plays an anchoring role analogous to reference-policy regularization in reinforcement and preference optimization, but it is not
an explicitly evaluated distributional KL divergence.

The reference policy is initialized from the pretrained generator. After an initial warm-up period, it is re-anchored to the current online policy and subsequently updated as an exponential moving average (EMA) of the online parameters. The resulting slowly lagging reference provides a stable local anchor while tracking recent policy improvement. More details are provided in Appendix~\ref{app:reference_policy}.

\subsection{Reward-Selected Endpoint Supervision}
\label{sec:endpoint_supervision}

In addition to relative reinforcement on rollout endpoints, SARP directly supervises selected high-reward endpoints obtained through reward-guided beam search. These searched endpoints are excluded from the DGPO rollout group because search-induced selection makes them off-policy with respect to the ordinary rollout distribution.

For the search-derived targets used in the main SARP formulation, a searched endpoint $x_1^{(s)}$ is accepted for supervision only if its search score is at least as high as the best score in the corresponding ordinary rollout group:
\begin{equation}
S_{\mathrm{search}}\!\left(x_1^{(s)}\right)
\geq
\max_{g\in\{1,\ldots,G\}}
S_{\mathrm{search}}\!\left(x_1^{(g)}\right).
\label{eq:search_acceptance}
\end{equation}
where $S_{\mathrm{search}}$ represents the search score, which is more explained in Appendix~\ref{app:search}. Thus, search supervision is applied only to candidates that match or exceed the strongest ordinary rollout under the same search score. If no searched endpoint satisfies this criterion, the supervision term is omitted. For SARP-Rollout, we instead construct the supervision set directly from the on-policy rollout group by selecting the high-reward endpoint(s) under the same task-specific score. These selected endpoints remain part of the DGPO rollout group and are additionally reused as direct flow-matching targets, without introducing any extra search or generation. More details about how we construct a fair comparison can be found in Appendix~\ref{app:sft_dose_matching}.

Let $\mathcal S$ denote the set of accepted endpoints. Each accepted endpoint is detached from the search procedure, freshly re-noised at a flow time $t\sim\mathcal{U}[0.1,1.0)$, and treated as a fixed flow-matching target:
\begin{equation}
\mathbf{x}_t^{(s,m)}
=
(1-t)\mathbf{x}_0^{(s,m)}
+
t\mathbf{x}_1^{(s,m)},
\qquad
\mathbf{u}^{(s,m)}
=
\mathbf{x}_1^{(s,m)}
-
\mathbf{x}_0^{(s,m)}.
\label{eq:search_renoise}
\end{equation}

The resulting supervision loss on a firing data-parallel rank $r$ is
\begin{equation}
\mathcal L_{\mathrm{SFT}}^{(r)}
=
\frac{1}{|\mathcal S_r|}
\sum_{s\in\mathcal S_r}
\sum_{m\in\{\mathrm{bb},\mathrm{lat}\}}
\left\|
\mathbf{v}_{\theta}^{m}
\left(
\mathbf{x}_t^{(s)},t,\mathcal C
\right)
-
\mathbf{u}^{(s,m)}
\right\|_{\mathrm{mask},m}^{2},
\label{eq:search_sft}
\end{equation}
where $\mathcal S_r$ denotes the search endpoints accepted on rank $r$ and
$\mathbf{x}_t^{(s)}=(\mathbf{x}_t^{(s,\mathrm{bb})},
\mathbf{x}_t^{(s,\mathrm{lat})})$.
Under data-parallel training over $N_{rank}$ ranks, the optimized objective is
\begin{equation}
\mathcal L_{\mathrm{SFT}}
=
\frac{1}{N_{rank}}
\sum_{r=1}^{N_{rank}}
\mathbf{1}\{|\mathcal S_r|>0\}
\mathcal L_{\mathrm{SFT}}^{(r)},
\end{equation}
so ranks without an accepted endpoint contribute no SFT gradient. Search supervision is active during a subset of post-training and is subsequently disabled, after which optimization continues with on-policy DGPO and reference regularization alone. Its duration is a configurable component of SARP rather than a fixed part of the optimization objective. Our ablations in Appendix~\ref{app:beam_size} show that its effect depends on search strength and task dynamics.

\subsection{Joint SARP Objective}
\label{sec:sarp_objective}

The complete objective at optimization step $n$ is
\begin{equation}
\mathcal{L}_{\mathrm{SARP}}
=
\mathbb{E}_{t}
\left[
\mathcal{L}_{\mathrm{DGPO}}
+
\beta_{\mathrm{ref}}
\mathcal{L}_{\mathrm{ref}}
\right]
+
\lambda_{\mathrm{SFT}}(n)
\mathcal{L}_{\mathrm{SFT}}.
\label{eq:sarp_objective}
\end{equation}
where $\lambda_{\mathrm{SFT}}(n)$ controls the contribution of direct
endpoint supervision and is set to zero after the supervised phase. The DGPO term provides group-relative optimization over on-policy rollouts, whereas $\mathcal L_{\mathrm{SFT}}$ directly fits selected high-reward endpoints.

\section{Experiment}
\label{sec:experiment}

We evaluate SARP on three complementary all-atom protein-design settings: small-molecule binder design, target-specific enzyme design, and DNA-binder design. 
These experiments test whether search-augmented post-training improves standard-sampling quality across both broad binding objectives and precise catalytic-geometry constraints. 
We then analyze the interaction between search supervision, reinforcement, and the coupled backbone and latent flows. More visualizations are in Appendix~\ref{app:qualitative_examples}.

\subsection{Optimization of Small-Molecule Binder Design}
\label{sec:sm_binder_exp}

\textbf{Task setup.} We post-train the base model on a subset of Plinder~\citep{durairaj2024plinder} that \complexa{}~\citep{didi2026scaling} is also trained on. Generations are conditioned on the experimentally observed 3D conformation and coordinates of a small molecule, where the generated protein length is set to match that of the corresponding native binder. The training subset contains 2{,}170 complexes from 2{,}155 PDB entries and 1{,}564 unique ligands. For evaluation, we use the small-molecule binder benchmark by RFDiffusion3~\citep{butcher2025novo} and \complexa{}, comprising FAD, IAI, OQO, and SAM. More details and clarifications are provided in Appendix~\ref{app:dataset}. \rev{To further assess cross-ligand generalization, we evaluate SARP on five additional held-out ligands excluded from post-training, observing consistent improvements in binding energy and structural quality over the pretrained model (Appendix~\ref{app:heldout_ligands}).} 

\textbf{Experimental setup.} We mainly optimize two complementary measures of binder quality: protein--ligand binding energy and RosettaFold3 (RF3) protein--ligand min-iPAE~\citep{corley2025accelerating}. Binding energy is computed using the PyRosetta separated-interface energy~\citep{chaudhury2010pyrosetta} after contact gating and local relaxation, rewarding physically favorable protein--ligand interactions. RF3 min-iPAE is computed by refolding the generated sequence with the ligand, which provides a scalable interface-confidence signal for online post-training. As fully described in Appendix~\ref{app:reward}, structure penalties and diversity reward are also applied. We use $w_{\mathrm{bind}}=1$, $w_{\mathrm{RF3}}=1$, $w_{\mathrm{div}}=0.1$, and $\gamma_{div}=0.5$. We compare several post-training variants to isolate the effects of endpoint-based reinforcement, direct endpoint supervision, and supervision source. GRPO directly optimizes sampled generation trajectories and DGPO applies trajectory-free endpoint optimization using stochastic rollouts. Online Search-SFT distills high-reward endpoints obtained through search back to the model with pure supervised learning without RL. SARP combines DGPO with search-derived endpoint supervision, either throughout full training or only during an initial warm-start stage. We additionally evaluate SARP-Rollout (Appendix~\ref{app:sft_dose_matching}, Appendix~\ref{app:rollout_source_ablation}), a matched variant that replaces search-derived targets with high-reward endpoints selected directly from the on-policy rollout group.

\begin{wrapfigure}{r}{0.38\textwidth}
    \centering
    \vspace{-8pt}
    \includegraphics[width=\linewidth]{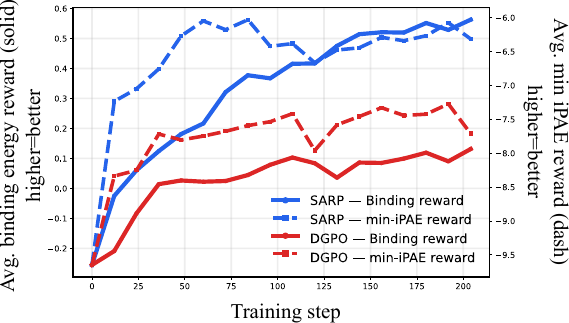}
    \caption{Training dynamics of the binding-energy and RF3 min-iPAE rewards during post-training.}
    \label{fig:binding_training_dynamics}
    \vspace{-10pt}
\end{wrapfigure}

\textbf{Results.}
Table~\ref{tab:binding_rf3_meanno_top30} reports macro-averaged performance over the four evaluation ligands and Figure~\ref{fig:binding_training_dynamics} shows SARP improves rapidly and achieves higher ceilings than pure DGPO. For each method and ligand, we generate 200 designs and evaluate the top 30\% ranked by a predefined combination of $\Delta G$ and RF3 min-iPAE, reflecting the practical design setting in which only the highest-ranked candidates from a fixed generation budget are advanced for downstream evaluation. Per-ligand results are provided in Appendix~\ref{app:full_sm_binder}.  
Among RL-only methods, DGPO improves binding energy and interface confidence over the pretrained model, while increasing its rollout group to \(G=64\) mainly benefits binding energy and does not reproduce SARP's overall gains (Appendix~\ref{app:dgpo_group_size}). SARP further improves design quality, reaching avg. \(\Delta G=-12.69\) REU and full-supervision SARP achieves avg. min-iPAE \(=3.67\)~\AA, scRMSD \(=1.22\)~\AA, and pLDDT \(=79.10\), and retains substantially greater diversity than Search-SFT and comparable or better diversity than DGPO. SARP-Rollout attains similar binder quality but lower structural diversity (Appendix~\ref{app:rollout_source_ablation}), a trend that becomes more pronounced in the enzyme setting in Section~\ref{sec:enzyme_exp}. These improvements persist under AF3 cross-evaluation (Appendix~\ref{app:af3_cross_eval}). Additional ablations show that diversity loss depends on search strength and supervision duration, with stronger persistent search causing greater concentration, where the structural-diversity reward helps counteract this effect (Appendices~\ref{app:beam_size} and~\ref{app:diversity}). \rev{Across the five held-out ligands, SARP achieves the best average binding energy ($-13.99$ REU), min-iPAE ($3.72$ \AA), scRMSD ($1.26$ \AA), ligand RMSD ($7.45$ \AA), and pLDDT ($79.78$) among the compared methods, demonstrating improved generalization to unseen ligands (Appendix~\ref{app:heldout_ligands}).}

{
\setlength{\textfloatsep}{1pt}
\begin{table}[t]
\centering
\caption{
\textbf{Mean performance across four ligands under the Binding Energy + RosettaFold3 min-iPAE reward.}
Reported metrics are macro-averaged over FAD, IAI, OQO, and SAM on the top 30\% of ranked designs. RL-based methods are compared under a maximum training budget of 200 optimization steps. SARP uses beam width \(W=2\) in this table. Best results are shown in \textbf{bold}, and second-best results are \underline{underlined}.
}
\label{tab:binding_rf3_meanno_top30}

\scriptsize
\setlength{\tabcolsep}{1pt}
\renewcommand{\arraystretch}{1.3}

\begin{tabular}{lcc|rrrrrr}
\toprule
\textbf{Method}
& \textbf{RL}
& \makecell{\textbf{Search}\\\textbf{Aug.}}
& \makecell{\textbf{$\Delta G$} $\downarrow$\\\textbf{REU}}
& \makecell{\textbf{min-iPAE} $\downarrow$\\\textbf{\AA}}
& \makecell{\textbf{scRMSD} $\downarrow$\\\textbf{\AA}}
& \makecell{\textbf{ligRMSD} $\downarrow$\\\textbf{\AA}}
& \makecell{\textbf{pLDDT} $\uparrow$}
& \makecell{\textbf{Div.} $\downarrow$\\\textbf{meanTM}} \\
\midrule

\textbf{Base model}
& -- & --
& 1.86 & 5.82 & 3.61 & 9.87 & 69.35
& \underline{0.351} \\

\midrule

\textbf{GRPO}
& \checkmark & --
& -3.48 & 5.94 & 3.77 & 9.93 & 69.33
& \textbf{0.348} \\

\textbf{DGPO}
& \checkmark & --
& -4.27 & 4.52 & 1.87 & 9.62 & 75.72
& 0.433 \\

\textbf{Online Search-SFT}
& -- & \checkmark
& -2.70 & 4.65 & \underline{1.29} & 12.66 & \textbf{79.29}
& 0.577 \\

\rowcolor{gray!10}
\textbf{SARP (full supervision)}
& \checkmark & \checkmark
& -11.15 & \textbf{3.67}
& \textbf{1.22} & \underline{6.99}
& \underline{79.10} & 0.410 \\

\rowcolor{gray!10}
\textbf{SARP (turn-off @ 90)}
& \checkmark & \checkmark
& \textbf{-12.69} & \underline{4.28}
& 1.31 & 7.14
& 78.55 & 0.421 \\

\rowcolor{gray!10}
\textbf{SARP (turn-off @ 135)}
& \checkmark & \checkmark
& \underline{-12.49} & 4.57
& 1.36 & \textbf{6.89}
& 77.67 & 0.415 \\

\bottomrule
\end{tabular}
\vspace{-10pt}
\end{table}
}


\textbf{Reward hacking.} Separated-interface energy can favor non-interacting proteins placed far from the ligand by assigning near-zero energy. We prevent this shortcut with a contact gate that penalizes insufficient protein--ligand proximity and contacts, restricting the binding-energy reward to interacting complexes (Figure~\ref{fig:contact_gate_hacking}; Appendix~\ref{app:binding_energy_gate}).

\subsection{Optimization of Enzyme Design}
\label{sec:enzyme_exp}

\textbf{Task setup.} We further evaluate \sarp{} on target-specific enzyme-design optimization following the atomic-motif setting of RFDiffusion2~\citep{ahern2026atom} and \complexa{}~\citep{didi2026scaling}. Each task specifies a ligand together with the identities and target atomic coordinates of catalytic residues. The ligand and catalytic motif are fixed as conditioning inputs and the base generator generates the remaining protein structure and sequence. We selected five hard targets with low pass rate as shown in \complexa{}~\citep{didi2026scaling}: M0732(5 res islands), M0157(6 res islands), M0552(5 res islands), M0904(6 res islands), and M0375 (7 res islands), which differ in ligand geometry and catalytic configuration. Unlike the small-molecule binder experiment, each target is optimized independently. All models are evaluated using 100 standard generations without search at inference time.

\textbf{Enzyme-specific rewards.} We design rewards to directly reflect \complexa{}~\citep{didi2026scaling} success criteria for enzyme design, which measure recovery of the prescribed catalytic configuration while maintaining a physically valid active site. They combine catalytic-residue identity match, catalytic-motif insertion RMSD, and backbone RMSD following \complexa{}. We also add general geometry penalties and diversity reward. Full reward definitions are provided in Appendix~\ref{app:reward}. We use $w_{\mathrm{cat\_id}}=1$, $w_{\mathrm{cat\_rmsd}}=2$, $w_{\mathrm{bb}}=1$, $w_{\mathrm{div}}=0.2$, and $\gamma_{div}=0.3$.

\textbf{Experimental setup.}
The overall training and evaluation setup follows the small-molecule binder experiment. Following \complexa{}, a design is successful if all catalytic residue identities are recovered, the RF3-refolded backbone has scRMSD $\leq 2.0$~\AA, the catalytic functional groups have all-atom scRMSD $\leq 1.5$~\AA, and no designed protein atom lies within 1.5~\AA\ of the ligand. We use $n_{\mathrm{branches}}=4$ and beam width $8$ for all enzyme targets except M0375, which uses \rev{$n_{\mathrm{branches}}=4$} and beam width $2$ to encourage diversity for this hard target. \rev{Observed declines in training-time diversity motivate the use of short search-supervision phases. We empirically select supervision durations of 20 or 30 optimization steps for the enzyme targets, after which training continues with DGPO alone.} We monitor the corresponding reward metrics and diversity on training rollouts, stopping training once the task metrics plateau and before substantial diversity loss. The final 100-design evaluation set is not used for checkpoint selection.

\textbf{Results.}
Table~\ref{tab:ame_summary_all} summarizes performance across the five enzyme targets. DGPO consistently improves pass rate and geometric recovery over the pretrained model. Simply doubling its rollout group to \(G=64\) does not reproduce the SARP gains, yielding 27.8 unique passing clusters on average compared with 35.6 for the default \(G=32\) DGPO and 42.2 for SARP (Appendix~\ref{app:dgpo_group_size}). SARP achieves strong overall performance, reaching pass rates of 24--89\%, backbone RMSD of approximately $0.6$~\AA, and an average catalytic-site RMSD of $1.38$~\AA. 
A matched endpoint-source ablation shows that rollout-derived supervision attains similar local geometric quality, whereas search-derived supervision preserves substantially greater structural diversity (Appendix~\ref{app:rollout_source_ablation}). \rev{We also examine the structural coverage of search-derived endpoints relative to concurrent on-policy rollouts, finding that search frequently provides supervision from structural clusters absent from the rollout group (Appendix~\ref{app:rollout_source_ablation}).} Search-SFT shows a similar quality--diversity trade-off, achieving strong geometric recovery but often concentrating successful generations into only a few structural basins. Additional training-dynamics analyses show that search frequently improves over native rollouts, but this advantage narrows over training and wider search supervision accelerates diversity loss (Appendix~\ref{app:beam_size}). AF3 cross-evaluation further preserves the main improvements in pass rate, catalytic geometry, and unique passing designs (Appendix~\ref{app:af3_cross_eval}).  \rev{We further evaluate the generalization power of general ligand-conditioned motif post-training on five held-out enzyme targets. Without target-specific fine-tuning, SARP can still improve average pass rate from 15.0\% to 29.2\% and unique passing clusters from 11.2 to 21.4 per 100 designs (Appendix~\ref{app:enzyme_generalization}).}

{
\setlength{\textfloatsep}{1pt}
\begin{table}[t]
\centering
\caption{
\textbf{Target-specific enzyme-design optimization.}
Results use 100 generations per model.
Pass is the fraction satisfying all AME criteria; Unique pass is the
number of Foldseek clusters at TM$\geq0.5$ among passing designs.
For SARP, Train \#step is reported as $a(b)$,
where $a$ is the total number of post-training steps and $b$ is the
number of steps with auxiliary endpoint supervision enabled.
Best results within each target are shown in \textbf{bold}, and
second-best results are \underline{underlined}.
}
\label{tab:ame_summary_all}

\scriptsize
\setlength{\tabcolsep}{2pt}
\renewcommand{\arraystretch}{0.85}

\begin{tabular}{llccccccc}
\toprule
\textbf{Target}
& \textbf{Method}
& \makecell{\textbf{Train}\\\textbf{\#step}}
& \makecell{\textbf{Cat. match} $\uparrow$\\}
& \makecell{\textbf{Cat. RMSD} $\downarrow$\\\textbf{\AA}}
& \makecell{\textbf{BB RMSD} $\downarrow$\\\textbf{\AA}}
& \makecell{\textbf{Lig. clash} $\downarrow$\\\textbf{\%}}
& \makecell{\textbf{Pass} $\uparrow$\\\textbf{\%}}
& \makecell{\textbf{Unique pass} $\uparrow$} \\
\midrule

\multirow{5}{*}{M0732}
& Base model
& --
& \underline{0.998}
& 2.95
& 1.49
& 0.008\%
& 20\%
& 17 \\

& GRPO
& 104
& 0.994
& 2.24
& \underline{0.90}
& 0.009\%
& 18\%
& 11 \\

& DGPO
& 100
& 0.990
& \underline{1.53}
& 0.97
& 0.021\%
& \underline{62\%}
& \underline{42} \\

& Online Search-SFT
& 30
& 0.984
& 2.07
& 1.06
& \textbf{0.005\%}
& 17\%
& 1 \\

\rowcolor{gray!10}
& SARP
& 60(20)
& \textbf{1.000}
& \textbf{1.11}
& \textbf{0.58}
& \underline{0.006\%}
& \textbf{89\%}
& \textbf{44} \\

\midrule

\multirow{5}{*}{M0157}
& Base model
& --
& \underline{0.999}
& 2.74
& 1.77
& \textbf{0.001\%}
& 18\%
& 17 \\

& GRPO
& 122
& \underline{0.999}
& 1.80
& 0.71
& 0.004\%
& 30\%
& 26 \\

& DGPO
& 170
& \textbf{1.000}
& \underline{1.66}
& \underline{0.63}
& \textbf{0.001\%}
& \underline{57\%}
& \underline{33} \\

& Online Search-SFT
& 20
& 0.997
& 2.36
& \underline{0.63}
& \underline{0.003\%}
& 20\%
& 17 \\

\rowcolor{gray!10}
& SARP
& 90(30)
& \textbf{1.000}
& \textbf{1.34}
& \textbf{0.58}
& \underline{0.003\%}
& \textbf{74\%}
& \textbf{43} \\

\midrule

\multirow{5}{*}{M0552}
& Base model
& --
& \underline{0.998}
& 3.09
& 1.52
& \underline{0.004\%}
& 11\%
& 7 \\

& GRPO
& 74
& \underline{0.998}
& 2.30
& 0.81
& \textbf{0.003\%}
& 7\%
& 6 \\

& DGPO
& 120
& \underline{0.998}
& \underline{1.62}
& 0.74
& 0.015\%
& \underline{60\%}
& \underline{40} \\

& Online Search-SFT
& 40
& 0.997
& 2.15
& \underline{0.68}
& 0.011\%
& 13\%
& 1 \\

\rowcolor{gray!10}
& SARP
& 90(30)
& \textbf{1.000}
& \textbf{1.36}
& \textbf{0.57}
& \textbf{0.003\%}
& \textbf{72\%}
& \textbf{54} \\

\midrule

\multirow{5}{*}{M0904}
& Base model
& --
& \textbf{1.000}
& 2.39
& 1.28
& \textbf{0.000\%}
& 21\%
& 12 \\

& GRPO
& 126
& \underline{0.999}
& 1.94
& 0.90
& 0.021\%
& 24\%
& 21 \\

& DGPO
& 120
& \underline{0.999}
& \underline{1.61}
& 0.99
& 0.005\%
& \underline{75\%}
& \underline{47} \\

& Online Search-SFT
& 40
& \textbf{1.000}
& 2.04
& \underline{0.78}
& \underline{0.003\%}
& 40\%
& 3 \\

\rowcolor{gray!10}
& SARP
& 140(20)
& \textbf{1.000}
& \textbf{1.20}
& \textbf{0.60}
& \textbf{0.000\%}
& \textbf{88\%}
& \textbf{52} \\

\midrule

\multirow{5}{*}{M0375}
& Base model
& --
& \underline{0.999}
& 3.18
& 1.49
& 0.011\%
& 5\%
& 3 \\

& GRPO
& 94
& \textbf{1.000}
& 2.62
& 0.91
& \underline{0.005\%}
& 2\%
& 2 \\

& DGPO
& 110
& \textbf{1.000}
& \underline{2.26}
& 1.15
& 0.006\%
& \underline{18\%}
& \underline{16} \\

& Online Search-SFT
& 50
& \textbf{1.000}
& 2.63
& \underline{0.81}
& \textbf{0.004\%}
& 6\%
& 1 \\

\rowcolor{gray!10}
& SARP
& 80(20)
& \textbf{1.000}
& \textbf{1.91}
& \textbf{0.63}
& 0.008\%
& \textbf{24\%}
& \textbf{18} \\

\bottomrule
\end{tabular}
\vspace{-5pt}
\end{table}
}

\begingroup
\color{black}
\subsection{Optimization of DNA-Binding Protein Design}
\label{app:dna_generalization}

\textbf{Task setup.}
We extend our evaluation to DNA-binding protein design to investigate the applicability of SARP beyond small-molecule binding and enzyme design. Following the training and inference setting of the newly published partially-latent model RFD4-Proteina~\citep{corley2026rfd4proteina}, we post-train the model on a pool of 603 protein--DNA complexes with DNA lengths ranging from 10 to 14 base pairs. Then, we evaluate three held-out DNA-binding targets identified by their PDB IDs: 7m5w, 7n5u, and 7rte. We compare the pretrained generator (Base), DGPO, and SARP.

\textbf{Experimental setup.}
We post-train the model using protein--DNA min-iPAE and DNA-aligned protein backbone RMSD rewards, together with geometry penalties (Appendix~\ref{app:dna_rewards}). We report four evaluation metrics: AF3 min-iPAE, the percentage of designs achieving DNA-aligned backbone RMSD $\leq 8$~\AA, interface predicted TM-score (ipTM), and unique pass rate. The unique pass rate measures the percentage of structurally nonredundant designs satisfying both min-iPAE $\leq 1.5$~\AA{} and DNA-aligned backbone RMSD $\leq 8$~\AA{}. We generate 100 designs per target and method, with protein lengths ranging from 120 to 150 residues.

\begin{table}[t]
\centering
\caption{\textbf{DNA-binding protein design on three held-out DNA targets.}
We generate 100 designs per target and method, with protein lengths ranging from 120 to 150 residues. The backbone RMSD column reports the percentage of designs with DNA-aligned backbone RMSD $\leq 8$~\AA. Best and second-best results within each target are highlighted in bold and underlined, respectively.}
\label{tab:dna_generalization}
\scriptsize
\setlength{\tabcolsep}{4pt}
\renewcommand{\arraystretch}{1.05}

\begin{tabular}{llcccc}
\toprule
Target & Method
& min-iPAE $\downarrow$ (\AA)
& BB RMSD $\leq 8$~\AA{} $\uparrow$ (\%)
& ipTM $\uparrow$ ($\times 100$)
& Unique pass $\uparrow$ (\%) \\
\midrule

\multirow[c]{3}{*}{7m5w}
& Base
& $5.00$
& $6.0$
& $55.64$
& $2.0$ \\

& DGPO
& \underline{$3.65$}
& \underline{$9.0$}
& \underline{$67.14$}
& \underline{$3.0$} \\

\rowcolor{gray!10}
& \textbf{SARP}
& $\mathbf{2.80}$
& $\mathbf{28.0}$
& $\mathbf{71.25}$
& $\mathbf{10.0}$ \\

\midrule

\multirow[c]{3}{*}{7n5u}
& Base
& $5.38$
& $18.0$
& $59.97$
& $3.0$ \\

& DGPO
& \underline{$3.53$}
& \underline{$29.0$}
& \underline{$67.26$}
& $\mathbf{7.0}$ \\

\rowcolor{gray!10}
& \textbf{SARP}
& $\mathbf{2.86}$
& $\mathbf{36.0}$
& $\mathbf{70.40}$
& $\mathbf{7.0}$ \\

\midrule

\multirow[c]{3}{*}{7rte}
& Base
& $5.91$
& $24.0$
& $58.87$
& $5.0$ \\

& DGPO
& $\mathbf{3.07}$
& \underline{$31.0$}
& $\mathbf{70.72}$
& $\mathbf{8.0}$ \\

\rowcolor{gray!10}
& \textbf{SARP}
& \underline{$3.68$}
& $\mathbf{37.0}$
& \underline{$67.14$}
& $\mathbf{8.0}$ \\

\bottomrule
\end{tabular}
\vspace{-16pt}
\end{table}

\textbf{Results.}
As shown in Table~\ref{tab:dna_generalization}, SARP improves upon the pretrained generator across all three DNA-binding targets. Aggregated over 300 designs, SARP achieves the best average min-iPAE (3.12~\AA), DNA-aligned backbone RMSD threshold pass rate (33.7\%), and ipTM (69.59, scaled by 100), increasing the unique pass rate from 3.33\% (Base) and 6.00\% (DGPO) to 8.33\%. These results demonstrate the applicability of SARP to protein--DNA binding design.

\endgroup

\subsection{Gradient Analysis Reveals Distinct Optimization Roles of Search Supervision and Reinforcement}
\label{sec:gradient_analysis}

To understand how search-derived endpoint supervision interacts with DGPO and how post-training acts on the coupled backbone and latent flows, we instrument a small-molecule binder SARP run with four search branches and beam width $W=8$. Full gradient definitions and numerical results are provided in Appendix~\ref{app:gradient_decomposition}.

\textbf{Search-SFT increasingly departs from the DGPO update direction.}
With $\lambda_{\mathrm{SFT}}=0.05$, the weighted Search-SFT gradient norm is on average $0.74\times$ that of DGPO. Its cosine with the DGPO gradient decreases from $-0.004$ over steps 0--19 to $-0.119$ over steps 61--80, and the fraction of the DGPO-directed component canceled by Search-SFT increases from approximately $0.6\%$ to $12\%$. This growing disagreement offers a plausible mechanism for why the duration of search supervision matters, analogous to recent observations that auxiliary alignment objectives in diffusion training can become increasingly misaligned with the primary denoising objective and benefit from early termination~\citep{wang2026repa}.

\textbf{The two coupled flows experience different optimization pressures.}
After normalizing for output dimensionality, the DGPO preference gradient is relatively stronger on the non-$C_{\alpha}$ latent flow, with $R_{\mathrm{policy}}^{\mathrm{lat/bb}}\approx1.50$, whereas moving-reference regularization is relatively stronger on the explicit backbone flow, with $R_{\mathrm{ref}}^{\mathrm{lat/bb}}\approx0.72$. However, this gradient asymmetry does not translate directly into proportional sequence-versus-backbone displacement. Along the corresponding $W=8$ lineage, sequence-associated changes become more pronounced over training. Alanine frequency increases from $4.5\%$ to $11.9\%$, sequence entropy shifts by $-4.35$ pretrained-model standard deviations, and hydrophobic-residue fraction increases by $3.09$ standard deviations. The backbone simultaneously reorganizes toward more local packing: long-range contacts decrease by $1.00$ standard deviations and the fraction of $C_{\alpha}$ pairs at 8--10~\AA{} increases by $1.55$, while radius of gyration is essentially unchanged.

Together, these analyses motivate future methods to control latent and backbone adaptation, endpoint supervision, and distributional drift separately.

\section{Discussion}
Our results suggest that direct supervision of high-reward endpoints is an effective complement to endpoint-based reinforcement, and that supervision source and duration shape the quality--diversity trade-off. In the matched endpoint-source ablation, rollout-derived supervision often matches search-derived SARP in local geometric quality but produces fewer structurally distinct successful designs. This is consistent with rollout self-distillation concentrating updates on modes already represented in the current policy, whereas search explores additional continuations and selects improved endpoints before distillation. \rev{SARP incurs additional training-time computation to distill reward-guided search into the model, but reduces inference cost by $10.84\times$ per generated design relative to inference-time search and improves the efficiency of obtaining passing designs (Appendix~\ref{app:computational_cost}).}

Gradient analysis provides a complementary optimization view. Under strong beam search, Search-SFT and DGPO become increasingly misaligned over training, while DGPO and moving-reference regularization exert different pressures on the non-C$\alpha$ latent and explicit backbone flows. These asymmetries motivate adaptive control of supervision strength, duration, and modality-specific regularization. Our study relies on computational reward proxies, which may not fully predict experimental performance. Nevertheless, SARP converts expensive search into temporary training-time supervision, amortizing high-reward design strategies into fast standard sampling.

\newpage

\section*{AI use statement}

Generative AI tools were used during the preparation of this work to assist with research ideation and execution, to draft portions of the manuscript, and to improve the clarity and presentation of the writing. Uses included discussion of experimental and analysis strategies, assistance with code and research workflows, and drafting or polishing manuscript text. All AI-generated outputs were reviewed, verified, and revised by the authors as appropriate.

\section*{Acknowledgments} 
This work was supported by Microsoft, the Nordstrom Barrier Institute for Protein Design Directors Fund, the Advanced Research Projects Agency for Health (ARPA-H) APECx Program (1AY1AX000036), the Gates Foundation (INV-043758, INV-092109), the National Institute of Allergy and Infectious Diseases of the National Institutes of Health (1U19AI181881-01), and the Grantham Foundation. We also thank Enisha Sehgal, Andrew Kubaney, Paridhi Latawa, and other members of the Institute for Protein Design at the University of Washington for their helpful feedback.

\bibliography{reference}

\begin{thebibliography}{38}
\providecommand{\natexlab}[1]{#1}
\providecommand{\url}[1]{\texttt{#1}}
\expandafter\ifx\csname urlstyle\endcsname\relax
  \providecommand{\doi}[1]{doi: #1}\else
  \providecommand{\doi}{doi: \begingroup \urlstyle{rm}\Url}\fi

\bibitem[Ahern et~al.(2026)Ahern, Yim, Tischer, Salike, Woodbury, Kim, Kalvet, Kipnis, Coventry, Altae-Tran, et~al.]{ahern2026atom}
Woody Ahern, Jason Yim, Doug Tischer, Saman Salike, Seth~M Woodbury, Donghyo Kim, Indrek Kalvet, Yakov Kipnis, Brian Coventry, Han~Raut Altae-Tran, et~al.
\newblock Atom-level enzyme active site scaffolding using rfdiffusion2.
\newblock \emph{Nature Methods}, 23\penalty0 (1):\penalty0 96--105, 2026.

\bibitem[Anil et~al.(2026)Anil, Haque, Kannen, Nagaraj, Shakkottai, and Shanmugam]{anil2026fine}
Gautham Anil, Shaan~Ul Haque, Nithish Kannen, Dheeraj Nagaraj, Sanjay Shakkottai, and Karthikeyan Shanmugam.
\newblock Fine-tuning diffusion models via intermediate distribution shaping.
\newblock In \emph{International Conference on Learning Representations}, volume 2026, pp.\  147017--147052, 2026.

\bibitem[Anthony et~al.(2017)Anthony, Tian, and Barber]{anthony2017thinking}
Thomas Anthony, Zheng Tian, and David Barber.
\newblock Thinking fast and slow with deep learning and tree search.
\newblock \emph{Advances in neural information processing systems}, 30, 2017.

\bibitem[Butcher et~al.(2025)Butcher, Krishna, Mitra, Brent, Li, Corley, Kim, Funk, Mathis, Salike, et~al.]{butcher2025novo}
Jasper Butcher, Rohith Krishna, Raktim Mitra, Rafael~I Brent, Yanjing Li, Nathaniel Corley, Paul~T Kim, Jonathan Funk, Simon Mathis, Saman Salike, et~al.
\newblock De novo design of all-atom biomolecular interactions with rfdiffusion3.
\newblock \emph{bioRxiv}, 2025.

\bibitem[Campbell et~al.(2024)Campbell, Yim, Barzilay, Rainforth, and Jaakkola]{campbell2024generative}
Andrew Campbell, Jason Yim, Regina Barzilay, Tom Rainforth, and Tommi Jaakkola.
\newblock Generative flows on discrete state-spaces: Enabling multimodal flows with applications to protein co-design.
\newblock \emph{arXiv preprint arXiv:2402.04997}, 2024.

\bibitem[Chaudhury et~al.(2010)Chaudhury, Lyskov, and Gray]{chaudhury2010pyrosetta}
Sidhartha Chaudhury, Sergey Lyskov, and Jeffrey~J Gray.
\newblock Pyrosetta: a script-based interface for implementing molecular modeling algorithms using rosetta.
\newblock \emph{Bioinformatics}, 26\penalty0 (5):\penalty0 689--691, 2010.

\bibitem[Corley et~al.(2025)Corley, Mathis, Krishna, Bauer, Thompson, Ahern, Kazman, Brent, Didi, Kubaney, et~al.]{corley2025accelerating}
Nathaniel Corley, Simon Mathis, Rohith Krishna, Magnus~S Bauer, Tuscan~R Thompson, Woody Ahern, Maxwell~W Kazman, Rafael~I Brent, Kieran Didi, Andrew Kubaney, et~al.
\newblock Accelerating biomolecular modeling with atomworks and rf3.
\newblock \emph{BioRxiv}, 2025.

\bibitem[Corley et~al.(2026)Corley, Didi, Kazman, Brent, et~al.]{corley2026rfd4proteina}
Nathaniel Corley, Kieran Didi, Maxwell~W. Kazman, Rafael~I. Brent, et~al.
\newblock Biomolecular design through latent reasoning with {RFD4-Proteina}.
\newblock 2026.
\newblock URL \url{https://rfd4-proteina.org/assets/paper/RFD4-Proteina.pdf}.
\newblock Preprint.

\bibitem[Dao et~al.(2023)Dao, Phung, Nguyen, and Tran]{dao2023flow}
Quan Dao, Hao Phung, Binh Nguyen, and Anh Tran.
\newblock Flow matching in latent space.
\newblock \emph{arXiv preprint arXiv:2307.08698}, 2023.

\bibitem[Didi et~al.(2026)Didi, Zhang, Zhou, Reidenbach, Cao, Cha, Geffner, Dallago, Tang, Bronstein, et~al.]{didi2026scaling}
Kieran Didi, Zuobai Zhang, Guoqing Zhou, Danny Reidenbach, Zhonglin Cao, Sooyoung Cha, Tomas Geffner, Christian Dallago, Jian Tang, Michael~M Bronstein, et~al.
\newblock Scaling atomistic protein binder design with generative pretraining and test-time compute.
\newblock \emph{arXiv preprint arXiv:2603.27950}, 2026.

\bibitem[Dong et~al.(2023)Dong, Xiong, Goyal, Zhang, Chow, Pan, Diao, Zhang, Shum, and Zhang]{dong2023raft}
Hanze Dong, Wei Xiong, Deepanshu Goyal, Yihan Zhang, Winnie Chow, Rui Pan, Shizhe Diao, Jipeng Zhang, Kashun Shum, and Tong Zhang.
\newblock Raft: Reward ranked finetuning for generative foundation model alignment.
\newblock \emph{arXiv preprint arXiv:2304.06767}, 2023.

\bibitem[Durairaj et~al.(2024)Durairaj, Adeshina, Cao, Zhang, Oleinikovas, Duignan, McClure, Robin, Studer, Kovtun, et~al.]{durairaj2024plinder}
Janani Durairaj, Yusuf Adeshina, Zhonglin Cao, Xuejin Zhang, Vladas Oleinikovas, Thomas Duignan, Zachary McClure, Xavier Robin, Gabriel Studer, Daniel Kovtun, et~al.
\newblock Plinder: The protein-ligand interactions dataset and evaluation resource.
\newblock \emph{BioRxiv}, pp.\  2024--07, 2024.

\bibitem[Fan et~al.(2025{\natexlab{a}})Fan, Shen, Cheng, Chen, Liang, and Liu]{fan2025online}
Jiajun Fan, Shuaike Shen, Chaoran Cheng, Yuxin Chen, Chumeng Liang, and Ge~Liu.
\newblock Online reward-weighted fine-tuning of flow matching with wasserstein regularization.
\newblock In \emph{The Thirteenth International Conference on Learning Representations}, 2025{\natexlab{a}}.

\bibitem[Fan et~al.(2025{\natexlab{b}})Fan, He, Li, He, Zhang, Zhang, and Zhang]{fan2025pocketx}
Yuliang Fan, Zaikai He, Bin Li, Bin He, Mingshu Zhang, Jian Zhang, and Haicang Zhang.
\newblock Pocketx: Preference alignment for protein pockets design through group relative policy optimization.
\newblock \emph{bioRxiv}, pp.\  2025--12, 2025{\natexlab{b}}.

\bibitem[Geffner et~al.(2025)Geffner, Didi, Cao, Reidenbach, Zhang, Dallago, Kucukbenli, Kreis, and Vahdat]{geffner2025proteina}
Tomas Geffner, Kieran Didi, Zhonglin Cao, Danny Reidenbach, Zuobai Zhang, Christian Dallago, Emine Kucukbenli, Karsten Kreis, and Arash Vahdat.
\newblock La-proteina: Atomistic protein generation via partially latent flow matching.
\newblock \emph{arXiv preprint arXiv:2507.09466}, 2025.

\bibitem[Gulcehre et~al.(2023)Gulcehre, Paine, Srinivasan, Konyushkova, Weerts, Sharma, Siddhant, Ahern, Wang, Gu, et~al.]{gulcehre2023reinforced}
Caglar Gulcehre, Tom~Le Paine, Srivatsan Srinivasan, Ksenia Konyushkova, Lotte Weerts, Abhishek Sharma, Aditya Siddhant, Alex Ahern, Miaosen Wang, Chenjie Gu, et~al.
\newblock Reinforced self-training (rest) for language modeling.
\newblock \emph{arXiv preprint arXiv:2308.08998}, 2023.

\bibitem[Krishna et~al.(2024)Krishna, Wang, Ahern, Sturmfels, Venkatesh, Kalvet, Lee, Morey-Burrows, Anishchenko, Humphreys, et~al.]{krishna2024generalized}
Rohith Krishna, Jue Wang, Woody Ahern, Pascal Sturmfels, Preetham Venkatesh, Indrek Kalvet, Gyu~Rie Lee, Felix~S Morey-Burrows, Ivan Anishchenko, Ian~R Humphreys, et~al.
\newblock Generalized biomolecular modeling and design with rosettafold all-atom.
\newblock \emph{Science}, 384\penalty0 (6693):\penalty0 eadl2528, 2024.

\bibitem[Lipman et~al.(2022)Lipman, Chen, Ben-Hamu, Nickel, and Le]{lipman2022flow}
Yaron Lipman, Ricky~TQ Chen, Heli Ben-Hamu, Maximilian Nickel, and Matt Le.
\newblock Flow matching for generative modeling.
\newblock \emph{arXiv preprint arXiv:2210.02747}, 2022.

\bibitem[Lisanza et~al.(2025)Lisanza, Gershon, Tipps, Sims, Arnoldt, Hendel, Simma, Liu, Yase, Wu, et~al.]{lisanza2025multistate}
Sidney~Lyayuga Lisanza, Jacob~Merle Gershon, Samuel~WK Tipps, Jeremiah~Nelson Sims, Lucas Arnoldt, Samuel~J Hendel, Miriam~K Simma, Ge~Liu, Muna Yase, Hongwei Wu, et~al.
\newblock Multistate and functional protein design using rosettafold sequence space diffusion.
\newblock \emph{Nature biotechnology}, 43\penalty0 (8):\penalty0 1288--1298, 2025.

\bibitem[Liu et~al.(2026)Liu, Liu, Liang, Li, Liu, Wang, Wan, Zhang, and Ouyang]{liu2026flow}
Jie Liu, Gongye Liu, Jiajun Liang, Yangguang Li, Jiaheng Liu, Xintao Wang, Pengfei Wan, Di~Zhang, and Wanli Ouyang.
\newblock Flow-grpo: Training flow matching models via online rl.
\newblock \emph{Advances in neural information processing systems}, 38:\penalty0 40783--40818, 2026.

\bibitem[Liu et~al.(2022)Liu, Gong, and Liu]{liu2022flow}
Xingchao Liu, Chengyue Gong, and Qiang Liu.
\newblock Flow straight and fast: {Learning} to generate and transfer data with rectified flow.
\newblock \emph{arXiv preprint arXiv:2209.03003}, 2022.

\bibitem[Luo et~al.(2025)Luo, Hu, and Tang]{luo2025reinforcing}
Yihong Luo, Tianyang Hu, and Jing Tang.
\newblock Reinforcing diffusion models by direct group preference optimization.
\newblock \emph{arXiv preprint arXiv:2510.08425}, 2025.

\bibitem[McAllister et~al.(2026)McAllister, Aittala, Karras, Hellsten, Kanazawa, Aila, and Laine]{mcallister2026finite}
David McAllister, Miika Aittala, Tero Karras, Janne Hellsten, Angjoo Kanazawa, Timo Aila, and Samuli Laine.
\newblock Finite difference flow optimization for rl post-training of text-to-image models.
\newblock \emph{arXiv preprint arXiv:2603.12893}, 2026.

\bibitem[Schulman et~al.(2017)Schulman, Wolski, Dhariwal, Radford, and Klimov]{schulman2017proximal}
John Schulman, Filip Wolski, Prafulla Dhariwal, Alec Radford, and Oleg Klimov.
\newblock Proximal policy optimization algorithms.
\newblock \emph{arXiv preprint arXiv:1707.06347}, 2017.

\bibitem[Sessa et~al.(2025)Sessa, Dadashi, Hussenot-Desenonges, Ferret, Vieillard, Ram{\'e}, Shahriari, Perrin, Friesen, Cideron, et~al.]{sessa2025bond}
Pier~Giuseppe Sessa, Robert Dadashi, L{\'e}onard Hussenot-Desenonges, Johan Ferret, Nino Vieillard, Alexandre Ram{\'e}, Bobak Shahriari, Sarah Perrin, Abram Friesen, Geoffrey Cideron, et~al.
\newblock Bond: Aligning llms with best-of-n distillation.
\newblock In \emph{International Conference on Learning Representations}, volume 2025, pp.\  59040--59060, 2025.

\bibitem[Shao et~al.(2024)Shao, Wang, Zhu, Xu, Song, Bi, Zhang, Zhang, Li, Wu, et~al.]{shao2024deepseekmath}
Zhihong Shao, Peiyi Wang, Qihao Zhu, Runxin Xu, Junxiao Song, Xiao Bi, Haowei Zhang, Mingchuan Zhang, YK~Li, Yang Wu, et~al.
\newblock Deepseekmath: Pushing the limits of mathematical reasoning in open language models.
\newblock \emph{arXiv preprint arXiv:2402.03300}, 2024.

\bibitem[Silver et~al.(2017)Silver, Schrittwieser, Simonyan, Antonoglou, Huang, Guez, Hubert, Baker, Lai, Bolton, et~al.]{silver2017mastering}
David Silver, Julian Schrittwieser, Karen Simonyan, Ioannis Antonoglou, Aja Huang, Arthur Guez, Thomas Hubert, Lucas Baker, Matthew Lai, Adrian Bolton, et~al.
\newblock Mastering the game of go without human knowledge.
\newblock \emph{nature}, 550\penalty0 (7676):\penalty0 354--359, 2017.

\bibitem[Stark et~al.(2025)Stark, Faltings, Choi, Xie, Hur, O’Donnell, Bushuiev, U{\c{c}}ar, Passaro, Mao, et~al.]{stark2025boltzgen}
Hannes Stark, Felix Faltings, MinGyu Choi, Yuxin Xie, Eunsu Hur, Timothy O’Donnell, Anton Bushuiev, Talip U{\c{c}}ar, Saro Passaro, Weian Mao, et~al.
\newblock Boltzgen: Toward universal binder design.
\newblock \emph{bioRxiv}, pp.\  2025--11, 2025.

\bibitem[Su et~al.(2026)Su, Li, Uehara, Kim, Zhao, Scalia, Hajiramezanali, Biancalani, Zhi, and Ji]{su2026iterative}
Xingyu Su, Xiner Li, Masatoshi Uehara, Sunwoo Kim, Yulai Zhao, Gabriele Scalia, Ehsan Hajiramezanali, Tommaso Biancalani, Degui Zhi, and Shuiwang Ji.
\newblock Iterative distillation for reward-guided fine-tuning of diffusion models in biomolecular design.
\newblock In \emph{International Conference on Learning Representations}, volume 2026, pp.\  139443--139469, 2026.

\bibitem[Subramanian et~al.(2024)Subramanian, Sujit, Irtisam, Sain, Islam, Nowrouzezahrai, and Kahou]{subramanian2024reinforcement}
Jithendaraa Subramanian, Shivakanth Sujit, Niloy Irtisam, Umong Sain, Riashat Islam, Derek Nowrouzezahrai, and Samira~Ebrahimi Kahou.
\newblock Reinforcement learning for sequence design leveraging protein language models.
\newblock \emph{arXiv preprint arXiv:2407.03154}, 2024.

\bibitem[Wang et~al.(2026)Wang, Zhao, Zhou, Li, Liang, Shi, Zhao, Zhou, Zhang, Wang, et~al.]{wang2026repa}
Ziqiao Wang, Wangbo Zhao, Yuhao Zhou, Zekai Li, Zhiyuan Liang, Mingjia Shi, Xuanlei Zhao, Pengfei Zhou, Kaipeng Zhang, Zhangyang Wang, et~al.
\newblock Repa works until it doesn’t: Early-stopped, holistic alignment supercharges diffusion training.
\newblock \emph{Advances in Neural Information Processing Systems}, 38:\penalty0 136854--136887, 2026.

\bibitem[Wang et~al.(2025)Wang, Fan, Guo, Nguyen, Ji, and Liu]{wang2025proteinzero}
Ziwen Wang, Jiajun Fan, Ruihan Guo, Thao Nguyen, Heng Ji, and Ge~Liu.
\newblock Proteinzero: Self-improving protein generation via online reinforcement learning.
\newblock \emph{arXiv preprint arXiv:2506.07459}, 2025.

\bibitem[Watson et~al.(2023)Watson, Juergens, Bennett, Trippe, Yim, Eisenach, Ahern, Borst, Ragotte, Milles, et~al.]{watson2023novo}
Joseph~L Watson, David Juergens, Nathaniel~R Bennett, Brian~L Trippe, Jason Yim, Helen~E Eisenach, Woody Ahern, Andrew~J Borst, Robert~J Ragotte, Lukas~F Milles, et~al.
\newblock De novo design of protein structure and function with rfdiffusion.
\newblock \emph{Nature}, 620\penalty0 (7976):\penalty0 1089--1100, 2023.

\bibitem[Xue et~al.(2025{\natexlab{a}})Xue, Kubaney, Guo, Min, Liu, Yang, and Baker]{xue2025improving}
Fanglei Xue, Andrew Kubaney, Zhichun Guo, Joseph~K Min, Ge~Liu, Yi~Yang, and David Baker.
\newblock Improving protein sequence design through designability preference optimization.
\newblock \emph{arXiv preprint arXiv:2506.00297}, 2025{\natexlab{a}}.

\bibitem[Xue et~al.(2025{\natexlab{b}})Xue, Wu, Gao, Kong, Zhu, Chen, Liu, Liu, Guo, Huang, et~al.]{xue2025dancegrpo}
Zeyue Xue, Jie Wu, Yu~Gao, Fangyuan Kong, Lingting Zhu, Mengzhao Chen, Zhiheng Liu, Wei Liu, Qiushan Guo, Weilin Huang, et~al.
\newblock Dancegrpo: Unleashing grpo on visual generation.
\newblock \emph{arXiv preprint arXiv:2505.07818}, 2025{\natexlab{b}}.

\bibitem[Yang et~al.(2026)Yang, Wang, Lee, Zhang, Courbet, Juergens, Wang, Schlichthaerle, Abedi, Ragotte, et~al.]{yang2026past}
Wei Yang, Shunzhi Wang, Gyu~Rie Lee, Jason~Z Zhang, Alexis Courbet, David Juergens, Xinru Wang, Thomas Schlichthaerle, Mohamad Abedi, Robert Ragotte, et~al.
\newblock The past, present and future of de novo protein design.
\newblock \emph{Nature}, 652\penalty0 (8112):\penalty0 1139--1152, 2026.

\bibitem[Zhang et~al.(2022)Zhang, Shine, Pyle, and Zhang]{zhang2022us}
Chengxin Zhang, Morgan Shine, Anna~Marie Pyle, and Yang Zhang.
\newblock Us-align: universal structure alignments of proteins, nucleic acids, and macromolecular complexes.
\newblock \emph{Nature methods}, 19\penalty0 (9):\penalty0 1109--1115, 2022.

\bibitem[Zheng et~al.(2026)Zheng, Chen, Ye, Wang, Zhang, Jiang, Su, Ermon, Zhu, and Liu]{zheng2026diffusionnft}
Kaiwen Zheng, Huayu Chen, Haotian Ye, Haoxiang Wang, Qinsheng Zhang, Kai Jiang, Hang Su, Stefano Ermon, Jun Zhu, and Ming-Yu Liu.
\newblock Diffusionnft: Online diffusion reinforcement with forward process.
\newblock In \emph{International Conference on Learning Representations}, volume 2026, pp.\  134129--134150, 2026.

\end{thebibliography}
\bibliographystyle{iclr2027_conference}

\newpage
\appendix
\addtocontents{toc}{\protect\setcounter{tocdepth}{2}}
\renewcommand{\contentsname}{\protect\centering Appendix}
\tableofcontents
\clearpage

\section{Extended Related Work}
\label{app:related_work}

\textbf{Generative Protein Structure and Interaction Design.}
Generative protein-design methods have progressed from backbone generation to joint sequence--structure co-generation, and more recently to all-atom modeling of biomolecular interactions. RFDiffusion~\citep{watson2023novo} introduced diffusion-based protein backbone generation and demonstrated conditional design for motif scaffolding, symmetric assemblies, and protein binders. RFDiffusion2~\citep{ahern2026atom} extended this framework to atom-level enzyme active-site scaffolding by conditioning generation on catalytic-residue identities and target atomic geometries. Subsequent work moved beyond backbone-only generation to jointly model protein sequence and structure. ProteinGenerator~\citep{lisanza2025multistate} performs joint sequence--structure generation using a RoseTTAFold-based diffusion model. Discrete Flow Models (DFMs)~\citep{campbell2024generative} introduce a multimodal flow framework that jointly generates continuous structures and discrete sequences through coupled continuous and discrete flows. More recent models further extend generation to complete biomolecular complexes. RFDiffusion3~\citep{butcher2025novo} performs all-atom generation of biomolecular interactions, BoltzGen~\citep{stark2025boltzgen} develops a unified all-atom framework for binder design across diverse target classes, and \complexa{}~\citep{didi2026scaling} jointly models explicit $C_\alpha$ coordinates and non-$C_\alpha$ residue latents. These systems are commonly deployed in generate--score--filter pipelines, where sampled candidates are evaluated using structural confidence, geometric constraints, or energy-based metrics.

\textbf{Reinforcement and Preference Optimization for Protein Design.} Reinforcement learning and preference optimization have been used to adapt protein generators toward different objectives. Early work primarily considered sequence-level optimization. Subramanian et al.~\citep{subramanian2024reinforcement} learn a mutation policy for protein sequence design, using protein language models or periodically updated proxy models to provide rewards for biological plausibility. ProteinZero~\citep{wang2025proteinzero} instead applies online reinforcement learning to an inverse-folding model, combining structure-based feedback from ESMFold, a learned $\Delta\Delta G$ predictor, reference-policy regularization, and embedding-level diversity regularization to improve designability, stability, and sequence diversity. Designability preference optimization~\citep{xue2025improving} constructs preference pairs from AlphaFold-predicted structural quality and fine-tunes LigandMPNN using DPO and residue-level DPO, thereby aligning sequence generation more directly with the likelihood of folding into the intended backbone. \rev{VIDD~\citep{su2026iterative} further studies reward-guided fine-tuning of diffusion models for biomolecular design, including protein and DNA sequence optimization. It uses off-policy roll-ins and value-guided iterative distillation, approximating intermediate-state values through rewards on denoised predictions.} More recently, PocketX~\citep{fan2025pocketx} extends online reinforcement learning beyond sequence-only generation by applying GRPO to ligand-conditioned pocket structure--sequence co-design, optimizing properties such as Vina binding score and evolutionary plausibility.

\textbf{Group-Relative Optimization for Diffusion and Flow Models.} Group Relative Policy Optimization compares multiple samples generated under the same condition and normalizes rewards within the group, avoiding a separately trained value model~\citep{shao2024deepseekmath}. Recent work has extended group-relative optimization from autoregressive models to diffusion and flow-based generators. DanceGRPO~\citep{xue2025dancegrpo} treats the denoising process as a sequence of policy decisions for visual generation. Flow-GRPO~\citep{liu2026flow} applies online reinforcement learning to flow-matching models through stochastic sampling and trajectory-level policy optimization. These methods retain information along the generation trajectory and compute policy updates from denoising decisions. DGPO~\citep{luo2025reinforcing} instead performs direct group preference optimization from completed samples by re-noising final outputs and comparing their denoising losses under online and reference policies. \rev{DiffusionNFT~\citep{zheng2026diffusionnft} proposes an alternative forward-process diffusion RL objective that contrasts positive- and negative-reward generations through flow matching. Like DGPO, it primarily addresses how reward signals are incorporated into policy optimization, rather than how additional high-reward training examples are discovered.}

\textbf{Search and Test-Time Compute for Generative Design.} Search and test-time computation improve generative design by allocating additional computation to promising candidates. Protein-design pipelines often combine stochastic generation with structure prediction, energy evaluation, filtering, sequence redesign, or iterative refinement~\citep{watson2023novo,butcher2025novo,stark2025boltzgen}. \complexa{} applies beam search within the generative process by branching intermediate flow states, completing multiple stochastic continuations, scoring the resulting structures, and retaining high-performing branches~\citep{didi2026scaling}. More broadly, search-generated outputs can be reused as supervision through self-training or policy distillation, in which samples produced using a stronger or more computationally expensive procedure are transferred into a cheaper model.

\paragraph{Search-Augmented Policy Improvement.}
A related line of work combines reinforcement learning with supervised updates on high-quality samples discovered through search or policy sampling. In game playing, AlphaGo Zero and Expert Iteration use tree search to construct improved action targets that are subsequently distilled into the policy network, separating expensive search from the policy that generalizes its discoveries~\citep{silver2017mastering,anthony2017thinking}. Similar ideas have appeared in language-model post-training. ReST generates candidate outputs from the current policy and reuses reward-filtered samples for further training~\citep{gulcehre2023reinforced}. RAFT and Best-of-$N$ distillation explicitly fine-tune models toward high-reward generations selected from larger candidate sets~\citep{dong2023raft,sessa2025bond}. These approaches illustrate a broader principle in which additional computation is used to identify better-than-typical samples and the resulting examples are subsequently incorporated into the model, reducing the need to reproduce the same search procedure at inference time. \rev{P-GRAFT~\citep{anil2026fine} extends rejection-sampling fine-tuning by selecting high-reward trajectories and using their intermediate noisy states to shape the denoising distribution.}

\section{Qualitative Examples}
\label{app:qualitative_examples}

\begin{figure*}[t]
    \centering
    \includegraphics[width=\textwidth]{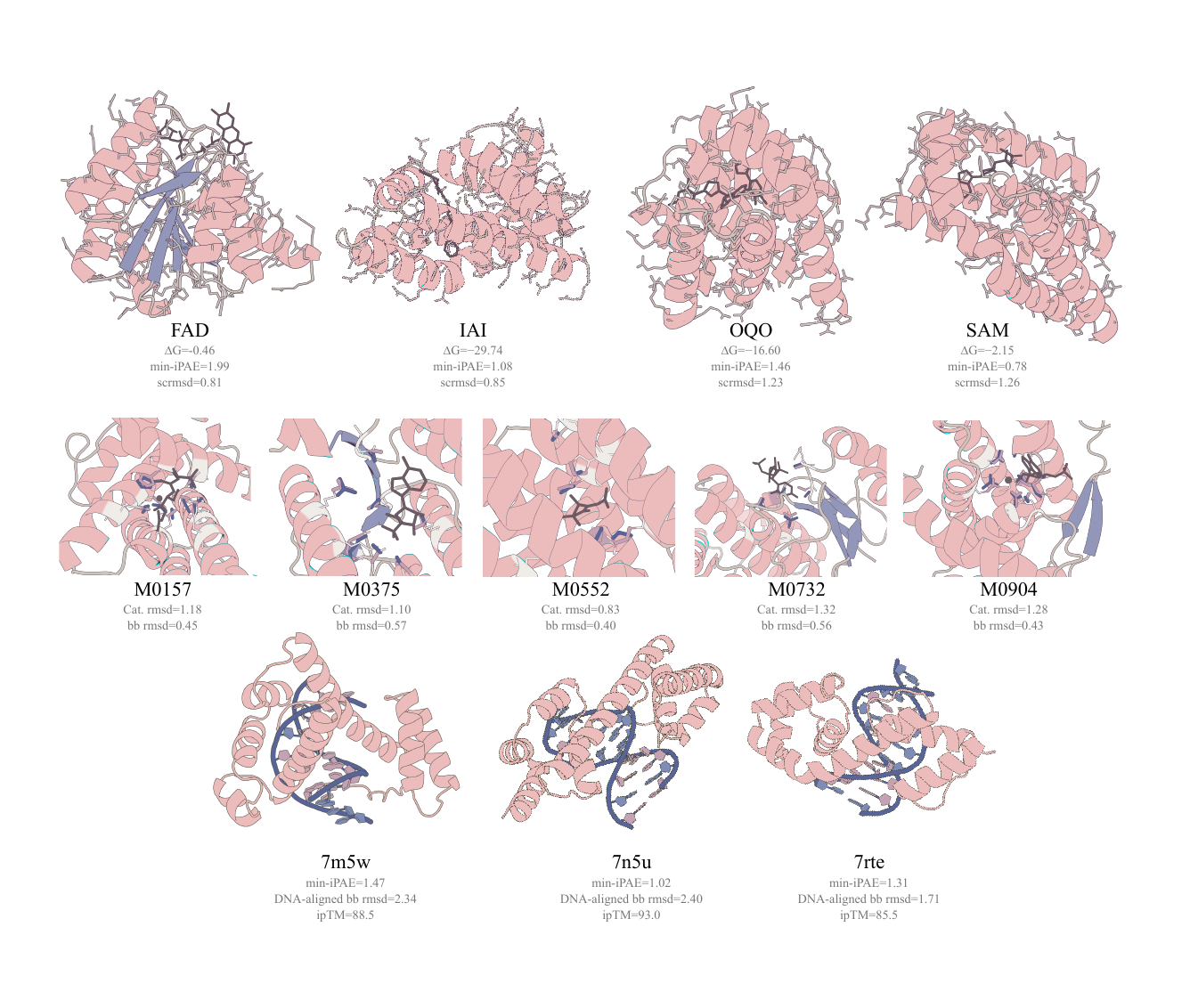}
    \caption{
    Representative SARP-generated designs under standard sampling.
    \textbf{Top:} small-molecule binder designs for FAD, IAI, OQO, and SAM.
    \textbf{Middle:} enzyme-design examples for M0157, M0375, M0552, M0732, and M0904.
    \textbf{Bottom}: DNA-binder examples for 7m5w, 7n5u, and 7rte.
    }
    \label{fig:sarp_visualization}
\end{figure*}

Figure~\ref{fig:sarp_visualization} shows some designs generated by SARP under standard sampling for small-molecule binder, \rev{enzyme-design, and DNA-binder design tasks.}

\section{Background on the Base Protein Generator}
\label{app:complexa_background}

\complexa{}~\citep{didi2026scaling} is a fully atomistic conditional protein generator built on the partially latent flow-matching architecture of La-Proteína~\citep{geffner2025proteina}. It jointly generates a protein sequence and its all-atom structure while conditioning on a molecular design target, such as a protein surface, small molecule, or prescribed catalytic motif. The original framework combines a pretrained generative prior with inference-time optimization methods, including best-of-$N$ sampling, beam search, Feynman--Kac steering, and Monte Carlo tree search. In this work, we use a pretrained base model that follows the \complexa{} architecture~\citep{didi2026scaling} as the base policy and study how its sampling distribution can instead be improved through reinforcement post-training.

\paragraph{Partially latent all-atom representation.}
For a protein of length $L$, \complexa{} separates the representation into explicit $C_\alpha$ coordinates and continuous residue-level latents:
\begin{equation}
\mathbf{x}
=
\left(
\mathbf{x}^{\mathrm{bb}},
\mathbf{x}^{\mathrm{lat}}
\right),
\qquad
\mathbf{x}^{\mathrm{bb}}
\in
\mathbb{R}^{L\times 3},
\qquad
\mathbf{x}^{\mathrm{lat}}
\in
\mathbb{R}^{L\times d_z}.
\label{eq:complexa_representation}
\end{equation}
Here, $\mathbf{x}^{\mathrm{bb}}$ contains the explicit $C_\alpha$ coordinates and each latent vector encodes the amino-acid identity and the remaining non-$C_\alpha$ atomic geometry of its residue, including backbone N, C, and O atoms and residue-specific sidechains. The representation is obtained from a variational autoencoder with encoder
\begin{equation}
E:
\left(
\mathbf{x}^{\mathrm{bb}},
\mathbf{x}^{\neg \mathrm{bb}},
\mathbf{s}
\right)
\mapsto
\mathbf{x}^{\mathrm{lat}},
\end{equation}
and decoder
\begin{equation}
D:
\left(
\mathbf{x}^{\mathrm{bb}},
\mathbf{x}^{\mathrm{lat}}
\right)
\mapsto
\left(
\hat{\mathbf{x}}^{\neg \mathrm{bb}},
\hat{\mathbf{s}}
\right),
\end{equation}
where $\mathbf{s}$ denotes the amino-acid sequence and $\mathbf{x}^{\neg \mathrm{bb}}$ denotes the non-$C_\alpha$ coordinates in an Atom37 representation. This converts the mixed discrete--continuous all-atom generation problem into a fixed-size continuous representation per residue.

\paragraph{Coupled flow matching.}
After training the autoencoder, \complexa{} models the joint distribution of explicit $C_\alpha$ coordinates and residue latents using flow matching. For modality $m\in\{\mathrm{bb},\mathrm{lat}\}$, a clean endpoint $\mathbf{x}_1^m$ is paired with a Gaussian prior sample $\mathbf{x}_0^m$ and interpolated as
\begin{equation}
\mathbf{x}_{t_m}^m
=
(1-t_m)\mathbf{x}_0^m
+
t_m\mathbf{x}_1^m,
\qquad
\mathbf{u}^m
=
\mathbf{x}_1^m-\mathbf{x}_0^m.
\label{eq:complexa_flow_path}
\end{equation}
The backbone and latent modalities may use separate interpolation times and schedules. A shared transformer denoiser receives the complete coupled state and jointly predicts the two velocity fields,
\begin{equation}
\left(
v_\theta^{\mathrm{bb}},
v_\theta^{\mathrm{lat}}
\right)
=
v_\theta
\left(
\mathbf{x}_{t_{\mathrm{bb}}}^{\mathrm{bb}},
\mathbf{x}_{t_{\mathrm{lat}}}^{\mathrm{lat}},
t_{\mathrm{bb}},
t_{\mathrm{lat}},
C
\right),
\end{equation}
where $C$ denotes the target and other design conditions. The corresponding training objective is
\begin{equation}
\mathcal{L}_{\mathrm{FM}}
=
\mathbb{E}
\left[
\left\|
v_\theta^{\mathrm{bb}}
-
\mathbf{u}^{\mathrm{bb}}
\right\|^2
+
\left\|
v_\theta^{\mathrm{lat}}
-
\mathbf{u}^{\mathrm{lat}}
\right\|^2
\right].
\label{eq:complexa_fm}
\end{equation}
Although the two output modalities have distinct targets and schedules, they are predicted from the same joint state. Consequently, both flows jointly determine the decoded sequence and all-atom geometry.

\paragraph{Coupled stochastic sampling.}
Generation begins from independent Gaussian prior states for the explicit $C_\alpha$ coordinates and the non-$C_\alpha$ residue latents. Although the two modalities are evolved jointly by a shared denoiser, we use the same modality-specific time schedules as \complexa{} for the backbone and latent variables, with the $C_\alpha$ coordinates denoised more rapidly than the residue latents. For modality $m\in\{\mathrm{bb},\mathrm{lat}\}$, the predicted flow velocity $v_\theta^m$ is converted into the score of the corresponding intermediate distribution, denoted by $s_\theta^m$, and sampling follows the SDE
\begin{equation}
d\mathbf{x}_{t}^{m}
=
\left[
v_\theta^{m}
\left(
\mathbf{x}_{t},t,C
\right)
+
g_m(t)
s_\theta^{m}
\left(
\mathbf{x}_{t},t,C
\right)
\right]dt
+
\sqrt{2g_m(t)\lambda_{\mathrm{noise}}^{m}}\,
d\mathbf{W}_{t}^{m},
\label{eq:complexa_sde_sampling}
\end{equation}
where $g_m(t)$ controls the score-correction and diffusion strength and \(\lambda_{\mathrm{noise}}^{m}<1\) scales the diffusion variance, yielding low-temperature stochastic sampling. Following the official \complexa{} implementation, stochastic noise is disabled near the clean endpoint and sampling switches to a deterministic low-temperature tail in which the recovered score is rescaled before being converted back to a velocity field. This retains stochastic exploration over most of the trajectory while avoiding additional random perturbations immediately before decoding. Once both modalities reach their terminal states, the generated pair $\left(\hat{\mathbf{x}}^{\mathrm{bb}},\hat{\mathbf{x}}^{\mathrm{lat}}\right)$ is passed through the frozen autoencoder decoder, which reconstructs the non-$C_\alpha$ Atom37 coordinates and predicts the amino-acid identity of each residue, generating a jointly generated protein sequence and all-atom structure.

\paragraph{Search over coupled sampling trajectories.}
The original \complexa{} framework applies inference-time search directly to the partially latent sampling process. A beam element is the complete coupled state
\begin{equation}
\mathbf{x}_{t}
=
\left(
\mathbf{x}_{t}^{\mathrm{bb}},
\mathbf{x}_{t}^{\mathrm{lat}}
\right),
\end{equation}
rather than a backbone-only structure. At each search stage, every retained state is copied into multiple branches, and each branch is advanced through several stochastic denoising steps using independently sampled noise. Each intermediate branch is then rolled out to the terminal backbone--latent state, decoded into a clean all-atom structure--sequence pair, and evaluated using a downstream reward. The highest-scoring intermediate states are retained as the beam for the next stage. In the original framework, this procedure is used only at inference time and must be repeated independently for every design target.

\section{Details of the small molecule binders training dataset}
\label{app:dataset}

We provide an overview of the composition of the Plinder subset used for post-training in Figure~\ref{fig:plinder_subset}. 
An example input condition provided to the base generator for rollout generation is:
\begin{verbatim}
input structure: 7mfx__1__1.A__1.E.cif
ligand name: ZFJ
protein length: 133
\end{verbatim}

\begin{figure}[t]
    \centering
    \includegraphics[width=\textwidth]{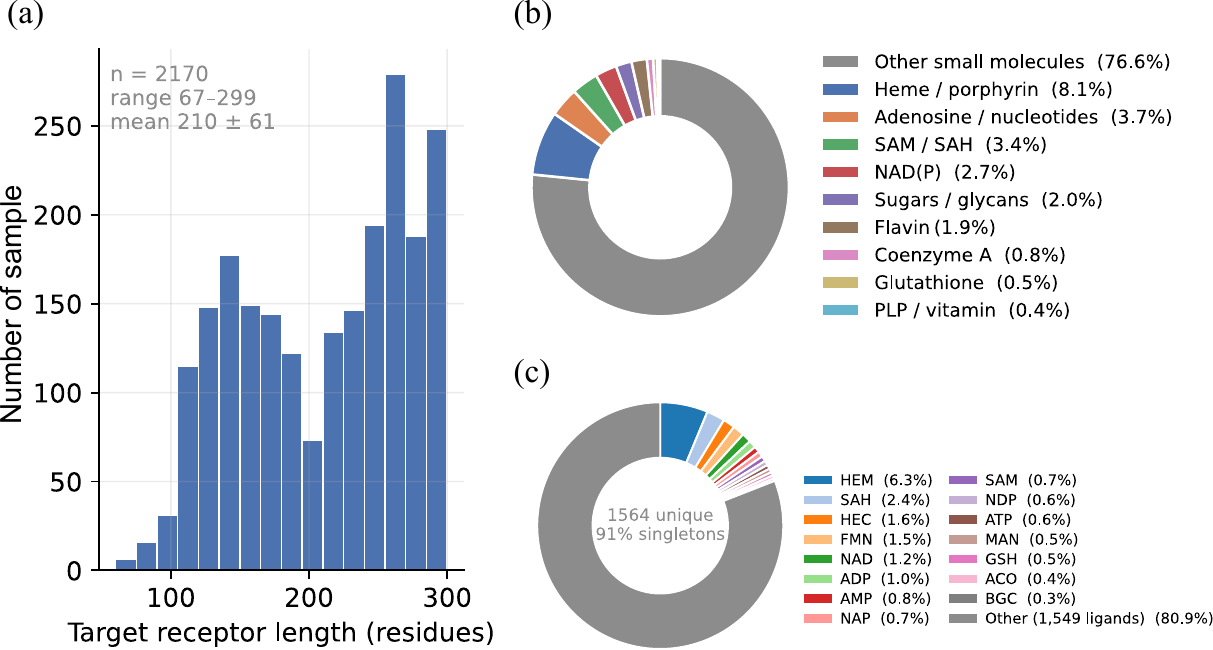}
    \caption{
    \textbf{Composition of the Plinder subset used for small-molecule binder post-training.}
    \textbf{(a)} Distribution of target receptor lengths across 2{,}170 systems, covering small-to-medium single-domain proteins with lengths ranging from 67 to 299 residues.
    \textbf{(b)} Ligand functional classes.
    \textbf{(c)} Frequencies of the top-15 ligand codes, with all remaining ligands grouped as ``Other,'' illustrating the long-tailed ligand diversity of the dataset: 1{,}564 unique ligands, 91\% singletons, and no single ligand dominating the training set.
    }
    \label{fig:plinder_subset}
\end{figure}

\paragraph{Evaluation-ligand overlap and benchmark scope.}
We follow the established RFdiffusionAA~\citep{krishna2024generalized}/RFdiffusion3~\citep{butcher2025novo} small-molecule benchmark comprising FAD, SAM, IAI, OQO. Importantly, this benchmark was not designed as a strict unseen-ligand split: RFdiffusionAA explicitly evaluates FAD and SAM despite their frequent occurrence in its training set, while IAI and OQO were chosen as ligands more distant from the training distribution; RFdiffusion3 subsequently uses the same four-ligand benchmark. Accordingly, ligand-identity overlap for FAD and SAM is consistent with the established evaluation protocol rather than unique to our post-training setup.

In our setting, repeated ligand identity also does not imply duplication of the same conditioning example. Conditioning uses the experimentally observed ligand coordinates from each protein--ligand complex, so occurrences of the same chemical component can correspond to different bound conformations, protein environments, and interaction geometries. We therefore interpret this benchmark as evaluating post-training effectiveness across a mixture of in-distribution and more distribution-shifted ligand conditions, rather than as a strict zero-shot test of unseen ligand identities.

\section{Detailed Reward Implementation}
\label{app:reward}

We organize the reward functions into four groups: general structural
safeguards shared across tasks, diversity reward, small-molecule binder rewards, and
enzyme-design rewards. Task-specific rewards are standardized within
each rollout group before combination and structural-validity penalties
are applied separately to demote geometrically invalid samples.

\subsection{General Structural Rewards}
\label{app:general_rewards}

\paragraph{General structural-validity penalties.}
To prevent the policy from improving task rewards through structurally degenerate solutions, we apply one-sided penalties for backbone discontinuity, invalid decoded sidechains, backbone clashes, and protein--ligand clashes. For rollout sample $g$, let $f_g^{\mathrm{bb}}$ denote the chain-break-free backbone fraction, $f_g^{\mathrm{sc}}$ the valid-sidechain fraction, $f_g^{\mathrm{bb\text{-}clash}}$ the backbone-clash fraction, and $f_g^{\mathrm{lig\text{-}clash}}$ the ligand-clash fraction.

The chain-break-free fraction measures the proportion of consecutive C$\alpha$ pairs whose distances remain within the valid backbone range. The valid-sidechain fraction measures the proportion of residues whose decoded sidechain atoms satisfy the required chemical and geometric validity checks. The backbone-clash and ligand-clash fractions measure the proportions of generated atoms involved in protein--protein and protein--ligand steric overlaps, respectively.

We define the structural-validity penalty for rollout $g$ as
\begin{equation}
\begin{aligned}
p^{(g)}
=
\lambda_{\mathrm{geom}}
\Big[
&
\big(\tau_{\mathrm{bb}}-f_g^{\mathrm{bb}}\big)_+
+
\big(\tau_{\mathrm{sc}}-f_g^{\mathrm{sc}}\big)_+
\\
&
+
\big(
f_g^{\mathrm{bb\text{-}clash}}
-
\tau_{\mathrm{bb\text{-}clash}}
\big)_+
+
\big(
f_g^{\mathrm{lig\text{-}clash}}
-
\tau_{\mathrm{lig\text{-}clash}}
\big)_+
\Big],
\end{aligned}
\label{eq:geometry_penalty}
\end{equation}
where $(x)_+=\max(0,x)$. We use
\begin{equation}
\tau_{\mathrm{bb}}=0.90,
\qquad
\tau_{\mathrm{sc}}=0.80,
\qquad
\tau_{\mathrm{bb\text{-}clash}}=0.05,
\qquad
\tau_{\mathrm{lig\text{-}clash}}=0,
\qquad
\lambda_{\mathrm{geom}}=1.0,
\end{equation}
The same thresholds are used for both small-molecule binder and enzyme-design post-training.

In other words, structures with less than 90\% backbone continuity, less than 80\% valid sidechains, more than 5\% backbone clashes, and any ligand clashes are penalized. Samples satisfying all four criteria receive no structural-validity penalty.

\paragraph{Structural-diversity reward.}
Group-relative optimization can progressively concentrate probability mass on structurally similar high-reward solutions. To discourage within-group redundancy, we define an additional group-level diversity reward from pairwise structural similarity among the $G$ policy rollouts. Unlike the task-specific reward, this term depends on the full rollout group and is therefore computed only after all $G$ structures have been generated. For generated structures $\{\mathcal S_1,\dots,\mathcal S_G\}$, we extract the designed protein chain and compute the symmetric pairwise TM-score matrix
\begin{equation}
T_{ij}
=
\operatorname{TM}\!\left(\mathcal S_i,\mathcal S_j\right)
\in [0,1],
\qquad
T_{ij}=T_{ji},
\qquad
T_{ii}=1.
\label{eq:tm_matrix}
\end{equation}
We compute TM-score using \texttt{US-align}~\citep{zhang2022us}, with length normalization averaged over the two structures and larger $T_{ij}$ indicates greater structural similarity. We then convert pairwise similarity into a kernelized similarity score,
\begin{equation}
k_{ij}
=
\exp\left(
-\frac{(1-T_{ij})^2}{\gamma}
\right),
\label{eq:diversity_kernel}
\end{equation}
and define the diversity reward for rollout $i$ as
\begin{equation}
r_{\mathrm{div},i}
=
-\frac{1}{G-1}
\sum_{j\neq i}
k_{ij},
\qquad
r_{\mathrm{div},i}\in[-1,0].
\label{eq:diversity_reward}
\end{equation}
A sample that is highly similar to the rest of the rollout group receives $r_{\mathrm{div},i}$ closer to $-1$, whereas a structurally distinct sample receives a value closer to $0$, so higher values correspond to greater within-group structural novelty. The diversity reward is standardized within the rollout group in the same manner as the task-specific reward heads, with weight $w_{\mathrm{div}}$. Search-generated candidates are excluded from the pairwise similarity matrix, so the diversity reward is computed only over samples generated by the policy.

\subsection{Small-Molecule Binder Rewards}
\label{app:binder_rewards}

\paragraph{Interface binding-energy reward.} \label{app:binding_energy_gate}
The binding-energy reward measures whether the generated protein forms a
favorable physical interface with the fixed ligand. Before evaluating the
energy, we apply a contact gate to ensure that the ligand is physically
engaged by the generated protein.

From the protein--ligand heavy-atom coordinates, we compute the minimum
intermolecular distance $d_{\min}$, the ligand--pocket centroid distance
$d_{\mathrm{cen}}$, and the number of contacting protein residues
$n_{\mathrm{c}}$ with at least one heavy atom within $5\,\text{\AA}$ of the
ligand. A structure passes the gate when
\begin{equation}
\mathrm{pass}
=
\big(d_{\min}<4.5\,\text{\AA}\big)
\wedge
\big(d_{\mathrm{cen}}<8\,\text{\AA}\big)
\wedge
\big(n_{\mathrm{c}}\geq 8\big).
\label{eq:contact_gate}
\end{equation}
Structures that fail the gate are not assigned a favorable binding-energy
reward and are ranked below physically engaged interfaces. The gate prevents
the policy from exploiting separated-interface energy by placing the protein
far from the ligand. The thresholds were selected from the empirical distributions of these geometric statistics in reference protein-ligand complexes, where the calibration procedure and supporting analysis are provided in Appendix~\ref{app:contact-gate}.

For structures that pass the contact gate, we compute the PyRosetta
separated-interface energy
\begin{equation}
\Delta G
=
E_{\mathrm{complex}}
-
E_{\mathrm{separated}}
\label{eq:binding_energy}
\end{equation}
using \texttt{InterfaceAnalyzerMover} with the
\texttt{beta\_nov16} score function. Before evaluation, we locally use minimization on the interface for protein residues within $8\,\text{\AA}$ of the ligand to reduce measurement noise. Lower $\Delta G$ indicates a more favorable predicted
interface.

We map the energy to a bounded higher-is-better reward:
\begin{equation}
r_{\mathrm{bind}}
=
\tanh\left(
-\frac{\Delta G-c}{s}
\right),
\qquad
c=5,
\qquad
s=10.
\label{eq:binding_reward}
\end{equation}
This transformation preserves the ordering of interface energies and
limits the influence of extreme Rosetta values.

\paragraph{RF3 interface-confidence reward.}
A generated binder should not only have favorable energy in its generated
conformation, but should also refold into a confident realization of the
intended protein--ligand interface. We therefore use RF3
protein--ligand interface predicted aligned error as an additional reward
signal.

For each rollout sample, we directly use the sequence generated by
the base model together with the fixed ligand and refold the complex using
RF3~\citep{corley2025accelerating}, with
$N_{\mathrm{steps}}=50$ and $n_{\mathrm{recycle}}=3$.

Let $\mathrm{PAE}^{\min}_{c^\star j}$ denote the minimum predicted aligned
error over atom or residue pairs spanning the designed chain $c^\star$ and
partner chain $j$. We define the symmetrized minimum interface PAE as
\begin{equation}
\mathrm{iPAE}_{\min}
=
\min_{j\neq c^\star}
\frac{1}{2}
\left(
\mathrm{PAE}^{\min}_{c^\star j}
+
\mathrm{PAE}^{\min}_{j c^\star}
\right).
\label{eq:rf3_ipae}
\end{equation}
Lower $\mathrm{iPAE}_{\min}$ indicates greater confidence in the relative
placement of the generated protein and ligand. We therefore define the
higher-is-better reward as
\begin{equation}
r_{\mathrm{RF3}}
=
-\mathrm{iPAE}_{\min}.
\label{eq:rf3_reward}
\end{equation}

\paragraph{Small-molecule binder reward combination.}
For binder post-training, we combine the binding-energy, RF3 confidence, and
diversity rewards after within-group standardization:
\begin{equation}
R_i^{\mathrm{binder}}
=
w_{\mathrm{bind}}
\widehat r_{\mathrm{bind},i}
+
w_{\mathrm{RF3}}
\widehat r_{\mathrm{RF3},i}
+
w_{\mathrm{div}}
\widehat r_{\mathrm{div},i},
\label{eq:binder_reward_combination}
\end{equation}
where $\widehat r$ denotes reward standardization within the rollout group.
The structural-validity penalty from
Equation~\ref{eq:geometry_penalty} is subsequently subtracted before the
final advantage normalization.

\subsection{Enzyme-Design Rewards}
\label{app:enzyme_rewards}

\paragraph{Catalytic-residue match reward.}
For enzyme design, the generated protein must recover the prescribed
identities of the catalytic residues. Let $\mathcal T_{\mathrm{cat}}$ denote
the set of catalytic motif positions, with generated residue identity
$\widehat a_k$ and prescribed residue identity $a_k^\star$ at catalytic
position $k$. We define
\begin{equation}
r_{\mathrm{cat\_id}}
=
\frac{1}{|\mathcal T_{\mathrm{cat}}|}
\sum_{k\in\mathcal T_{\mathrm{cat}}}
\mathbf{1}
\left[
\widehat a_k=a_k^\star
\right].
\label{eq:catalytic_match_reward}
\end{equation}
Thus, $r_{\mathrm{cat\_id}}\in[0,1]$ is the fraction of prescribed catalytic
residue identities recovered by the generated structure. A value of one
indicates an exact catalytic-residue match.

\paragraph{Catalytic sites and backbone RMSD rewards.}
We directly optimize the raw geometric metrics produced by the enzyme-design
evaluation pipeline, without additional nonlinear shaping. Let
$d_{\mathrm{cat}}$ denote the catalytic functional groups RMSD relative to the prescribed
active-site configuration, and let $d_{\mathrm{bb}}$ denote the backbone RMSD
of the \rev{generated protein structure} relative to its \rev{refolded} geometry.

Because lower RMSD values indicate more accurate active-site recovery, we
simply reverse their signs:
\begin{equation}
r_{\mathrm{cat\_rmsd}}
=
-d_{\mathrm{cat\_rmsd}},
\qquad
r_{\mathrm{bb}}
=
-d_{\mathrm{bb}}.
\label{eq:enzyme_rmsd_rewards}
\end{equation}
This preserves the exact ranking induced by the underlying RMSD metrics and
provides a direct optimization signal for ligand placement and catalytic-site
backbone geometry.

\paragraph{Enzyme reward combination.}
For enzyme-design post-training, we combine catalytic-residue recovery,
catalytic-residue RMSD, and backbone RMSD after within-group standardization:
\begin{equation}
R_i^{\mathrm{enzyme}}
=
w_{\mathrm{cat\_id}}
\widehat r_{\mathrm{cat\_id},i}
+
w_{\mathrm{cat\_rmsd}}
\widehat r_{\mathrm{cat\_rmsd},i}
+
w_{\mathrm{bb}}
\widehat r_{\mathrm{bb},i}
+
w_{\mathrm{div}}
\widehat r_{\mathrm{div},i}.
\label{eq:enzyme_reward_combination}
\end{equation}
The same general structural-validity penalty used for binder design,
including the ligand-clash term, is then subtracted before final
group-relative normalization. The diversity reward may additionally be
included as a lightly weighted regularizer when specified by the experiment.

\begingroup
\color{black}
\subsection{\rev{DNA-Binding Rewards}}
\label{app:dna_rewards}

\paragraph{Interface confidence reward.}
For DNA-binding protein design, we optimize the predicted
quality of the protein--DNA interface using the minimum
interfacial predicted aligned error (min-iPAE) obtained from RF3.
Let $d_{\mathrm{ipae}}$ denote the min-iPAE of the generated
protein--DNA complex. Since lower min-iPAE indicates higher
predicted interface confidence, we directly negate this metric:
\begin{equation}
r_{\mathrm{ipae}} = -d_{\mathrm{ipae}}.
\label{eq:dna_ipae_reward}
\end{equation}

\paragraph{DNA-aligned backbone RMSD reward.}
We additionally encourage consistency of the designed protein's
binding geometry after RF3 refolding. Let $d_{\mathrm{DNA\text{-}bb}}$
denote the DNA-aligned protein backbone RMSD between the generated
and RF3-refolded complexes, computed by first aligning their DNA
structures and then measuring the RMSD of the corresponding
protein backbone atoms. Since lower RMSD indicates better
preservation of the protein's position, orientation, and backbone
conformation relative to the DNA target, we define:
\begin{equation}
r_{\mathrm{DNA\text{-}bb}} = -d_{\mathrm{DNA\text{-}bb}}.
\label{eq:dna_backbone_reward}
\end{equation}

\paragraph{DNA-binding reward combination.}
Following the enzyme-design setting, we combine the two rewards
after within-group standardization:
\begin{equation}
R_i^{\mathrm{DNA}}
=
w_{\mathrm{ipae}} \widehat r_{\mathrm{ipae},i}
+
w_{\mathrm{DNA\text{-}bb}}
\widehat r_{\mathrm{DNA\text{-}bb},i}.
\label{eq:dna_reward_combination}
\end{equation}
Here, $\widehat r_{\mathrm{ipae},i}$ and
$\widehat r_{\mathrm{DNA\text{-}bb},i}$ denote the group-standardized rewards for candidate $i$. In our experiments, we used $w_{\mathrm{ipae}} = 1.0$ and $w_{\mathrm{DNA\text{-}bb}} = 0.6$.

\endgroup

\subsection{Reward Aggregation and Group-Relative Advantage}
\label{app:reward_aggregation}

Let $r_{k,i}$ denote task reward head $k$ for rollout sample $i$ in a group of
size $G$. Each reward head is standardized within the group:
\begin{equation}
\widehat r_{k,i}
=
\frac{
r_{k,i}-\mu_k
}{
\sigma_k+\epsilon
},
\qquad
\mu_k
=
\frac{1}{G}
\sum_{j=1}^{G}r_{k,j},
\qquad
\sigma_k
=
\operatorname{std}_{j}
\left(r_{k,j}\right).
\label{eq:reward_standardization}
\end{equation}
This normalization places heterogeneous metrics, such as Rosetta energy,
interface PAE, catalytic match, and RMSD, on comparable within-group scales.

Let
\begin{equation}
R_i
=
\sum_k
w_k\widehat r_{k,i}
\label{eq:combined_task_reward}
\end{equation}
denote the weighted sum of standardized task rewards. The structural-validity
penalty is normalized by its within-group standard deviation without
mean-centering:
\begin{equation}
\widetilde R_i
=
R_i
-
\frac{
p_i
}{
\sigma_p+\epsilon
},
\qquad
\sigma_p
=
\operatorname{std}_{j}(p_j).
\label{eq:penalty_adjusted_reward}
\end{equation}
Not mean-centering the penalty preserves the interpretation that valid
structures receive no geometric deduction, while invalid structures are only
demoted.

Finally, the penalty-adjusted score is standardized within the rollout group, clipped to obtain the final group-relative advantage, then recentered:
\begin{equation}
A_i
=
\operatorname{recenter}
\left[
\operatorname{clip}
\left(
\frac{
\widetilde R_i-\mu_{\widetilde R}
}{
\sigma_{\widetilde R}+\epsilon
},
-5,
5
\right)
\right],
\label{eq:final_group_advantage}
\end{equation}
where
\begin{equation}
\mu_{\widetilde R}
=
\frac{1}{G}
\sum_{j=1}^{G}\widetilde R_j,
\qquad
\sigma_{\widetilde R}
=
\operatorname{std}_{j}
\left(\widetilde R_j\right).
\end{equation}

This two-stage construction first balances task rewards with different units
and then converts their aggregate into a condition-specific relative
preference signal. Applying the geometric penalty before the final
normalization ensures that structurally invalid samples are consistently
demoted relative to valid candidates generated under the same condition.

\section{Derivation of the Contact-Gate Thresholds}
\label{app:contact-gate}

The interface binding-energy reward is protected by a \emph{contact gate} to ensure that the ligand is physically engaged by the generated protein before the Rosetta energy is evaluated. Without this gate, the optimizer can exploit a degenerate solution in which the generated protein moves away from the ligand, yielding a near-zero interface energy that can outrank poorly scored interacting candidates. Samples that fail the contact gate skip Rosetta reward evaluation and instead receive a fixed low binding reward, $r_{\mathrm{bind}}=-1.2$, which is below the minimum value of the tanh-scaled binding reward, $-1$.

Concretely, a design passes the gate only if all three conditions hold:
\begin{equation}
\label{eq:contact-gate}
\mathrm{pass}
=
\big(d_{\min} < d_{\min}^{\ast}\big)
\wedge
\big(d_{\mathrm{cen}} < d_{\mathrm{cen}}^{\ast}\big)
\wedge
\big(n_{\mathrm{c}} \ge n_{\mathrm{c}}^{\ast}\big),
\end{equation}
where $d_{\min}$ is the minimum protein--ligand heavy-atom distance, $d_{\mathrm{cen}}$ is the distance between the ligand centroid and the centroid of the predicted pocket residues, and $n_{\mathrm{c}}$ is the number of protein residues with at least one heavy atom within $5\,\text{\AA}$ of the ligand.

We set the contact-gate thresholds to
\[
(d_{\min}^{\ast}, d_{\mathrm{cen}}^{\ast}, n_{\mathrm{c}}^{\ast})
=
(4.5\,\text{\AA}, 8\,\text{\AA}, 8).
\]
These values were calibrated from the empirical distribution of native protein--ligand contacts. Specifically, we computed $d_{\min}$, $d_{\mathrm{cen}}$, and $n_{\mathrm{c}}$ for all $N=13{,}528$ ground-truth complexes in the Plinder dataset and chose thresholds near the tails of the native distributions. This calibration makes the gate permissive for genuine protein--ligand interfaces while rejecting non-contacting or weakly contacting generated structures. Table~\ref{tab:contact-gate-stats} summarizes the native distributions and the corresponding pass rates.

\begin{table}
\centering
\caption{
Distribution of native protein--ligand contact statistics over $N=13{,}528$ training complexes and the fraction of native complexes satisfying each calibrated threshold. The thresholds are chosen near the tails of the native distributions so that genuine binders are largely retained while non-contacting designs are rejected.
}
\label{tab:contact-gate-stats}
\small
\begin{tabular}{lccccccccc}
\toprule
Quantity & Unit & Min & $p_5$ & $p_{10}$ & Median & $p_{90}$ & Max & Threshold & Native pass \\
\midrule
$d_{\min}$             & \AA{} & 0.14 & 1.61 & 1.80 & 2.60 & 2.95 & 4.45  & $<4.5$   & $100.0\%$ \\
$d_{\mathrm{cen}}$     & \AA{} & 0.04 & 0.55 & 0.75 & 2.12 & 3.95 & 17.19 & $<8$     & $99.8\%$  \\
$n_{\mathrm{c}}$       & --    & 1    & 6    & 9    & 17   & 25   & 46    & $\ge 8$  & $92.9\%$  \\
\bottomrule
\end{tabular}
\end{table}

The two distance thresholds are intentionally loose. The maximum native $d_{\min}$ is $4.45\,\text{\AA}$, so the $4.5\,\text{\AA}$ cutoff admits essentially all native complexes. Similarly, the $8\,\text{\AA}$ centroid-distance cutoff is well above the native $90^{\text{th}}$ percentile of $3.95\,\text{\AA}$ and mainly serves as a sanity check against grossly displaced ligands. The most selective condition is the contact-count threshold. Requiring $n_{\mathrm{c}}\ge 8$ lies near the lower tail of the native distribution, between $p_5=6$ and $p_{10}=9$, and retains $92.9\%$ of native pockets. This criterion penalizes designs that give up binding the ligand but remains permissive enough to avoid discarding most realistic binding-site geometries.

\section{Additional Method Details}
\label{app:method_details}

This appendix provides implementation details omitted from Section~\ref{sec:method}. Specifically, we summarize the complete optimization procedure and report the implementation choices required to reproduce SARP, including repeated endpoint re-noising, modality-specific masking and loss normalization, the reference-policy update schedule, reward-guided beam-search implementation, reward-normalization edge cases, and default training hyperparameters.

\subsection{Complete SARP Training Procedure}
\label{app:sarp_algorithm}

Algorithm~\ref{alg:sarp_detail} summarizes one optimization step of \sarp{}. Rollout generation and reward-guided beam search are performed without gradient tracking. Only the detached final endpoints are freshly re-noised to construct the DGPO and Search-SFT objectives. Reference-policy updates are applied after each optimizer step following the schedule described in Appendix~\ref{app:reference_policy}.

\begin{algorithm}[!t]
\caption{\sarp{} algorithm}
\label{alg:sarp_detail}
\begin{algorithmic}[1]
\Require Pretrained policy $\pi_{\theta}$, dataset $\mathcal D$, rollout group size $G$, re-noising samples $M$, search schedule $\lambda_{\mathrm{SFT}}(n)$
\State Initialize $\theta$ from pretrained model and set $\theta_{\mathrm{ref}}\leftarrow\theta$
\For{optimizer step $n=1,\ldots,N$}
    \State Sample a design condition $\mathcal C\sim\mathcal D$
    \State Generate rollout endpoints $\{\mathbf{x}_1^{(g)}\}_{g=1}^{G}\sim\pi_{\theta}(\cdot\mid\mathcal C)$ from independent initial noise
    \State Evaluate task rewards and structural-validity penalties
    \State Compute group-relative advantages
    \State Set $\mathcal L_{\mathrm{DGPO}}\leftarrow 0$ and $\mathcal L_{\mathrm{ref}}\leftarrow 0$
    \For{$s=1,\ldots,M$}
        \State Sample $t_s\sim\mathcal U[0.1,1.0)$
        \State Re-noise all endpoints using modality-specific corruption shared across group members
        \State Compute online and reference DSM losses for the backbone and latent flows
        \State Compute detached modality-specific denoising gaps
        \State Compute a detached group-level sigmoid weight from the advantage-weighted gaps
        \State Accumulate the weighted online DSM loss into $\mathcal L_{\mathrm{DGPO}}$
        \State Accumulate velocity-field regularization into $\mathcal L_{\mathrm{ref}}$
    \EndFor
    \State Average $\mathcal L_{\mathrm{DGPO}}$ and $\mathcal L_{\mathrm{ref}}$ over the $M$ re-noising samples
    \If{$\lambda_{\mathrm{SFT}}(n)>0$}
        \State Run reward-guided beam search under condition $\mathcal C$
        \State Retain searched endpoints satisfying the experiment-specific acceptance criterion
        \State Re-noise accepted endpoints and compute $\mathcal L_{\mathrm{SFT}}$; set it to zero if none are accepted
    \Else
        \State Set $\mathcal L_{\mathrm{SFT}}\leftarrow 0$
    \EndIf
    \State $\mathcal L_{\mathrm{SARP}}\leftarrow\mathcal L_{\mathrm{DGPO}}+\beta_{\mathrm{ref}}\mathcal L_{\mathrm{ref}}+\lambda_{\mathrm{SFT}}(n)\mathcal L_{\mathrm{SFT}}$
    \State Update $\theta$ using $\nabla_{\theta}\mathcal L_{\mathrm{SARP}}$
    \If{$n=N_{\mathrm{warm}}$}
        \State Re-anchor the reference policy: $\theta_{\mathrm{ref}}\leftarrow\theta$
    \ElsIf{$n>N_{\mathrm{warm}}$}
        \State Update $\theta_{\mathrm{ref}}\leftarrow\alpha\theta_{\mathrm{ref}}+(1-\alpha)\theta$
    \EndIf
\EndFor
\end{algorithmic}
\end{algorithm}

\subsection{Endpoint Re-noising Details}
\label{app:renoising}

For each rollout group, the DGPO and reference objectives are evaluated on
$M=8$ independently sampled flow times
\[
t_s\sim\mathcal U[0.1,1.0),
\qquad s=1,\ldots,M.
\]

For every sampled time and modality, fresh prior states are constructed using the same noise sampling, centering, and masking operations as the pretrained \complexa{} flow model. The same corruption realization is shared across all rollout-group members for a fixed flow time and modality, while backbone and latent priors are sampled independently in their respective representation spaces.

\paragraph{Self-conditioning.}
DGPO denoising uses self-conditioning with probability $0.5$. A detached prediction of the clean endpoint is optionally fed back into the final velocity prediction.

\subsection{Modality-Specific Loss Normalization}
\label{app:masked_denoising}

The masked denoising loss for modality $m$ is normalized by both the number of valid variables and the feature dimension,
\begin{equation}
\ell_{\theta}^{(g,m)}
=
\frac{
\left\|
M_g^{(m)}
\odot
\left[
\mathbf v_\theta^m(\mathbf x_t^{(g)},t,\mathcal C)
-
\mathbf u^{(g,m)}
\right]
\right\|_2^2
}{
\max
\left[
(\sum_i M_{g,i}^{(m)})d_m,
1
\right]
}.
\end{equation}

The backbone loss is evaluated over generated, non-padded residues,

\[
M_g^{(\mathrm{bb})}
=
M_g^{(\mathrm{pad})},
\]

whereas the latent loss additionally excludes residues unsupported by the latent encoder,

\[
M_g^{(\mathrm{lat})}
=
M_g^{(\mathrm{pad})}
\odot
M_g^{(\mathrm{enc})}.
\]

Both the online--reference denoising gaps and the resulting DGPO sigmoid weight are detached from the computation graph, so gradients flow only through the online denoising losses. Unless otherwise stated, we use $\beta_{\mathrm{dpo}}=50$.

\subsection{Reference-Policy Schedule}
\label{app:reference_policy}

The reference policy is initialized from the pretrained base model checkpoint and remains fixed for the first
$N_{\mathrm{warm}}=20$
optimization steps. At the end of the warm-up stage, the reference is re-anchored to the current online policy and is subsequently updated after every optimization step using an exponential moving average,

\begin{equation}
\theta_{\mathrm{ref}}
\leftarrow
\alpha
\theta_{\mathrm{ref}}
+
(1-\alpha)\theta,
\qquad
\alpha=0.99.
\end{equation}

Reference parameters are never updated by gradient descent and are always evaluated without gradients.

\subsection{Reward-Guided Beam Search}
\label{app:search}

Beam search follows the inference procedure of \complexa{}~\citep{didi2026scaling}. Let
\[
0=s_0<s_1<\cdots<s_L=1
\]
denote the predefined branch points. At each branch point, every retained beam state is expanded into
$n_{\mathrm{branch}}$
stochastic continuations, which are integrated to the next branch point. Each partial trajectory is then completed to the final flow time using the standard stochastic sampler and evaluated with a task-specific search score. The highest-scoring partial states are retained for the next search stage.

Branching is performed jointly on the coupled backbone and latent representations. To combine multiple objectives, each raw metric is first linearly rescaled onto a common $[0,10]$ interval using fixed task-specific bounds and then aggregated with fixed weights,
\begin{equation}
S
=
\sum_i
w_i\,
\operatorname{clip}
\!\left(
10\,
\frac{x_i-l_i}{u_i-l_i},
\,0,\,10
\right),
\label{eq:search_score_general}
\end{equation}
where $x_i$ is the raw metric, $[l_i,u_i]$ specifies its rescaling range (reversed for lower-is-better metrics), and $w_i$ is its search weight. Unlike DGPO rewards, which are normalized within each rollout group, these score transformations use fixed global ranges.

For small-molecule binder design, the shaped binding reward
$r_{bind}\in[-1,1]$ and RF3 min-iPAE reward $r_{RF3}\in[-30,0]$~\AA\ are linearly rescaled to $[0,10]$, giving

\begin{equation}
S_{\mathrm{binder}}
=
\operatorname{clip}
\!\left(
10\frac{r_{bind}-(-1)}{1-(-1)},
0,10
\right)
+
\operatorname{clip}
\!\left(
10\frac{30-min\_iPAE}{30},
0,10
\right).
\label{eq:sm_binder_search_score}
\end{equation}

For enzyme design, the search score combines catalytic-residue recovery $r_{cat\_id}$, backbone RMSD $r_{bb}$, and catalytic-motif all-atom RMSD $r_{cat\_rmsd}$. Using weights $(1,1,2)$ and fixed rescaling ranges $[0,1]$, $[4,0]$~\AA, and $[3,0]$~\AA, respectively, we use
\begin{equation}
\begin{aligned}
S_{\mathrm{enzyme}}
= \operatorname{clip}\!\big(10*\,r_{cat\_id},\,0,\,10\big) +
\operatorname{clip}\!\Big(10\,\frac{4-d_{bb}}{4},\,0,\,10\Big) +
2\,
\operatorname{clip}\!\Big(10\,\frac{3-d_{cat\_rmsd}}{3},\,0,\,10\Big).
\end{aligned}
\label{eq:enzyme_search_score}
\end{equation}

Beam-search trajectories are never differentiated through. Only accepted final endpoints are detached and used as Search-SFT targets, where intermediate beam states are never supervised directly.

\subsection{Matching the Effective Endpoint-Supervision Dose}
\label{app:sft_dose_matching}

To construct a controlled comparison between search-derived SARP and SARP-rollout, we match the effective amount of endpoint supervision received by the two variants. A naive approach would match the number of supervised endpoints per optimization step. However, this does not match the effective SFT gradient in our implementation because per-sample SFT weights are normalized to sum to one within each distributed rank:
\begin{equation}
\mathcal L_{\mathrm{SFT}}^{(r)}
=
\sum_{i=1}^{N_r}
w_i^{(r)} \ell_i^{(r)},
\qquad
\sum_{i=1}^{N_r} w_i^{(r)} = 1,
\end{equation}
for any rank $r$ with at least one accepted endpoint. Consequently, a rank supervising one endpoint and a rank supervising multiple endpoints contribute comparable loss scale, but a rank with no accepted endpoint contributes zero SFT gradient.

With data-parallel training over $N_{rank}$ ranks, the resulting SFT gradient can be written as
\begin{equation}
g_{\mathrm{SFT}}
=
\frac{1}{N_{rank}}
\sum_{r=1}^{N_{rank}} g_r
=
\frac{n_{\mathrm{fire}}}{N_{rank}}
\,\bar g_{\mathrm{fire}}
=
d\,\bar g_{\mathrm{fire}},
\end{equation}
where $n_{\mathrm{fire}}$ is the number of ranks receiving at least one supervision target, $d=n_{\mathrm{fire}}/N_{rank}$ is the firing duty cycle, and $\bar g_{\mathrm{fire}}$ denotes the average gradient over firing ranks. Thus, the effective SFT gradient scale is primarily controlled by the fraction of firing rank-steps rather than by the raw number of accepted endpoints on each firing rank.

This distinction matters because search-derived SARP and SARP-Rollout have different natural firing behavior. Search-derived supervision is applied only when beam search produces an endpoint satisfying the rollout-relative acceptance criterion, so its firing duty cycle is generally below one and varies across targets. In contrast, selecting the top-$k$ endpoints from the on-policy rollout group always produces supervision targets unless explicitly throttled. Without correction, SARP-Rollout would therefore receive a systematically larger supervised gradient.

We match the two variants using two quantities measured from the corresponding search-derived SARP run. First, we set the rollout supervision duty cycle to
\begin{equation}
d
=
\Pr\!\left(N_{\mathrm{accept}}>0\right),
\end{equation}
so that SARP-Rollout receives supervised updates at the same expected frequency as search-derived SARP. Second, we set the number of rollout endpoints supervised on a firing event to
\begin{equation}
k
\approx
\mathbb E
\left[
N_{\mathrm{accept}}
\mid
N_{\mathrm{accept}}>0
\right],
\end{equation}
matching the typical number of supervision targets presented when search supervision fires. The duty cycle $d$ controls the effective supervised-gradient magnitude, whereas $k$ controls the breadth of the distilled endpoint set. Both quantities are measured separately for each target from the corresponding SARP trajectory rather than treated as global constants.

For example, on M0552, search-derived SARP fires on $82.9\%$ of rank-steps during the matched supervision window, with a mean of $5.31$ accepted endpoints conditional on firing. We therefore use $d=0.829$ and $k=5$ for the corresponding SARP-Rollout control. Across the target-specific enzyme experiments, the measured firing duty cycle varies substantially across targets. For M0157, M0375, M0552, M0732, and M0904, the configured firing duty cycles are 0.833, 0.375, 0.829, 0.787, and 0.750, respectively. The duty cycles reported here are the values used to configure each SARP-Rollout control. Re-measuring the corresponding SARP runs over their full length gives 0.821 (M0157), 0.820 (M0552) and 0.836 (M0732). The control's realized firing rate is within 2 s.e. of its configured value in all five cases.The corresponding mean numbers of accepted endpoints conditional on firing are 5.79, 1.54, 5.31, 5.33, and 5.04, leading us to use rollout target counts k=6,2,5,5, and 5, respectively. The associated search beam widths are 8,2,8,8, and 8, with replace-k values 8,2,8,8, and 8. Without duty-cycle matching, an always-firing SARP-Rollout control would receive approximately 1.20×, 2.67×, 1.21×, 1.27×, and 1.33× the effective SFT gradient of the corresponding search-derived SARP runs.

\subsection{Reward-Normalization Edge Cases}
\label{app:reward_normalization_details}

Only ordinary on-policy rollout samples participate in DGPO reward normalization. Search-generated samples are excluded from the computation of reward means, standard deviations, and group-relative advantages. If the within-group standard deviation of any reward component is below $10^{-6}$, its normalized contribution is set to zero, preventing numerically unstable preference signals. Missing or unevaluable reward terms are excluded from the corresponding normalization statistics. If a rollout provides no valid reward signal, it contributes no DGPO or reference-regularization update.

\subsection{Default Training Configuration}
\label{app:training_details}

Table~\ref{tab:sarp_default_hparams} summarizes the default hyperparameters shared across all experiments. Task-specific reward weights, search configurations, acceptance thresholds, search-supervision schedules, and training lengths are reported in the corresponding experimental sections.

\begin{table}[t]
\centering
\caption{Default \sarp{} training configuration.}
\label{tab:sarp_default_hparams}
\begin{tabular}{ll}
\toprule
\textbf{Hyperparameter} & \textbf{Value} \\
\midrule
Local rollout group size $G$ & 32 \\
Distributed training GPUs & 8 NVIDIA L40 \\
Learning rate & $3\times10^{-6}$ \\
Rollout sampler & \complexa{} stochastic sampler \\
Standard rollout steps & 400 \\
Re-noising samples per group $M$ & 8 \\
Re-noising time range & $[0.1,1.0)$ \\
DGPO self-conditioning probability & $0.5$ \\
Advantage clipping range & $[-5,5]$ \\
DGPO scale $\beta_{\mathrm{dpo}}$ & 50 \\
Reference regularization weight $\beta_{\mathrm{ref}}$ & 0.05 \\
Fixed-reference warm-up $N_{\mathrm{warm}}$ & 20 steps \\
EMA reference coefficient $\alpha$ & 0.99 \\
\bottomrule
\end{tabular}
\end{table}

All reported evaluations use the standard stochastic \complexa{} sampler without beam search. Beam search is therefore used only during post-training to improve exploration and construct Search-SFT targets, and is not required during inference.

\subsection{Training horizon and checkpoint selection}
We use different checkpointing protocols for the two experimental settings because they serve different evaluation purposes. For small-molecule binder optimization, RL-based methods are trained under a fixed maximum horizon of 200 optimization steps to provide a common update budget for cross-method comparison. In contrast, each enzyme target is optimized independently and exhibits a different convergence rate. For DGPO and SARP, we select the checkpoint with the highest per-rollout training reward before a substantial diversity collapse, identified by a steep drop in the diversity reward. The duration of endpoint supervision in SARP is \rev{an emperical hyparameter during training},  determined separately and is shortened once such a diversity decline is observed. Online Search-SFT has no RL reward signal, so its training is stopped once the supervised training loss has converged. Consequently, the enzyme training lengths vary across targets and methods and should be interpreted as target-specific selected checkpoints rather than compute-matched budgets. The final 100-generation evaluation in Table~\ref{tab:ame_summary_all} is performed only after checkpoint selection and is not used to choose the reported checkpoint.

\section{Full Results and Additional Analysis for Small-Molecule Binder Design}
\label{app:full_sm_binder}

\begin{figure}[t]
    \centering
    \includegraphics[width=0.8\textwidth]{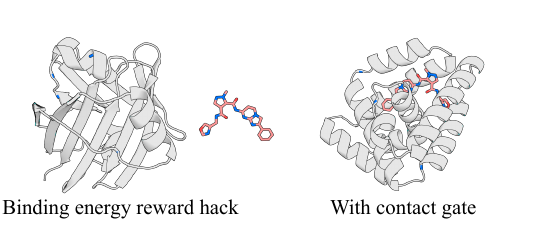}
    \caption{\textbf{Prevention of binding-energy reward hacking.} Without contact gating, a generated protein can remain separated from the ligand yet obtain a deceptively favorable separated-interface energy (left). Contact gating prevents this shortcut and promotes physically interacting protein--ligand complexes (right).}

    \label{fig:contact_gate_hacking}
\end{figure}

The complete per-ligand results for small-molecule binder design are reported in Table~\ref{tab:binding_rf3_splits_top30}, where for SARP beam search we set $n_{branches}$ = 4 and beam width = 2. We additionally provide the qualitative analysis of binding-energy reward hacking in Figure~\ref{fig:contact_gate_hacking}.

{\scriptsize
\setlength{\tabcolsep}{3pt}
\renewcommand{\arraystretch}{1.12}

\begin{longtable}{llcc|rrrrrr}
\caption{\textbf{Per-ligand comparison under the Binding Energy + RosettaFold3 min-iPAE reward.}
RL-based methods are compared under a maximum training budget of 200 optimization steps. scRMSD denotes backbone C$\alpha$ RMSD to the RF3 refold, ligRMSD denotes C$\alpha$-aligned ligand-pose RMSD, and diversity is measured by mean pairwise USalign TM-score (lower is more diverse).}
\label{tab:binding_rf3_splits_top30}\\

\toprule
\multirow{2}{*}{\textbf{Method}}
& \multirow{2}{*}{\textbf{Lig.}}
& \multicolumn{2}{c|}{\textbf{Configuration}}
& \multicolumn{6}{c}{\textbf{Evaluation}} \\
\cmidrule(lr){3-4}
\cmidrule(l){5-10}

& &
\textbf{RL}
& \makecell{\textbf{Search}\\\textbf{Sup.}}
& \multicolumn{1}{c}{\makecell{\textbf{$\Delta G$}\\\textbf{REU} $\downarrow$}}
& \multicolumn{1}{c}{\makecell{\textbf{min-iPAE}\\\textbf{\AA} $\downarrow$}}
& \multicolumn{1}{c}{\makecell{\textbf{pLDDT}\\$\uparrow$}}
& \multicolumn{1}{c}{\makecell{\textbf{scRMSD}\\\textbf{\AA} $\downarrow$}}
& \multicolumn{1}{c}{\makecell{\textbf{ligRMSD}\\\textbf{\AA} $\downarrow$}}
& \multicolumn{1}{c}{\makecell{\textbf{Div.}\\\textbf{meanTM} $\downarrow$}} \\
\midrule
\endfirsthead

\caption[]{\textbf{Per-ligand comparison under the Binding Energy + RosettaFold3 min-iPAE reward} (continued).}\\
\toprule
\multirow{2}{*}{\textbf{Method}}
& \multirow{2}{*}{\textbf{Lig.}}
& \multicolumn{2}{c|}{\textbf{Configuration}}
& \multicolumn{6}{c}{\textbf{Evaluation}} \\
\cmidrule(lr){3-4}
\cmidrule(l){5-10}

& &
\textbf{RL}
& \makecell{\textbf{Search}\\\textbf{Sup.}}
& \multicolumn{1}{c}{\makecell{\textbf{$\Delta G$}\\\textbf{REU} $\downarrow$}}
& \multicolumn{1}{c}{\makecell{\textbf{min-iPAE}\\\textbf{\AA} $\downarrow$}}
& \multicolumn{1}{c}{\makecell{\textbf{pLDDT}\\$\uparrow$}}
& \multicolumn{1}{c}{\makecell{\textbf{scRMSD}\\\textbf{\AA} $\downarrow$}}
& \multicolumn{1}{c}{\makecell{\textbf{ligRMSD}\\\textbf{\AA} $\downarrow$}}
& \multicolumn{1}{c}{\makecell{\textbf{Div.}\\\textbf{meanTM} $\downarrow$}} \\
\midrule
\endhead

\midrule
\multicolumn{10}{r}{\textit{Continued on next page}}\\
\endfoot

\bottomrule
\endlastfoot

\rowcolor{gray!10}
\multicolumn{10}{l}{\textbf{Base model}} \\
& FAD & -- & -- & 10.40 & 4.07 & 73.44 & 1.87 & 10.57 & 0.379 \\
& IAI & -- & -- & -9.09 & 9.41 & 61.53 & 6.11 & 11.46 & 0.327 \\
& OQO & -- & -- & 2.96 & 6.33 & 66.33 & 4.31 & 9.27 & 0.329 \\
& SAM & -- & -- & 3.18 & 3.46 & 76.08 & 2.16 & 8.16 & 0.368 \\

\rowcolor{gray!10}
\multicolumn{10}{l}{\textbf{GRPO}} \\
& FAD & \checkmark & -- & 4.24 & 4.00 & 74.29 & 2.15 & 10.51 & 0.362 \\
& IAI & \checkmark & -- & -12.61 & 9.29 & 60.92 & 5.45 & 10.79 & 0.332 \\
& OQO & \checkmark & -- & -5.90 & 6.36 & 65.62 & 5.79 & 10.45 & 0.333 \\
& SAM & \checkmark & -- & 0.36 & 4.10 & 76.49 & 1.70 & 7.97 & 0.366 \\

\rowcolor{gray!10}
\multicolumn{10}{l}{\textbf{DGPO}} \\
& FAD & \checkmark & -- & 1.64 & 3.42 & 77.33 & 1.46 & 10.72 & 0.495 \\
& IAI & \checkmark & -- & -13.40 & 7.52 & 70.71 & 2.83 & 9.90 & 0.370 \\
& OQO & \checkmark & -- & -7.02 & 4.05 & 76.17 & 1.76 & 8.09 & 0.352 \\
& SAM & \checkmark & -- & 1.69 & 3.09 & 78.69 & 1.42 & 9.77 & 0.516 \\

\rowcolor{gray!10}
\multicolumn{10}{l}{\textbf{Online Search-SFT ($\lambda_{\mathrm{DGPO}}$=0)}} \\
& FAD & -- & \checkmark & 0.85 & 4.42 & 78.06 & 1.27 & 15.29 & 0.569 \\
& IAI & -- & \checkmark & -9.45 & 5.58 & 79.44 & 1.19 & 12.21 & 0.604 \\
& OQO & -- & \checkmark & -4.64 & 4.27 & 79.84 & 1.35 & 10.46 & 0.583 \\
& SAM & -- & \checkmark & 2.45 & 4.32 & 79.82 & 1.36 & 12.67 & 0.551 \\


\newpage
\rowcolor{purple!10}
\multicolumn{10}{l}{\textbf{SARP (full supervision)}} \\
& FAD & \checkmark & \checkmark & -1.05 & 3.44 & 78.74 & 1.13 & 8.94 & 0.385 \\
& IAI & \checkmark & \checkmark & -25.69 & 4.41 & 77.27 & 1.22 & 6.53 & 0.432 \\
& OQO & \checkmark & \checkmark & -16.63 & 2.77 & 79.92 & 1.31 & 5.47 & 0.414 \\
& SAM & \checkmark & \checkmark & -1.20 & 4.08 & 80.47 & 1.20 & 7.01 & 0.407 \\

\rowcolor{purple!10}
\multicolumn{10}{l}{\textbf{SARP (turn-off SFT @ step 90)}} \\
& FAD & \checkmark & \checkmark & -1.83 & 3.88 & 78.23 & 1.26 & 8.36 & 0.396 \\
& IAI & \checkmark & \checkmark & -26.64 & 4.51 & 76.79 & 1.39 & 6.67 & 0.449 \\
& OQO & \checkmark & \checkmark & -18.41 & 2.43 & 79.44 & 1.34 & 5.53 & 0.422 \\
& SAM & \checkmark & \checkmark & -3.88 & 6.28 & 79.73 & 1.24 & 8.02 & 0.418 \\

\rowcolor{purple!10}
\multicolumn{10}{l}{\textbf{SARP (turn-off SFT @ step 135)}} \\
& FAD & \checkmark & \checkmark & -2.36 & 4.02 & 76.99 & 1.32 & 8.17 & 0.402 \\
& IAI & \checkmark & \checkmark & -25.96 & 4.96 & 75.84 & 1.38 & 6.34 & 0.431 \\
& OQO & \checkmark & \checkmark & -18.29 & 3.09 & 78.17 & 1.44 & 5.64 & 0.417 \\
& SAM & \checkmark & \checkmark & -3.34 & 6.21 & 79.70 & 1.30 & 7.39 & 0.409 \\

\end{longtable}
}

\begingroup
\color{black}
\section{\rev{Generalization to Held-Out Small-Molecule Ligands}}
\label{app:heldout_ligands}

\textbf{Evaluation setup.}
To further evaluate whether SARP's post-training improvements generalize to unseen ligand identities, we evaluate five additional held-out ligands: MTX, OHT, CEF, CZH, and HEB. None of these ligands appears in dataset used for post-training. All methods are evaluated using their step-180 checkpoints without additional ligand-specific fine-tuning. Following the evaluation protocol in Section~4.1, we rank generated designs using the predefined combination of Rosetta binding energy and RF3 min-iPAE and report metrics on the top 30\% of ranked candidates. The complete per-ligand results are presented in Table~\ref{tab:heldout_ligands_full}.

\begin{table}[t]
\centering
\caption{\textbf{Generalization to five held-out small-molecule ligands.}
All post-trained methods use step-180 checkpoints trained on the same 2,170-system subset, excluding the five evaluation ligands. Results are reported on the top 30\% of ranked designs. Best and second-best results within each ligand are shown in bold and underlined, respectively. Lower meanTM indicates greater structural diversity.}
\label{tab:heldout_ligands_full}
\scriptsize
\setlength{\tabcolsep}{3pt}
\renewcommand{\arraystretch}{1.15}
\resizebox{\linewidth}{!}{%
\begin{tabular}{llrrrrrr}
\toprule
Ligand & Method
& $\Delta G$ $\downarrow$
& min-iPAE $\downarrow$
& scRMSD $\downarrow$
& ligRMSD $\downarrow$
& pLDDT $\uparrow$
& meanTM $\downarrow$ \\
\midrule

\multirow{5}{*}{MTX}
& Base model & 2.24 & 7.97 & 4.60 & \textbf{9.23} & 65.43 & \textbf{0.329} \\
& GRPO & \underline{-4.22} & 8.53 & 4.36 & 10.63 & 67.24 & \underline{0.340} \\
& DGPO & -0.27 & 6.74 & 1.68 & \underline{9.53} & 75.85 & 0.405 \\
& Online Search-SFT & 2.86 & \textbf{5.85} & \underline{1.26} & 10.89 & \underline{77.22} & 0.553 \\
\rowcolor{gray!10}
& \textbf{SARP} & \textbf{-7.62} & \underline{6.36} & \textbf{1.20} & 9.83 & \textbf{78.74} & 0.417 \\
\midrule

\multirow{5}{*}{OHT}
& Base model & -2.58 & 7.90 & 4.37 & 10.55 & 65.38 & \underline{0.335} \\
& GRPO & -8.85 & 7.51 & 4.14 & 10.78 & 67.46 & \textbf{0.332} \\
& DGPO & -8.05 & 6.05 & 2.45 & 12.22 & 72.73 & 0.349 \\
& Online Search-SFT & \underline{-11.84} & \underline{4.34} & \textbf{1.21} & \underline{7.95} & \underline{78.40} & 0.592 \\
\rowcolor{gray!10}
& \textbf{SARP} & \textbf{-18.93} & \textbf{3.28} & \underline{1.35} & \textbf{5.73} & \textbf{78.97} & 0.414 \\
\midrule

\multirow{5}{*}{CEF}
& Base model & 0.72 & 5.59 & 4.16 & \underline{7.54} & 71.85 & \textbf{0.331} \\
& GRPO & \underline{-2.45} & 5.80 & 2.76 & 7.88 & 72.46 & \underline{0.338} \\
& DGPO & -0.25 & 4.30 & 1.65 & 9.33 & 79.39 & 0.471 \\
& Online Search-SFT & 1.06 & \underline{3.42} & \underline{1.27} & 9.93 & \underline{81.13} & 0.583 \\
\rowcolor{gray!10}
& \textbf{SARP} & \textbf{-5.84} & \textbf{3.07} & \textbf{1.05} & \textbf{6.35} & \textbf{82.21} & 0.416 \\
\midrule

\multirow{5}{*}{CZH}
& Base model & -8.75 & 7.04 & 5.06 & 9.46 & 66.01 & \underline{0.332} \\
& GRPO & -12.55 & 8.05 & 4.90 & 9.53 & 64.84 & \textbf{0.329} \\
& DGPO & -9.73 & 5.50 & 2.17 & 9.15 & 74.82 & 0.373 \\
& Online Search-SFT & \underline{-13.12} & \underline{3.46} & \textbf{1.22} & \underline{7.30} & \underline{79.46} & 0.563 \\
\rowcolor{gray!10}
& \textbf{SARP} & \textbf{-23.92} & \textbf{2.95} & \underline{1.23} & \textbf{6.76} & \textbf{80.75} & 0.429 \\
\midrule

\multirow{5}{*}{HEB}
& Base model & -8.84 & 5.02 & 4.38 & \underline{9.52} & 65.36 & \textbf{0.334} \\
& GRPO & \underline{-13.46} & 4.87 & 4.13 & 10.49 & 63.90 & \underline{0.350} \\
& DGPO & -9.42 & 4.21 & 3.09 & 10.21 & 71.76 & 0.355 \\
& Online Search-SFT & -9.63 & \underline{4.07} & \textbf{1.41} & 11.29 & \underline{77.31} & 0.566 \\
\rowcolor{gray!10}
& \textbf{SARP} & \textbf{-13.66} & \textbf{2.92} & \underline{1.47} & \textbf{8.58} & \textbf{78.23} & 0.397 \\
\bottomrule
\end{tabular}%
}
\end{table}

\textbf{Generalization performance.}
Across these five held-out ligands, SARP consistently improves binding energy and several structural-quality metrics relative to the pretrained model. Averaged across the five ligands, SARP improves binding energy from $-3.44$ to $-13.99$ REU, reduces min-iPAE from $6.70$ to $3.72$ \AA, decreases backbone scRMSD from $4.51$ to $1.26$ \AA, and increases pLDDT from $66.81$ to $79.78$. SARP also reduces average ligand-pose RMSD from $9.26$ to $7.45$ \AA.

The improvements are observed across different unseen ligand identities. For example, SARP reduces binding energy from $-2.58$ to $-18.93$ REU on OHT, from $0.72$ to $-5.84$ REU on CEF, and from $-8.75$ to $-23.92$ REU on CZH. On CEF, SARP achieves the best performance among the compared methods across all five binding- and structure-quality metrics. On MTX, SARP substantially improves backbone self-consistency (scRMSD: $4.60 \rightarrow 1.20$ \AA), although its ligand-pose RMSD does not improve over the pretrained model.

\endgroup

\begingroup
\color{black}
\section{Generalization from Multi-Target Enzyme Post-Training}
\label{app:enzyme_generalization}

Our main enzyme-design experiments focus on target-specific post-training, where a separate model is optimized for each catalytic configuration. This setting provides a controlled evaluation of SARP's ability to satisfy challenging catalytic constraints. However, it does not establish whether improvements learned during post-training transfer to unseen enzyme-design tasks. We therefore investigate whether a single SARP model jointly post-trained on multiple enzyme targets can improve design performance on held-out targets without additional fine-tuning.

\paragraph{Dataset construction.}
We construct a general enzyme-design post-training dataset from Plinder protein--ligand complexes~\cite{durairaj2024plinder}, the same source dataset we use to construct the ligand binder post-training dataset in Appendix~\ref{app:dataset}. Rather than relying on annotated catalytic residues, we formulate ligand-conditioned motif-scaffolding tasks by identifying protein residues with side-chain atoms within 5~\AA{} of the ligand and randomly selecting between one and seven pocket residues as fixed motifs. The selected residues retain their identities and atomic coordinates, while the remaining protein structure and sequence are generated conditioned on the ligand and fixed motif.

We apply a series of filtering and validation steps to ensure that the resulting conditions are compatible with the all-atom generator. We first exclude complexes containing nucleic acids and retain structures with exactly one protein chain and fewer than 300 protein residues. We then require successfully parsed structures with a valid assembly, a non-solvent, non-protein ligand, and at least one pocket residue satisfying the 5~\AA{} side-chain contact criterion.

Additional filtering removes entries with missing ligands, invalid ligand coordinates, malformed residue identifiers, or incompatible structural annotations. Noncanonical amino acids are excluded from the fixed-residue specification, and entries with no valid fixed residues remaining are discarded. Finally, we reload the source structures and verify that every fixed residue and atom specified by the conditioning input exists in the corresponding structure.

This procedure yields 13,528 ligand-conditioned motif-scaffolding examples, with protein lengths ranging from 20 to 299 residues and our post-training used 512 among them, excluding the five enzyme targets (M0157, M0552, M0732, M0904, and M0375) we benchmarked. The resulting dataset provides diverse ligand environments and fixed-residue configurations for pooled SARP post-training without requiring experimentally annotated enzyme active sites.

\paragraph{Multi-target post-training.}
We jointly post-train a single Proteina-Complexa-based generator using SARP across the enzyme training targets. Unlike the target-specific experiments, which optimize a separate model for each catalytic configuration, this setting uses a shared model to learn from multiple enzyme-design conditions. All other training setups follow Section~\ref{sec:enzyme_exp}. We evaluate the pooled model at training step 83.

\paragraph{Generalization evaluation.}
We evaluate the resulting model on the same five held-out enzyme targets: M0157, M0552, M0732, M0904, and M0375. The same pooled checkpoint is used for all five targets without additional target-specific fine-tuning or inference-time search. Following the target-specific enzyme evaluation protocol in Section~\ref{sec:enzyme_exp}, we generate 100 designs per target and report catalytic-residue identity recovery, catalytic-site RMSD, backbone RMSD, ligand clash rate, pass rate, and the number of unique passing structural clusters. Unique passing designs are determined using Foldseek clustering at a TM-score threshold of 0.5.

\paragraph{Results.}
Table~\ref{tab:enzyme_pooled_generalization} compares the pretrained generator, target-specific DGPO and SARP, and the pooled SARP model evaluated without further adaptation. At training step 83, Pooled SARP improves upon the pretrained generator in pass rate, catalytic-site RMSD, backbone RMSD, and the number of unique passing structural clusters across all five enzyme targets.

Averaged across targets, Pooled SARP increases the pass rate from 15.0\% to 29.2\% and the number of unique passing clusters from 11.2 to 21.4 per 100 designs. It also reduces average catalytic-site RMSD from 2.87 to 2.01~\AA{} and backbone RMSD from 1.51 to 0.85~\AA{}. The largest pass-rate improvement occurs on M0904, where Pooled SARP achieves 61\% compared with 21\% for the pretrained model.

Nevertheless, these improvements remain below those of target-specific SARP, which achieves an average pass rate of 69.4\% and 42.2 unique passing clusters. This suggests that pooled ligand-conditioned motif post-training can yield transferable improvements in enzyme design, while target-specific adaptation remains beneficial for satisfying challenging catalytic constraints.

\begin{table*}[t]
\centering
\caption{
\textbf{Generalization from pooled ligand-conditioned motif post-training.}
Pooled SARP is jointly post-trained on 512 Plinder-derived ligand-conditioned motif-scaffolding examples and evaluated on five enzyme-design targets without additional fine-tuning. Target-specific DGPO and SARP are included as reference comparisons. All results use 100 standard generations per target without inference-time search. Unique pass denotes the number of structurally distinct passing clusters under Foldseek clustering at a TM-score threshold of 0.5. For target-specific SARP, training steps are reported as total steps (search-supervised steps).
}
\label{tab:enzyme_pooled_generalization}
\scriptsize
\setlength{\tabcolsep}{3pt}
\renewcommand{\arraystretch}{1.05}
\resizebox{\textwidth}{!}{%
\begin{tabular}{llccccccc}
\toprule
Target & Method & Train \#step
& Cat. match $\uparrow$
& Cat. RMSD $\downarrow$ (\AA)
& BB RMSD $\downarrow$ (\AA)
& Lig. clash $\downarrow$
& Pass $\uparrow$
& Unique pass $\uparrow$ \\
\midrule

\multirow[c]{4}{*}{M0157}
& Base & -- & 0.999 & 2.74 & 1.77 & 0.001\% & 18\% & 17 \\
& DGPO & 170 & 1.000 & 1.66 & 0.63 & 0.001\% & 57\% & 33 \\
& SARP & 90(30) & 1.000 & 1.34 & 0.58 & 0.003\% & 74\% & 43 \\
\rowcolor{gray!10}
& \textbf{Pooled SARP} & 83 & 0.997 & 1.83 & 0.66 & 0.007\% & 31\% & 27 \\

\midrule

\multirow[c]{4}{*}{M0552}
& Base & -- & 0.998 & 3.09 & 1.52 & 0.004\% & 11\% & 7 \\
& DGPO & 120 & 0.998 & 1.62 & 0.74 & 0.015\% & 60\% & 40 \\
& SARP & 90(30) & 1.000 & 1.36 & 0.57 & 0.003\% & 72\% & 54 \\
\rowcolor{gray!10}
& \textbf{Pooled SARP} & 83 & 1.000 & 1.84 & 0.69 & 0.007\% & 27\% & 21 \\

\midrule

\multirow[c]{4}{*}{M0732}
& Base & -- & 0.998 & 2.95 & 1.49 & 0.008\% & 20\% & 17 \\
& DGPO & 100 & 0.990 & 1.53 & 0.97 & 0.021\% & 62\% & 42 \\
& SARP & 60(20) & 1.000 & 1.11 & 0.58 & 0.006\% & 89\% & 44 \\
\rowcolor{gray!10}
& \textbf{Pooled SARP} & 83 & 0.996 & 2.22 & 1.02 & 0.032\% & 21\% & 18 \\

\midrule

\multirow[c]{4}{*}{M0904}
& Base & -- & 1.000 & 2.39 & 1.28 & 0.000\% & 21\% & 12 \\
& DGPO & 120 & 0.999 & 1.61 & 0.99 & 0.005\% & 75\% & 47 \\
& SARP & 140(20) & 1.000 & 1.20 & 0.60 & 0.000\% & 88\% & 52 \\
\rowcolor{gray!10}
& \textbf{Pooled SARP} & 83 & 0.999 & 1.65 & 0.97 & 0.003\% & 61\% & 35 \\

\midrule

\multirow[c]{4}{*}{M0375}
& Base & -- & 0.999 & 3.18 & 1.49 & 0.011\% & 5\% & 3 \\
& DGPO & 110 & 1.000 & 2.26 & 1.15 & 0.006\% & 18\% & 16 \\
& SARP & 80(20) & 1.000 & 1.91 & 0.63 & 0.008\% & 24\% & 18 \\
\rowcolor{gray!10}
& \textbf{Pooled SARP} & 83 & 1.000 & 2.49 & 0.91 & 0.010\% & 6\% & 6 \\

\midrule

\multirow[c]{4}{*}{\textbf{Average}}
& Base & -- & 0.999 & 2.87 & 1.51 & 0.005\% & 15.0\% & 11.2 \\
& DGPO & -- & 0.997 & 1.74 & 0.90 & 0.010\% & 54.4\% & 35.6 \\
& SARP & -- & 1.000 & 1.38 & 0.59 & 0.004\% & 69.4\% & 42.2 \\
\rowcolor{gray!10}
& \textbf{Pooled SARP} & 83 & 0.998 & 2.01 & 0.85 & 0.012\% & 29.2\% & 21.4 \\

\bottomrule
\end{tabular}%
}
\end{table*}

\endgroup

\begingroup
\color{black}

\section{\rev{Computational Cost and Amortization Analysis}}
\label{app:computational_cost}

We quantify computational cost using three complementary measures: generator function evaluations (NFEs), reward-oracle calls, and GPU-hours. NFEs and reward-oracle calls quantify the computational workloads associated with generation and reward evaluation, respectively, while GPU-hours capture the overall computational cost of the implemented pipeline. We report both the additional cost of search-augmented post-training and the inference-time savings obtained by amortizing search through post-training.

\subsection{Per-Step Computational Cost}

DGPO and SARP-Rollout generate 32 ordinary rollouts per distributed rank at each optimization step. With 400 denoising steps per rollout, this requires 12,800 generator NFEs and 32 reward-oracle calls per rank-step. SARP-Rollout reuses high-reward endpoints from these ordinary rollouts for direct supervision and therefore incurs no additional generation or reward-evaluation calls.

During search-supervised optimization steps, SARP additionally performs four rounds of reward-guided beam search with four stochastic branches per beam. Each candidate advances by a 100-step segment and is then completed to the final flow time for reward evaluation before pruning. For beam width $W$, advancing the branches requires
\[
N_{\mathrm{advance}}
=4 \times 4W \times 100
=1{,}600W
\]
generator NFEs. Completing the intermediate candidates for reward evaluation requires
\[
N_{\mathrm{completion}}
=4W(300+200+100+0)
=2{,}400W
\]
additional NFEs. Including the ordinary on-policy rollouts, the total generator cost per search-supervised rank-step is therefore
\[
N_{\mathrm{SARP}}
=12{,}800+4{,}000W.
\]

\begin{table}[t]
\centering
\small
\resizebox{\linewidth}{!}{%
\begin{tabular}{lrrrrr}
\toprule
Method & Structures & NFEs & NFE mult. & Oracle calls & Oracle mult. \\
\midrule
DGPO & 32 & 12,800 & $1.00\times$ & 32 & $1.00\times$ \\
SARP-Rollout & 32 & 12,800 & $1.00\times$ & 32 & $1.00\times$ \\
SARP ($W=2$) & 64 & 20,800 & $1.625\times$ & 66 & $2.06\times$ \\
SARP ($W=8$) & 160 & 44,800 & $3.50\times$ & 168 & $5.25\times$ \\
\bottomrule
\end{tabular}%
}
\caption{\textbf{Per-rank-step generator and reward-evaluation costs.} SARP costs correspond to optimization steps with search supervision enabled. Generator NFEs include the completion of intermediate search candidates for reward evaluation before pruning. Multipliers are relative to DGPO.}
\label{tab:compute_per_step}
\end{table}

As shown in Table~\ref{tab:compute_per_step}, SARP requires $1.625\times$ and $3.50\times$ the generator NFEs of DGPO at beam widths $W=2$ and $W=8$, respectively, with corresponding reward-oracle multipliers of $2.06\times$ and $5.25\times$. Once search supervision is disabled, SARP returns to the same generation and reward-evaluation workload as DGPO.

\subsection{Measured Training GPU-Hours}

We measure training costs across representative runs using eight GPUs and report aggregate GPU-hours per optimization step in Table~\ref{tab:compute_gpu_step}. For SARP, the reported per-step costs correspond to the phase in which search supervision is enabled.

\begin{table}[t]
\centering
\small
\begin{tabular}{llr}
\toprule
Domain & Method & GPU-h / step \\
\midrule
Enzyme & DGPO & 3.12 \\
Enzyme & SARP-Rollout & 2.60 \\
Enzyme & SARP ($W=2$) & 4.10 \\
Enzyme & SARP ($W=8$) & 10.04 \\
\midrule
Small-molecule binder & DGPO & 3.34 \\
Small-molecule binder & SARP-Rollout & 2.87 \\
Small-molecule binder & SARP ($W=2$) & 3.65 \\
Small-molecule binder & SARP ($W=8$) & 7.44 \\
\bottomrule
\end{tabular}
\caption{\textbf{Measured GPU-hours per optimization step across representative training configurations.} GPU-hours are aggregated across eight GPUs. SARP rates correspond to search-supervised optimization steps.}
\label{tab:compute_gpu_step}
\end{table}

For enzyme design, search-supervised SARP requires 4.10 and 10.04 GPU-hours per optimization step at $W=2$ and $W=8$, respectively, compared with 3.12 GPU-hours for DGPO. For small-molecule binder design, the corresponding costs are 3.65 and 7.44 GPU-hours, compared with 3.34 GPU-hours for DGPO. In both settings, the measured GPU-hour overhead grows more slowly than the reward-oracle multiplier, reflecting the combined costs of generation, reward evaluation, and parallel execution.

\subsection{Total Post-Training Resources}

We report cumulative computational resources up to the evaluated checkpoints. Generator NFEs and reward-oracle calls are calculated from the training schedules and the per-rank-step costs in Table~\ref{tab:compute_per_step}, summed across all eight distributed ranks. GPU-hours reflect the total training cost of each run. For SARP and SARP-Rollout, training schedules are denoted by $a(b)$, where $a$ is the total number of optimization steps and $b$ is the number of steps with auxiliary endpoint supervision enabled.

For SARP with beam width $W$, a training schedule of $a(b)$ therefore requires
\[
N_{\mathrm{total}}
=8\left(12{,}800a+4{,}000Wb\right)
\]
generator NFEs. For DGPO and SARP-Rollout, the corresponding generator cost is $8 \times 12{,}800a$.

Table~\ref{tab:compute_total_enzyme} summarizes the cumulative post-training resources for the five enzyme-design targets. Since the training horizon and endpoint-supervision duration are selected separately for each target, the cumulative costs depend on both the per-step computational workload and the number of optimization steps.

\begin{table}[t]
\centering
\small
\begin{tabular}{llrrrr}
\toprule
Target & Method & Steps & NFEs (M) & Oracle calls & GPU-h \\
\midrule
M0375 & DGPO & 110 & 11.264 & 28,160 & 289.0 \\
M0157 & DGPO & 170 & 17.408 & 43,520 & 580.0 \\
M0552 & DGPO & 120 & 12.288 & 30,720 & 377.8 \\
M0732 & DGPO & 100 & 10.240 & 25,600 & 346.0 \\
M0904 & DGPO & 120 & 12.288 & 30,720 & 313.0 \\
\midrule
M0375 & SARP-Rollout & 80(20) & 8.192 & 20,480 & 212.0 \\
M0157 & SARP-Rollout & 90(30) & 9.216 & 23,040 & 247.0 \\
M0552 & SARP-Rollout & 90(30) & 9.216 & 23,040 & 223.0 \\
M0732 & SARP-Rollout & 60(20) & 6.144 & 15,360 & 198.0 \\
M0904 & SARP-Rollout & 140(20) & 14.336 & 35,840 & 378.0 \\
\midrule
M0375 & SARP ($W=2$) & 80(20) & 9.472 & 25,920 & 240.0 \\
M0157 & SARP ($W=8$) & 90(30) & 16.896 & 55,680 & 528.0 \\
M0552 & SARP ($W=8$) & 90(30) & 16.896 & 55,680 & 513.0 \\
M0732 & SARP ($W=8$) & 60(20) & 11.264 & 37,120 & 275.0 \\
M0904 & SARP ($W=8$) & 140(20) & 19.456 & 57,600 & 485.0 \\
\bottomrule
\end{tabular}%
\caption{\textbf{Cumulative post-training resources for five enzyme-design targets.} Training schedules are reported as total optimization steps followed by the number of steps with auxiliary endpoint supervision in parentheses. SARP uses search-derived endpoints, while SARP-Rollout uses on-policy rollout endpoints. Generator NFEs include search-candidate completion. All costs are aggregated across eight GPUs.}
\label{tab:compute_total_enzyme}
\end{table}

For small-molecule binder design, a single model is post-trained across multiple ligand-conditioned systems. Table~\ref{tab:compute_total_binder} reports cumulative computational costs under different search strengths and supervision durations over a common training horizon of 200 optimization steps.

\begin{table}[t]
\centering
\scriptsize
\begin{tabular}{lrrrr}
\toprule
Method & Steps & NFEs (M) & Oracle calls & GPU-h \\
\midrule
DGPO & 200 & 20.480 & 51,200 & 701.6 \\
GRPO & 200 & 20.480 & 51,200 & 776.8 \\
SARP-Rollout & 200 & 20.480 & 51,200 & 574.4 \\
\midrule
SARP ($W=2$, full) & 200 & 33.280 & 105,600 & 718.2 \\
SARP ($W=2$, off at 90) & 200 & 26.240 & 75,680 & 613.6 \\
SARP ($W=2$, off at 135) & 200 & 29.120 & 87,920 & 656.4 \\
SARP ($W=8$, full) & 200 & 71.680 & 268,800 & 1513.5 \\
SARP ($W=8$, off at 45) & 200 & 32.000 & 100,160 & 661.1 \\
SARP ($W=8$, off at 90) & 200 & 43.520 & 149,120 & 916.3 \\
\bottomrule
\end{tabular}%
\caption{\textbf{Cumulative computational costs for small-molecule binder post-training.} All methods are evaluated over a training horizon of 200 optimization steps. ``Full'' indicates search supervision throughout post-training, while ``off at'' indicates the step at which search supervision is disabled and training continues with DGPO alone.}
\label{tab:compute_total_binder}
\end{table}

The cumulative cost of SARP depends substantially on the duration of search supervision. For example, at $W=8$, disabling search supervision at step 45 reduces generator NFEs from 71.680 million to 32.000 million, reward-oracle calls from 268,800 to 100,160, and measured training costs from 1,513.5 to 661.1 GPU-hours. These results quantify the computational savings associated with restricting search supervision to an initial phase of post-training.

\subsection{Inference Cost and Target-Specific Amortization}

SARP distills search-derived supervision into the generator, enabling standard sampling without additional inference-time search. To quantify the resulting inference-time savings, we benchmark standard sampling and inference-time beam search using the same generation and evaluation pipeline on NVIDIA L40S GPUs.

\begin{table}[t]
\centering
\small
\begin{tabular}{lrr}
\toprule
Method & GPU-h / 100 designs & GPU-h / design \\
\midrule
Standard sampling & 0.588 & 0.00588 \\
Inference-time search ($W=2$) & 6.374 & 0.06374 \\
\bottomrule
\end{tabular}
\caption{\textbf{Measured inference costs for standard sampling and inference-time search.} Both configurations use the same generation and evaluation pipeline on NVIDIA L40S GPUs. Costs are reported per 100 delivered designs and per individual delivered design.}
\label{tab:compute_inference}
\end{table}

As shown in Table~\ref{tab:compute_inference}, inference-time search with $W=2$ requires $10.84\times$ the GPU-hours of standard sampling per delivered design. Under our beam-search configuration, each search tree requires $4{,}000W$ generator NFEs and returns $W$ final designs. The generator cost per delivered design is therefore
\[
\frac{4{,}000W}{W}=4{,}000
\]
NFEs, independent of beam width. Standard sampling requires 400 NFEs per design, corresponding to a $10.0\times$ generator-evaluation ratio.

\paragraph{Cost and pass-rate accounting.}
For each enzyme target, we compare standard sampling from the post-trained SARP checkpoint with inference-time beam search applied to the pretrained generator. We match the inference-time search beam width to that used during SARP post-training, using $W=2$ for M0375 and $W=8$ for M0732, M0552, M0904, and M0157. We use the corresponding target-specific pass rates for each method and the SARP training costs reported in Table~\ref{tab:compute_total_enzyme}.

Since the number of generator NFEs per delivered search design is independent of beam width under our search configuration, we use the measured per-design inference cost at $W=2$ as a common cost estimate for both beam widths. Specifically, we use $c_{\mathrm{SARP}}=0.00588$ and $c_{\mathrm{search}}=0.06374$ GPU-hours per delivered design, following Table~\ref{tab:compute_inference}. The resulting amortization estimates assume constant per-design inference cost across beam widths. Actual GPU-hours may vary with beam width due to differences in hardware utilization and parallel execution efficiency.

\paragraph{Break-even analysis.}
Let $C_{\mathrm{train}}$ denote the total post-training cost of the evaluated SARP checkpoint, $c_{\mathrm{SARP}}$ and $c_{\mathrm{search}}$ the inference costs per delivered design, and $p_{\mathrm{SARP}}$ and $p_{\mathrm{search}}$ the corresponding target-specific pass rates. For a design campaign requiring $K$ passing designs, the expected total computational costs are
\[
C_{\mathrm{SARP}}(K)
=C_{\mathrm{train}}+
K\frac{c_{\mathrm{SARP}}}{p_{\mathrm{SARP}}},
\]
\[
C_{\mathrm{search}}(K)
=K\frac{c_{\mathrm{search}}}{p_{\mathrm{search}}}.
\]

Equating the two costs gives the break-even number of passing designs,
\[
K^*=
\frac{C_{\mathrm{train}}}{
c_{\mathrm{search}}/p_{\mathrm{search}}
-
c_{\mathrm{SARP}}/p_{\mathrm{SARP}}
}.
\]

We additionally consider the break-even volume for generating an equal number of designs irrespective of their pass rates. In this case, the break-even number of generated designs is
\[
N^*=
\frac{C_{\mathrm{train}}}{
c_{\mathrm{search}}-c_{\mathrm{SARP}}
}.
\]

\begin{table}[t]
\centering
\scriptsize
\resizebox{\linewidth}{!}{%
\begin{tabular}{lrrrrrr}
\toprule
Target & Search $W$ & Train GPU-h & SARP GPU-h/pass &
Base+search GPU-h/pass & $K^*$ (passes) & $N^*$ (designs) \\
\midrule
M0375 & 2 & 240 & 0.0245 & 0.3984 & 642 & 4,148 \\
M0732 & 8 & 275 & 0.00661 & 0.0829 & 3,605 & 4,753 \\
M0552 & 8 & 513 & 0.00817 & 0.0799 & 7,154 & 8,866 \\
M0904 & 8 & 485 & 0.00668 & 0.0745 & 7,156 & 8,382 \\
M0157 & 8 & 528 & 0.00795 & 0.0705 & 8,440 & 9,125 \\
\bottomrule
\end{tabular}%
}
\caption{\textbf{Estimated training--inference break-even volumes for enzyme design.} Inference-time search pass rates are obtained using the beam width $W$ employed during SARP post-training for each target. Search costs are estimated using the measured per-design cost at $W=2$, assuming constant per-design inference cost across beam widths. GPU-h/pass denotes the marginal inference cost per passing design, excluding upfront post-training costs. $K^*$ accounts for target-specific pass rates, while $N^*$ compares equal numbers of generated designs irrespective of success.}
\label{tab:compute_amortization}
\end{table}

Table~\ref{tab:compute_amortization} summarizes the estimated break-even volumes across the five enzyme-design targets. For example, on M0375, SARP requires 240 GPU-hours of post-training and achieves a 24\% pass rate under standard sampling, compared with a 16\% pass rate for the pretrained model using inference-time search with $W=2$. The corresponding marginal inference costs are 0.0245 and 0.3984 GPU-hours per passing design, respectively. The upfront post-training cost is therefore amortized after approximately 642 passing designs, or 4,148 generated designs when pass rates are ignored.

Across the five targets, the estimated break-even volumes range from 642 to 8,440 passing designs, or approximately 4,100--9,100 generated designs irrespective of success. These estimates characterize the generation volumes at which the inference-time savings of SARP offset its upfront post-training cost.

\endgroup

\section{Cross-Evaluator Validation with AlphaFold3}
\label{app:af3_cross_eval}

Our primary evaluations use RosettaFold3 (RF3)-derived confidence and self-consistency metrics, and RF3-based quantities also enter the post-training objectives for several tasks. This creates a potential concern that the observed improvements may partly reflect specialization to the structure predictor used during optimization. To assess whether the gains transfer across evaluators, we re-evaluate both the small-molecule binder and enzyme-design benchmarks using AlphaFold3 (AF3). AF3 is used strictly as an evaluation-only refolding model and never enters generation, search, sample selection, or post-training.

\subsection{Small-molecule binder cross-evaluation}
\label{app:af3_binder}

For the small-molecule binder benchmark, we retain exactly the same RF3-selected designs reported in Table~\ref{tab:binding_rf3_meanno_top30}. We then refold the fixed sequence--ligand pairs with AF3 and recompute min-iPAE, pLDDT, backbone self-consistency RMSD, and ligand RMSD. Because the selected designs themselves are unchanged, $\Delta G$ and structural diversity remain identical by construction. This protocol therefore isolates the effect of changing the evaluation model while holding both the candidate set and the RF3-based selection procedure fixed.

Table~\ref{tab:binding_af3_rf3rank_top30} shows that the improvements obtained by SARP persist under AF3 evaluation. The base model obtains an AF3 min-iPAE of 4.45~\AA{}, scRMSD of 3.70~\AA{}, and pLDDT of 76.65, while DGPO improves these quantities to 3.78~\AA{}, 2.03~\AA{}, and 82.86, respectively. The SARP variants further improve AF3-assessed interface confidence and structural self-consistency. In particular, SARP with Search-SFT turned off at step 90 achieves the best average AF3 min-iPAE (2.89~\AA{}), ligRMSD (6.94~\AA{}), and pLDDT (87.86), while SARP-rollout achieves the best scRMSD (1.23~\AA{}), followed by full-supervision SARP at 1.30~\AA{}.

Overall, the relative ordering of the strongest post-trained models is largely preserved under AF3, despite AF3 never appearing in the reward. This provides evidence that the improvements are not restricted to RF3-specific confidence or self-consistency scores.

\begin{table}[t]
\centering
\caption{
\textbf{Cross-evaluator validation of RF3-selected small-molecule binder designs with AlphaFold3.}
For each method and ligand, we evaluate exactly the same top 30\% subset reported in Table~\ref{tab:binding_rf3_meanno_top30}, selected using the predefined criterion combining Rosetta $\Delta G$ and RF3 min-iPAE. The selected designs are refolded with AF3, from which min-iPAE, scRMSD, ligRMSD, and pLDDT are recomputed. $\Delta G$ and structural diversity are unchanged by construction. AF3 is used only for evaluation and never enters generation, search, selection, or post-training. Metrics are macro-averaged over FAD, IAI, OQO, and SAM. Best results are shown in \textbf{bold}, and second-best results are \underline{underlined}.
}
\label{tab:binding_af3_rf3rank_top30}

\scriptsize
\setlength{\tabcolsep}{2.8pt}
\renewcommand{\arraystretch}{1.10}

\begin{tabular}{lcc|cccccc}
\toprule
\textbf{Method}
& \textbf{RL}
& \makecell{\textbf{Search}\\\textbf{Aug.}}
& \makecell{\textbf{$\Delta G$} $\downarrow$\\\textbf{REU}}
& \makecell{\textbf{AF3 min-iPAE} $\downarrow$\\\textbf{\AA}}
& \makecell{\textbf{AF3 scRMSD} $\downarrow$\\\textbf{\AA}}
& \makecell{\textbf{AF3 ligRMSD} $\downarrow$\\\textbf{\AA}}
& \makecell{\textbf{AF3 pLDDT} $\uparrow$}
& \makecell{\textbf{Div.} $\downarrow$\\\textbf{meanTM}} \\
\midrule

\textbf{Base model}
& -- & --
& 1.86 & 4.45 & 3.70 & 9.89 & 76.65 & \underline{0.351} \\

\midrule

\textbf{GRPO}
& \checkmark & --
& -3.48 & 4.39 & 3.52 & 9.85 & 76.71 & \textbf{0.348} \\

\textbf{DGPO}
& \checkmark & --
& -4.27 & 3.78 & 2.03 & 10.14 & 82.86 & 0.433 \\

\textbf{Online Search-SFT}
& -- & \checkmark
& -2.70 & 3.51 & 1.45 & 12.75 & 86.75 & 0.577 \\

\textbf{SARP-rollout (full supervision)}
& \checkmark & --
& -11.20 & 3.10 & \textbf{1.23} & 7.11
& \underline{87.59} & 0.426 \\

\rowcolor{gray!10}
\textbf{SARP (full supervision)}
& \checkmark & \checkmark
& -11.15 & 3.08 & \underline{1.30} & 7.25
& 87.49 & 0.410 \\

\rowcolor{gray!10}
\textbf{SARP (turn-off @ 90)}
& \checkmark & \checkmark
& \textbf{-12.69} & \textbf{2.89} & 1.34
& \textbf{6.94} & \textbf{87.86} & 0.421 \\

\rowcolor{gray!10}
\textbf{SARP (turn-off @ 135)}
& \checkmark & \checkmark
& \underline{-12.49} & \underline{2.91} & 1.49
& \underline{7.07} & 87.38 & 0.415 \\

\bottomrule
\end{tabular}
\vspace{-20pt}
\end{table}

\subsection{Enzyme-design cross-evaluation}
\label{app:af3_enzyme}

We perform an analogous cross-evaluator analysis for the target-specific enzyme-design benchmark. The generated designs, training checkpoints, generation budget, and AME criteria are kept identical to those in Table~\ref{tab:ame_summary_all}, where only the refolding model is changed from RF3 to AF3. Catalytic-residue identity matching and ligand-clash statistics are properties of the generated design and therefore remain unchanged. Catalytic-group RMSD, backbone RMSD, pass rate, and the set of passing structures are recomputed using AF3 refolds. Because the passing subset can change under the new refolding model, the Foldseek clustering used to compute the number of unique passing designs is also recomputed.

Table~\ref{tab:ame_summary_all_af3} shows that the main trends also transfer to AF3 in the enzyme-design setting. SARP achieves AF3 pass rates of 82\%, 64\%, 68\%, 86\%, and 25\% on M0732, M0157, M0552, M0904, and M0375, respectively, compared with 10\%, 18\%, 5\%, 10\%, and 2\% for the base model. SARP achieves the best catalytic-group and backbone RMSD on all five targets.

The improvement is particularly clear in the number of structurally distinct successful designs. SARP yields 39, 34, 47, 54, and 19 unique passing Foldseek clusters across the five targets, compared with 10, 16, 4, 6, and 2 for the base model. Relative to DGPO, SARP also produces more unique passing structures on four of the five targets: M0732 (39 vs.\ 38), M0157 (34 vs.\ 29), M0552 (47 vs.\ 38), and M0904 (54 vs.\ 43). On M0375, DGPO instead yields more unique passing structures (26 vs.\ 19), showing that the advantage has some target-specific variation.

Online Search-SFT alone performs substantially worse than SARP under AF3 evaluation, both in overall success and in the diversity of successful designs. On M0732, Online Search-SFT reaches an 18\% pass rate with only 1 unique passing cluster, whereas SARP reaches 82\% pass with 39 unique clusters. Similarly, on M0552, Online Search-SFT obtains 12\% pass with only 1 unique cluster, compared with 68\% pass and 47 unique clusters for SARP. Across the five targets, Online Search-SFT consistently produces only a small number of distinct successful structures, suggesting that search-derived endpoint supervision alone is insufficient to reproduce the broader success and diversity achieved by combining search supervision with on-policy DGPO.

M0375 shows a different trade-off from the other enzyme targets. Under AF3 evaluation, DGPO achieves the highest pass rate (26\%) and the largest number of unique passing structures (26), while SARP reaches a similar 25\% pass rate with 19 unique passing clusters and lower catalytic-site and backbone RMSD. Online Search-SFT performs substantially worse, with a 5\% pass rate and only 1 unique passing cluster. Thus, on this target, DGPO yields more structurally distinct successful designs under AF3 evaluation, while SARP provides better geometric recovery at a comparable pass rate.

Taken together, the AF3 cross-evaluation preserves the main qualitative conclusions of the RF3-based benchmarks across both small-molecule binding and enzyme design. Since AF3 is never used during post-training, search, or sample selection, the observed improvements provide evidence that the learned gains transfer across structure predictors rather than arising solely from direct optimization of RF3-specific evaluation signals.

\begin{table}[t]
\centering
\caption{
\textbf{Cross-evaluator validation of target-specific enzyme-design optimization evaluated with AlphaFold3.}
The generated designs, training checkpoints, generation budget, and AME criteria are identical to those in Table~\ref{tab:ame_summary_all}; only the refolding model is changed from RF3 to AF3. Cat.\ match and Lig.\ clash are unchanged, whereas Cat.\ RMSD, BB RMSD, Pass, and Unique pass are recomputed using AF3 refolds. Because the passing subset can change under AF3, Foldseek clustering is recomputed on the AF3-passing designs. AF3 is used only for evaluation and never enters generation, search, or post-training. Results use 100 generations per model. Unique pass denotes the number of Foldseek clusters at TM$\geq0.5$ among passing designs. For SARP, Train \#step is reported as $a(b)$, where $a$ is the total number of post-training steps and $b$ is the number of steps with auxiliary endpoint supervision enabled. Best results within each target are shown in \textbf{bold}, and second-best results are \underline{underlined}.
}
\label{tab:ame_summary_all_af3}

\scriptsize
\setlength{\tabcolsep}{1.4pt}
\renewcommand{\arraystretch}{0.90}

\begin{tabular}{llccccccc}
\toprule
\textbf{Target}
& \textbf{Method}
& \makecell{\textbf{Train}\\\textbf{\#step}}
& \makecell{\textbf{Cat. match} $\uparrow$\\}
& \makecell{\textbf{Cat. RMSD} $\downarrow$\\\textbf{\AA}}
& \makecell{\textbf{BB RMSD} $\downarrow$\\\textbf{\AA}}
& \makecell{\textbf{Lig. clash} $\downarrow$\\\textbf{\%}}
& \makecell{\textbf{Pass} $\uparrow$\\\textbf{\%}}
& \makecell{\textbf{Unique pass} $\uparrow$} \\
\midrule

\multirow{5}{*}{M0732}
& Base model
& --
& \underline{0.998}
& 3.32
& 1.98
& 0.008\%
& 10\%
& 10 \\

& GRPO
& 104
& 0.994
& 2.90
& 1.89
& 0.009\%
& 18\%
& 15 \\

& DGPO
& 100
& 0.990
& \underline{1.78}
& 1.20
& 0.021\%
& \underline{52\%}
& \underline{38} \\

& Online Search-SFT
& 30
& 0.984
& 2.16
& \underline{1.08}
& \textbf{0.005\%}
& 18\%
& 1 \\

\rowcolor{gray!10}
& SARP
& 60(20)
& \textbf{1.000}
& \textbf{1.24}
& \textbf{0.73}
& \underline{0.006\%}
& \textbf{82\%}
& \textbf{39} \\

\midrule

\multirow{5}{*}{M0157}
& Base model
& --
& \underline{0.999}
& 2.57
& 1.43
& \textbf{0.001\%}
& 18\%
& 16 \\

& GRPO
& 122
& \underline{0.999}
& 2.03
& 0.83
& 0.004\%
& 25\%
& 23 \\

& DGPO
& 170
& \textbf{1.000}
& \underline{1.75}
& \underline{0.64}
& \textbf{0.001\%}
& \underline{46\%}
& \underline{29} \\

& Online Search-SFT
& 20
& 0.997
& 2.47
& 0.65
& \underline{0.003\%}
& 13\%
& 8 \\

\rowcolor{gray!10}
& SARP
& 90(30)
& \textbf{1.000}
& \textbf{1.39}
& \textbf{0.61}
& \underline{0.003\%}
& \textbf{64\%}
& \textbf{34} \\

\midrule

\multirow{5}{*}{M0552}
& Base model
& --
& \underline{0.998}
& 2.98
& 1.42
& \underline{0.004\%}
& 5\%
& 4 \\

& GRPO
& 74
& \underline{0.998}
& 2.89
& 1.23
& \textbf{0.003\%}
& 5\%
& 5 \\

& DGPO
& 120
& \underline{0.998}
& \underline{1.73}
& \underline{0.93}
& 0.015\%
& \underline{50\%}
& \underline{38} \\

& Online Search-SFT
& 40
& 0.997
& 2.82
& 2.06
& 0.011\%
& 12\%
& 1 \\

\rowcolor{gray!10}
& SARP
& 90(30)
& \textbf{1.000}
& \textbf{1.42}
& \textbf{0.58}
& \textbf{0.003\%}
& \textbf{68\%}
& \textbf{47} \\

\midrule

\multirow{5}{*}{M0904}
& Base model
& --
& \textbf{1.000}
& 2.62
& 1.29
& \textbf{0.000\%}
& 10\%
& 6 \\

& GRPO
& 126
& \underline{0.999}
& 2.39
& 1.68
& 0.021\%
& 26\%
& 20 \\

& DGPO
& 120
& \underline{0.999}
& \underline{1.60}
& 0.94
& 0.005\%
& \underline{75\%}
& \underline{43} \\

& Online Search-SFT
& 40
& \textbf{1.000}
& 2.06
& \underline{0.85}
& \underline{0.003\%}
& 31\%
& 2 \\

\rowcolor{gray!10}
& SARP
& 140(20)
& \textbf{1.000}
& \textbf{1.27}
& \textbf{0.70}
& \textbf{0.000\%}
& \textbf{86\%}
& \textbf{54} \\

\midrule

\multirow{5}{*}{M0375}
& Base model
& --
& \underline{0.999}
& 3.05
& 1.15
& 0.011\%
& 2\%
& 2 \\

& GRPO
& 94
& \textbf{1.000}
& 2.98
& \underline{0.98}
& \underline{0.005\%}
& 2\%
& 2 \\

& DGPO
& 110
& \textbf{1.000}
& \underline{2.13}
& 1.03
& 0.006\%
& \textbf{26\%}
& \textbf{26} \\

& Online Search-SFT
& 50
& \textbf{1.000}
& 2.83
& 1.02
& \textbf{0.004\%}
& 5\%
& 1 \\

\rowcolor{gray!10}
& SARP
& 80(20)
& \textbf{1.000}
& \textbf{1.97}
& \textbf{0.69}
& 0.008\%
& \underline{25\%}
& \underline{19} \\

\bottomrule
\end{tabular}
\end{table}

\section{Comparison with Inference-Time Search}
\label{app:enzyme_search}

Since SARP uses beam search during post-training, an important question is whether its benefit simply matches applying beam search at inference time or can instead be superior to pure search. We therefore compare the pretrained base model under standard sampling, the same checkpoint with inference-time beam search, and the SARP checkpoint under standard sampling without search on 100 designs per target.

\begin{table}[h]
\centering
\caption{\textbf{Comparison with inference-time search on target-specific enzyme design.} All arms use a matched budget of $\approx$100 designs per target. The pretrained model and SARP sample directly. Inference Search applies beam search to the \emph{same} pretrained checkpoint with branching factor 4 and beam width $W$, run for $\lfloor 100/W \rfloor$ independent trees. More details are in Appendix~\ref{app:computational_cost}. Pass is the fraction satisfying all AME criteria; Unique pass is the number of Foldseek clusters at TM$\geq0.5$ among passing designs. Best values within each target are shown in \textbf{bold}.}
\label{tab:ame_search_comparison}

\scriptsize
\setlength{\tabcolsep}{1.4pt}
\renewcommand{\arraystretch}{0.90}

\begin{tabular}{llccccccc}
\toprule
\textbf{Target}
& \textbf{Method}
& \makecell{\textbf{Cat. match} $\uparrow$\\}
& \makecell{\textbf{Cat. RMSD} $\downarrow$\\\textbf{\AA}}
& \makecell{\textbf{BB RMSD} $\downarrow$\\\textbf{\AA}}
& \makecell{\textbf{Lig. clash} $\downarrow$\\}
& \makecell{\textbf{Pass} $\uparrow$\\\textbf{\%}}
& \makecell{\textbf{Unique pass} $\uparrow$\\\textbf{\#}} \\
\midrule

\multirow{5}{*}{M0732}
& Base model
& \underline{0.998} & 2.95 & 1.49 & 0.008\% & 20\% & 17 \\
& Search ($W{=}2$)
& \textbf{1.000} & 1.51 & \underline{0.72} & \textbf{0.000\%} & 58\% & \underline{23} \\
& Search ($W{=}4$)
& \textbf{1.000} & 1.37 & 0.92 & \textbf{0.000\%} & \underline{87\%} & 20 \\
& Search ($W{=}8$)
& \textbf{1.000} & \underline{1.26} & 0.84 & \underline{0.003\%} & 77\% & 11 \\
\rowcolor{gray!10}
& \textbf{SARP}
& \textbf{1.000} & \textbf{1.11} & \textbf{0.58} & 0.006\% & \textbf{89\%} & \textbf{44} \\
\midrule

\multirow{5}{*}{M0157}
& Base model
& \underline{0.999} & 2.74 & 1.77 & \underline{0.001\%} & 18\% & 17 \\
& Search ($W{=}2$)
& \textbf{1.000} & 1.59 & 0.90 & \textbf{0.000\%} & 61\% & \underline{36} \\
& Search ($W{=}4$)
& \textbf{1.000} & \underline{1.31} & 0.78 & 0.003\% & \underline{85\%} & 25 \\
& Search ($W{=}8$)
& \textbf{1.000} & \textbf{1.28} & \underline{0.68} & \underline{0.001\%} & \textbf{90\%} & 18 \\
\rowcolor{gray!10}
& \textbf{SARP}
& \textbf{1.000} & 1.34 & \textbf{0.58} & 0.003\% & 74\% & \textbf{43} \\
\midrule

\multirow{5}{*}{M0552}
& Base model
& \underline{0.998} & 3.09 & 1.52 & 0.004\% & 11\% & 7 \\
& Search ($W{=}2$)
& \textbf{1.000} & 1.89 & 0.82 & 0.005\% & 36\% & \underline{21} \\
& Search ($W{=}4$)
& \textbf{1.000} & 1.62 & 0.67 & \underline{0.001\%} & 61\% & 14 \\
& Search ($W{=}8$)
& \textbf{1.000} & \underline{1.39} & \underline{0.63} & \textbf{0.000\%} & \textbf{80\%} & 13 \\
\rowcolor{gray!10}
& \textbf{SARP}
& \textbf{1.000} & \textbf{1.36} & \textbf{0.57} & 0.003\% & \underline{72\%} & \textbf{54} \\
\midrule

\multirow{5}{*}{M0904}
& Base model
& \textbf{1.000} & 2.39 & 1.28 & \textbf{0.000\%} & 21\% & 12 \\
& Search ($W{=}2$)
& \textbf{1.000} & 1.43 & 0.77 & \underline{0.003\%} & 68\% & \underline{16} \\
& Search ($W{=}4$)
& \textbf{1.000} & 1.32 & \underline{0.72} & 0.014\% & 65\% & 11 \\
& Search ($W{=}8$)
& \textbf{1.000} & \underline{1.31} & 0.86 & \textbf{0.000\%} & \underline{86\%} & 10 \\
\rowcolor{gray!10}
& \textbf{SARP}
& \textbf{1.000} & \textbf{1.20} & \textbf{0.60} & \textbf{0.000\%} & \textbf{88\%} & \textbf{52} \\
\midrule

\multirow{5}{*}{M0375}
& Base model
& \underline{0.999} & 3.18 & 1.49 & 0.011\% & 5\% & 3 \\
& Search ($W{=}2$)
& 0.997 & 2.06 & 0.72 & 0.003\% & 16\% & \underline{9} \\
& Search ($W{=}4$)
& \textbf{1.000} & 1.98 & 1.02 & \textbf{0.000\%} & \underline{25\%} & 8 \\
& Search ($W{=}8$)
& \textbf{1.000} & \textbf{1.72} & \underline{0.65} & \underline{0.001\%} & \textbf{30\%} & 6 \\
\rowcolor{gray!10}
& \textbf{SARP}
& \textbf{1.000} & \underline{1.91} & \textbf{0.63} & 0.008\% & 24\% & \textbf{18} \\
\bottomrule
\end{tabular}
\vspace{100pt}
\end{table}

As shown in Table~\ref{tab:ame_search_comparison}, inference-time beam search substantially improves the pretrained model, confirming that search is effective for identifying higher-quality enzyme designs. SARP achieves comparable or better overall design quality under standard sampling, outperforming the best inference-time search in pass rate on M0732 and M0904 and consistently improves backbone recovery across all five targets. More importantly, SARP produces the largest number of distinct successful structural clusters on every target, indicating that post-training internalizes the benefits of search while preserving a substantially broader set of successful solutions rather than concentrating on a few high-reward structural basins. Moreover, these gains are achieved using standard sampling alone at inference, eliminating the need for beam search and reducing inference cost.

These results suggest that the benefits of search can be effectively incorporated into the model through post-training. Once trained, SARP especially recovers 1.2--3.3$\times$ more distinct successful clusters on every target with standard sampling alone.

\section{Effect of DGPO Rollout Group Size}
\label{app:dgpo_group_size}
We are also interested in investigating whether SARP's gains could be reproduced simply by increasing the number of on-policy samples available to DGPO. To examine this, we additionally train DGPO with rollout group size $G=64$, compared with the default $G=32$ setting.

Table~\ref{tab:dgpo_group_size} reports the results across the five enzyme-design targets. The checkpoint-selection criteria are the same as what we describe in Section~\ref{sec:enzyme_exp} Experimental Setup part. Increasing the DGPO group size does not consistently improve performance: $G=64$ improves some targets and metrics, but yields an average pass rate of $45.6\%$ and 27.8 unique passing clusters, compared with $54.4\%$ and 35.6 for $G=32$. SARP achieves $69.4\%$ average pass rate and 42.2 unique passing clusters, indicating that its gains are not reproduced by simply enlarging the ordinary DGPO rollout group.

\setlength{\textfloatsep}{1pt}
\begin{table}[t]
\centering
\caption{\textbf{Effect of DGPO rollout group size on target-specific enzyme-design optimization.}
Results use 100 standard generations per model. Pass is the fraction satisfying all AME criteria; Unique pass is the number of Foldseek clusters at TM$\geq0.5$ among passing designs. For SARP, training steps are reported as $a(b)$, where $a$ is the total number of post-training steps and $b$ is the number of steps with auxiliary endpoint supervision enabled. Best results within each target are shown in \textbf{bold}, and second-best results are \underline{underlined}.}
\label{tab:dgpo_group_size}
\scriptsize
\setlength{\tabcolsep}{1.2pt}
\renewcommand{\arraystretch}{0.90}
\begin{tabular}{llccccccc}
\toprule
\textbf{Target} & \textbf{Method} & \makecell{\textbf{Training}\\\textbf{steps}} & \makecell{\textbf{Cat. match} $\uparrow$\\} & \makecell{\textbf{Cat. RMSD} $\downarrow$\\\textbf{\AA}} & \makecell{\textbf{BB RMSD} $\downarrow$\\\textbf{\AA}} & \makecell{\textbf{Lig. clash} $\downarrow$\\\textbf{\%}} & \makecell{\textbf{Pass} $\uparrow$\\\textbf{\%}} & \makecell{\textbf{Unique pass} $\uparrow$} \\
\midrule
\multirow{3}{*}{M0732}
& DGPO ($G=32$) & 100 & 0.990 & 1.53 & 0.97 & \underline{0.021\%} & 62\% & \underline{42} \\
& DGPO ($G=64$) & 60 & \underline{0.998} & \underline{1.24} & \underline{0.61} & 0.031\% & \underline{64\%} & 34 \\
\rowcolor{gray!10}
& SARP & 60(20) & \textbf{1.000} & \textbf{1.11} & \textbf{0.58} & \textbf{0.006\%} & \textbf{89\%} & \textbf{44} \\
\midrule
\multirow{3}{*}{M0157}
& DGPO ($G=32$) & 170 & \textbf{1.000} & 1.66 & \underline{0.63} & \textbf{0.001\%} & \underline{57\%} & 33 \\
& DGPO ($G=64$) & 90 & \textbf{1.000} & \underline{1.50} & 0.68 & \textbf{0.001\%} & 49\% & \underline{42} \\
\rowcolor{gray!10}
& SARP & 90(30) & \textbf{1.000} & \textbf{1.34} & \textbf{0.58} & \underline{0.003\%} & \textbf{74\%} & \textbf{43} \\
\midrule
\multirow{3}{*}{M0552}
& DGPO ($G=32$) & 120 & \underline{0.998} & 1.62 & 0.74 & 0.015\% & \underline{60\%} & \underline{40} \\
& DGPO ($G=64$) & 60 & \textbf{1.000} & \underline{1.54} & \underline{0.58} & \textbf{0.001\%} & 46\% & \underline{40} \\
\rowcolor{gray!10}
& SARP & 90(30) & \textbf{1.000} & \textbf{1.36} & \textbf{0.57} & \underline{0.003\%} & \textbf{72\%} & \textbf{54} \\
\midrule
\multirow{3}{*}{M0904}
& DGPO ($G=32$) & 120 & \underline{0.999} & 1.61 & 0.99 & 0.005\% & \underline{75\%} & \underline{47} \\
& DGPO ($G=64$) & 60 & \textbf{1.000} & \underline{1.44} & \underline{0.66} & \textbf{0.000\%} & 57\% & 13 \\
\rowcolor{gray!10}
& SARP & 140(20) & \textbf{1.000} & \textbf{1.20} & \textbf{0.60} & \textbf{0.000\%} & \textbf{88\%} & \textbf{52} \\
\midrule
\multirow{3}{*}{M0375}
& DGPO ($G=32$) & 110 & \textbf{1.000} & 2.26 & 1.15 & \underline{0.006\%} & \underline{18\%} & \underline{16} \\
& DGPO ($G=64$) & 50 & \textbf{1.000} & \underline{1.98} & \underline{0.68} & \textbf{0.000\%} & 12\% & 10 \\
\rowcolor{gray!10}
& SARP & 80(20) & \textbf{1.000} & \textbf{1.91} & \textbf{0.63} & 0.008\% & \textbf{24\%} & \textbf{18} \\
\bottomrule
\end{tabular}
\vspace{5pt}
\end{table}

We observe a similar trend for small-molecule binder design. Table~\ref{tab:dgpo_group_size_binding} compares the two DGPO rollout group sizes with SARP under the same evaluation protocol as Table~1. Increasing the group size from $G=32$ to $G=64$ substantially improves the binding-energy objective, from $\Delta G=-4.27$ to $-9.64$ REU, but does not yield consistent improvements across the remaining metrics. In particular, SARP still achieves stronger binding energy ($-11.15$ REU), lower scRMSD and ligand RMSD, higher pLDDT, and greater structural diversity. Together with the enzyme-design results, these results suggest that the benefit of SARP cannot be explained solely by exposing DGPO to a larger number of on-policy rollouts.

{
\setlength{\textfloatsep}{1pt}
\begin{table}[t]
\centering
\caption{
\textbf{Effect of DGPO rollout group size on small-molecule binder design.}
For each method and ligand, 200 designs are generated and ranked using
the same predefined criterion combining $\Delta G$ and RF3 min-iPAE.
Metrics are macro-averaged over FAD, IAI, OQO, and SAM on the top 30\%
of ranked designs.
Best results are shown in \textbf{bold}, and second-best results are
\underline{underlined}.
}
\label{tab:dgpo_group_size_binding}

\scriptsize
\setlength{\tabcolsep}{1.2pt}
\renewcommand{\arraystretch}{1.15}

\begin{tabular}{lrrrrrr}
\toprule
\textbf{Method}
& \makecell{\textbf{$\Delta G$} $\downarrow$\\\textbf{REU}}
& \makecell{\textbf{min-iPAE} $\downarrow$\\\textbf{\AA}}
& \makecell{\textbf{scRMSD} $\downarrow$\\\textbf{\AA}}
& \makecell{\textbf{ligRMSD} $\downarrow$\\\textbf{\AA}}
& \makecell{\textbf{pLDDT} $\uparrow$}
& \makecell{\textbf{Div.} $\downarrow$\\\textbf{meanTM}} \\
\midrule

DGPO ($G=32$)
& -4.27
& \underline{4.52}
& \underline{1.87}
& \underline{9.62}
& \underline{75.72}
& \underline{0.433} \\

DGPO ($G=64$, recentred)
& \underline{-9.64}
& 5.36
& 1.92
& \underline{9.62}
& 72.14
& 0.471 \\

\rowcolor{gray!10}
SARP (full supervision)
& \textbf{-11.15}
& \textbf{3.67}
& \textbf{1.22}
& \textbf{6.99}
& \textbf{79.10}
& \textbf{0.410} \\

\bottomrule
\end{tabular}
\vspace{10pt}
\end{table}
}

\section{Preference-Learning Dynamics in DGPO} \label{app:DGPO_dynamics}
DGPO replaces explicit trajectory likelihood ratios with online-reference denoising-loss differences, so we cannot inspect a conventional policy ratio directly. Instead, we verify whether the update moves the policy in the intended preference direction using two group-level diagnostics.

As also described in Section~\ref{sec:dgpo}, for each rollout sample $g$, we define the denoising gap
\[
\Delta^{(g)}
=
\mathrm{DSM}_{\theta}^{(g)}
-
\mathrm{DSM}_{\theta_{\mathrm{ref}}}^{(g)} ,
\]
where both losses are evaluated on the same re-noised final sample and target velocity. A negative $\Delta^{(g)}$ means that the online policy fits sample $g$ better than the reference, indicating increased support for that sample. Therefore, a correctly functioning DGPO update should make $\Delta^{(g)}$ more negative for high-advantage samples and less negative, or positive, for low-advantage samples.

We measure this behavior in two ways. First, we compute the within-group correlation $\mathrm{corr}(A^{(g)},\Delta^{(g)})$. A negative value indicates that higher-reward samples are preferentially fit better than the reference. Second, we split samples by the sign of their advantage and compute the mean denoising gap in each group. Specifically, $\delta_{\mathrm{pos}}$ averages $\Delta^{(g)}$ over positive-advantage samples, $A^{(g)}>0$ and $\delta_{\mathrm{neg}}$ averages $\Delta^{(g)}$ over negative-advantage samples, $A^{(g)}<0$. Since a more negative gap indicates that the online policy fits a sample better than the frozen reference, a successful preference update should make $\delta_{\mathrm{pos}}$ more negative than $\delta_{\mathrm{neg}}$. We therefore report the preference margin $\delta_{\mathrm{neg}}-\delta_{\mathrm{pos}}$, where larger positive values indicate stronger separation between the policy's fit to high-reward and low-reward samples.

\begin{figure}
    \centering
    \includegraphics[width=\linewidth]{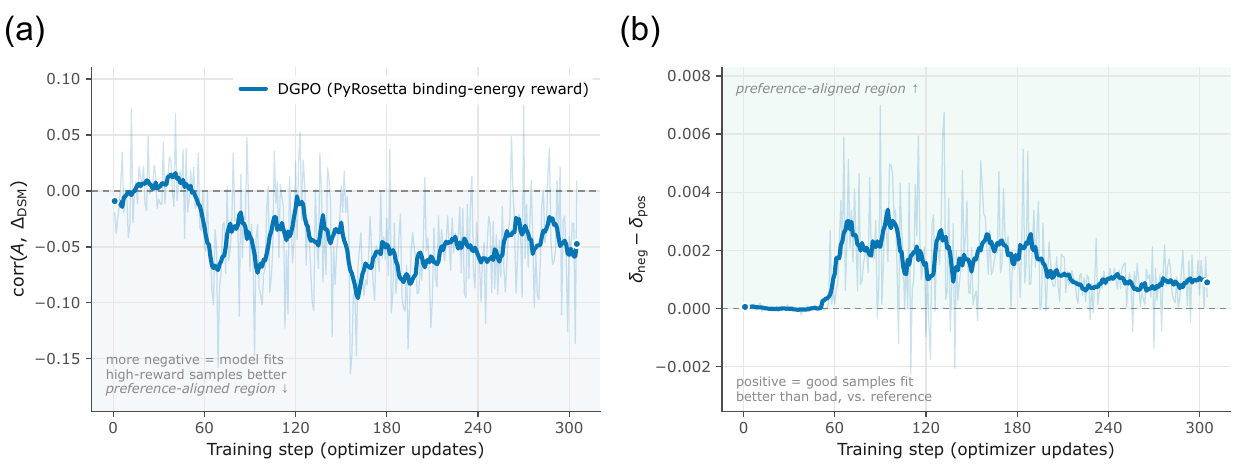}
    \caption{
    \textbf{Internal diagnostics of DGPO preference learning.}
    \textbf{(a)} Correlation between group-relative advantage $A^{(g)}$ and denoising gap $\Delta^{(g)}=\mathrm{DSM}_{\theta}^{(g)}-\mathrm{DSM}_{\theta_{\mathrm{ref}}}^{(g)}$ during training. More negative values indicate stronger preferential fitting of high-advantage samples.
    \textbf{(b)} Preference margin $\delta_{\mathrm{neg}}-\delta_{\mathrm{pos}}$, where positive values indicate that high-advantage samples are fit better than low-advantage samples relative to the reference.
    Faint lines show per-step values, bold lines show 11-step moving averages, and dashed lines mark zero.
    }
    \label{fig:dgpo-mechanism}
\end{figure}

Figure~\ref{fig:dgpo-mechanism} shows that both diagnostics move in the expected direction during training: the advantage--gap correlation becomes negative, and the preference margin becomes positive. This indicates that the DGPO update learns the intended reward ordering rather than inheriting it from initialization. The effect is modest in magnitude, as expected under group-normalized advantages, but its direction is consistent with the desired preference gradient.

\paragraph{DGPO group-weight behavior.}
We additionally inspect the group-level sigmoid modulation inherited from DGPO. 
For a rollout group of size $G$, the DGPO group weight is
\[
w_{\mathrm{DGPO}} = \sigma(z),
\]
with sigmoid logit
\[
z
=
\frac{\beta_{\mathrm{dpo}}}{G}
\sum_{g=1}^{G}
\sum_{m\in\{\mathrm{bb},\mathrm{lat}\}}
A_m^{(g)}
\left(
\ell_{\theta}^{(g,m)}
-
\ell_{\mathrm{ref}}^{(g,m)}
\right).
\]
In our experiments, the backbone and latent flows use the same group-relative advantage,
$A_{\mathrm{bb}}^{(g)}=A_{\mathrm{lat}}^{(g)}=A^{(g)}$. 
Defining the aggregated online--reference denoising-loss gap for rollout $g$ as
\[
\Delta \ell^{(g)}
=
\sum_{m\in\{\mathrm{bb},\mathrm{lat}\}}
\left(
\ell_{\theta}^{(g,m)}
-
\ell_{\mathrm{ref}}^{(g,m)}
\right),
\]
the logit becomes
\[
z
=
\frac{\beta_{\mathrm{dpo}}}{G}
\sum_{g=1}^{G}
A^{(g)}\Delta \ell^{(g)}.
\]
Because the advantages are group-centered,
$\frac{1}{G}\sum_g A^{(g)}=0$, this quantity is exactly the population covariance between the group advantages and denoising-loss gaps:
\[
z
=
\beta_{\mathrm{dpo}}
\,\mathrm{Cov}(A,\Delta\ell)
=
\beta_{\mathrm{dpo}}
\,\rho_{A,\Delta\ell}
\,\sigma_A
\,\sigma_{\Delta\ell},
\]
where $\rho_{A,\Delta\ell}$ is the within-group correlation between advantage and denoising-loss gap, and $\sigma_A$ and $\sigma_{\Delta\ell}$ are their within-group standard deviations.

At $\beta_{\mathrm{dpo}}=50$, $\sigma_A$ is near unity by construction, while the measured denoising-gap scale is small, with $\sigma_{\Delta\ell}\approx0.02$. Thus, the logit magnitude is largely governed by the correlation $\rho_{A,\Delta\ell}$ and remains modest in practice. Over the full run, the group weight remains at
\[
w_{\mathrm{DGPO}} = 0.472 \pm 0.048,
\]
with 92\% of values in $[0.40,0.60]$ and none below 0.24 or above 0.67. Thus, in this operating regime, the sigmoid remains near its central region and acts primarily as a modest rescaling of the DGPO term rather than as a hard gate.

\section{Effect of the Structural-Diversity Reward}
\label{app:diversity}

We compare two SARP runs trained with identical small molecule binder design settings except for the
structural-diversity reward weight, using $w_{\mathrm{div}}=0.1$ for the
reward run and $w_{\mathrm{div}}=0$ for the control. For each of the four benchmark ligands (FAD, IAI, OQO, and SAM) and four training checkpoints, we generate
200 designs per model and cluster the resulting structures using
\texttt{foldseek easy-cluster} at TM $=0.5$. Diversity is measured by the
number of structural clusters, and we analyze the paired cluster-count
difference between the two runs.

\begin{figure}[t]
    \centering
    \includegraphics[scale=0.7]{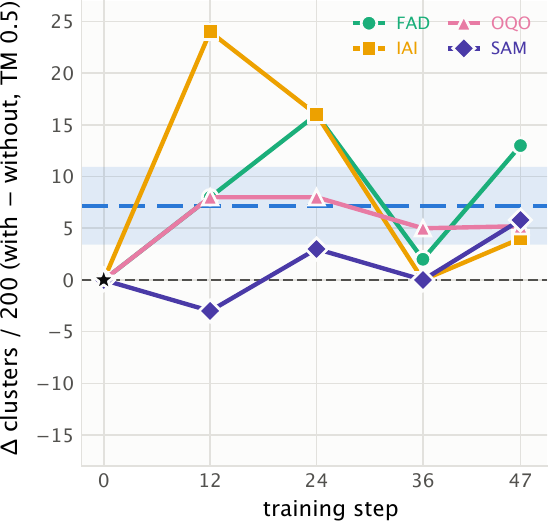}
    \caption{
    \textbf{Effect of the structural-diversity reward on Foldseek cluster count.}
    For each ligand and checkpoint, we report the difference
    $\Delta=\mathrm{clusters}_{w=0.1}-\mathrm{clusters}_{w=0.0}$ at a
    Foldseek clustering threshold of TM $=0.5$. Positive values indicate that
    the diversity-reward model produces more distinct structural clusters.
    Step~0 is the shared pre-RL checkpoint and therefore has $\Delta=0$ by
    construction. The dashed line and shaded band show the mean difference
    across all ligand--checkpoint pairs and its 95\% confidence interval.
    }
    \label{fig:diversity-gap}
    \vspace{10pt}
\end{figure}

As shown in Figure~\ref{fig:diversity-gap}, the diversity reward increases
the number of structural clusters in 13 of the 16 ligand--checkpoint
comparisons, with two ties and only one comparison favoring the control. On
average, it produces $7.2$ additional clusters per 200 designs. The diversity-reward model generally retains more structural clusters than
the control throughout training, although the gap does not consistently
increase over optimization. This suggests that the fixed diversity weight provides a stable regularizing effect, but may not fully adapt to changes in the policy distribution during training. Future work could explore adaptive or stage-dependent diversity weighting, for example strengthening the reward when structural collapse is detected and reducing it when it begins to compete with task-specific optimization.

\section{Gradient Decomposition of Joint Post-Training}
\label{app:gradient_decomposition}

We analyze how search supervision, reward optimization, and moving-reference regularization shape the two output flows of the dual-representation model: an explicit C$\alpha$ backbone flow and a non-C$\alpha$ latent flow. The analyzed small-molecule binder run uses beam-search augmentation with $\lambda_{\mathrm{SFT}}=0.05$, $n_{\mathrm{branches}}=4$, and beam width $W=8$. The policy reward combines binding energy, RF3 interface min-iPAE, diversity, and a structural-validity penalty.

We decompose the training update along three complementary axes: (1) the relative magnitude and direction of the Search-SFT and DGPO parameter gradients; (2) the relative effects of the DGPO policy and moving-reference terms on the C$\alpha$ backbone and non-C$\alpha$ latent flows; and (3) the contribution of individual reward terms to the two flows. We then relate these gradient-level measurements to observable changes in sequence composition and C$\alpha$ geometry along the same $W=8$ lineage.

\subsection{Gradient-Decomposition Probe}
\label{app:gradient_probe}

At the first diffusion timestep of the first inner epoch of each training step, we snapshot the accumulated parameter gradients between successive backward calls. Differences between snapshots isolate the parameter-gradient vectors associated with Search-SFT and DGPO:
\begin{equation}
    g_{\mathrm{SFT}}
    =
    \nabla_{\theta}
    \left(
        \lambda_{\mathrm{SFT}}
        \mathcal{L}_{\mathrm{SFT}}
    \right),
    \qquad
    g_{\mathrm{DGPO}}
    =
    \nabla_{\theta}
    \mathcal{L}_{\mathrm{DGPO}}.
    \label{eq:app_parameter_gradients}
\end{equation}

We additionally compute gradients with respect to the two output velocity fields: the explicit C$\alpha$ backbone flow (\texttt{bb\_ca}) and the non-C$\alpha$ latent flow (\texttt{local\_latents}). Because the two outputs contain different numbers of scalar dimensions, their raw L2 norms are not directly comparable. For each flow $m$, we therefore report the per-degree-of-freedom RMS gradient magnitude
\begin{equation}
    \widetilde{G}_{m}
    =
    \frac{\lVert g_m\rVert_2}{\sqrt{D_m}}
    =
    \sqrt{
        \frac{1}{D_m}
        \sum_{j=1}^{D_m} g_{m,j}^{2}
    },
    \label{eq:app_per_dof_gradient}
\end{equation}
where $D_m$ is the number of valid scalar outputs in that flow. We then report the scale-corrected latent-to-backbone ratio
\begin{equation}
    R_{\mathrm{non\text{-}C\alpha/bb}}
    =
    \frac{
        \widetilde{G}_{\mathrm{non\text{-}C\alpha}}
    }{
        \widetilde{G}_{\mathrm{backbone}}
    }.
    \label{eq:app_nonca_bb_ratio}
\end{equation}
Values above one indicate a stronger average gradient per non-C$\alpha$ latent dimension, whereas values below one indicate a stronger average gradient per C$\alpha$ backbone coordinate.

\subsection{Search-SFT and DGPO Become Increasingly Misaligned}
\label{app:sft_dgpo_gradient}

Search supervision contributes a substantial parameter-space update throughout the probed run. With $\lambda_{\mathrm{SFT}}=0.05$, the weighted Search-SFT gradient norm is on average $0.74\times$ the DGPO gradient norm. However, the two update directions become progressively less aligned over training: the mean gradient cosine decreases from $-0.004$ over steps 0--19 to $-0.119$ over steps 61--80.

To quantify the magnitude of this disagreement relative to the DGPO update, we project the Search-SFT gradient onto the DGPO direction. The fraction of the DGPO-directed component opposed by Search-SFT increases from approximately $0.6\%$ over steps 0--19 to $12\%$ over steps 61--80. Thus, although the two gradients remain largely near-orthogonal, Search-SFT increasingly contains a component opposing the on-policy reinforcement direction as training progresses.

These measurements suggest that the role of search supervision changes over the course of post-training: early Search-SFT updates are nearly orthogonal to DGPO, whereas later updates increasingly depart from the reinforcement direction. This offers a plausible optimization-level mechanism for the empirical sensitivity to the duration of search supervision under strong beam search.

\subsection{Policy and Reference Regularization Prefer Different Flows}
\label{app:policy_ref_modality}

The output-level gradient decomposition reveals a relative asymmetry between the DGPO policy objective and moving-reference regularization. The policy gradient has a mean per-DOF ratio
\begin{equation}
    R_{\mathrm{non\text{-}C\alpha/bb}}^{\mathrm{policy}}
    \approx 1.50,
    \label{eq:app_policy_ratio}
\end{equation}
and is non-C$\alpha$-latent dominant on 60 of the 81 densely probed training steps. Thus, after correcting for output dimensionality, the average policy-gradient magnitude per non-C$\alpha$ latent degree of freedom is approximately $1.5\times$ that of a C$\alpha$ backbone coordinate.

In contrast, the moving-reference component has
\begin{equation}
    R_{\mathrm{non\text{-}C\alpha/bb}}^{\mathrm{ref}}
    \approx 0.72,
    \label{eq:app_ref_ratio}
\end{equation}
indicating relatively stronger per-DOF gradients on the explicit C$\alpha$ backbone output.

The two objectives therefore distribute optimization pressure differently across the coupled representation. This distinction is relative rather than exclusive: both objectives produce nonzero gradients on both flows. Moreover, these ratios characterize where optimization pressure is applied and should not be interpreted as directly predicting proportional sequence-versus-backbone displacement in generated samples.

\subsection{Reward and Structural-Validity Terms Co-Drive the Policy Update}
\label{app:reward_flow_attribution}

We next decompose the DGPO policy gradient into contributions from the binding-energy reward, RF3 interface min-iPAE reward, structural-validity penalty, and diversity reward, together with a residual arising from group centering and advantage clipping. The residual captures the component of the policy gradient that cannot be attributed to any individual reward term. Together, these five gradient contributions reconstruct the full policy gradient at the model outputs. Table~\ref{tab:app_reward_gradient} reports the L2 norm of each term-specific contribution vector for the C$\alpha$ backbone and non-C$\alpha$ latent outputs. The per-DOF ratio corrects for the different dimensionalities of the two outputs.

\begin{table}[t]
\centering
\caption{\textbf{Decomposition of the DGPO policy gradient by objective term and output flow.} Backbone and non-C$\alpha$ latent entries are $L_2$ norms of the corresponding term-specific gradient contributions. Per-DOF ratios above one indicate a non-C$\alpha$ latent bias. Approximate shares are computed relative to the sum of all component gradient norms, including a group-centering baseline that accounts for the remaining approximately 6\% and is omitted from the table.}
\label{tab:app_reward_gradient}
\begin{tabular}{lcccc}
\toprule
Objective term
& C$\alpha$ backbone
& Non-C$\alpha$ latent
& Per-DOF latent/bb
& Approx.\ share \\
\midrule
Binding energy ($w=1$)
& \num{1.29e-4}
& \num{2.81e-4}
& $1.53$
& $30\%$ \\

RF3 min-iPAE ($w=1$)
& \num{1.34e-4}
& \num{2.82e-4}
& $1.49$
& $30\%$ \\

Structural-validity penalty
& \num{1.29e-4}
& \num{3.04e-4}
& $1.66$
& $31\%$ \\

Diversity ($w=0.1$)
& \num{1.3e-5}
& \num{2.8e-5}
& $1.50$
& $3\%$ \\
\bottomrule
\end{tabular}
\vspace{10pt}
\end{table}

Binding energy, RF3 interface min-iPAE, and the structural-validity penalty contribute comparable gradient magnitudes and together dominate the decomposed policy update. All three are relatively latent-biased after per-DOF normalization:
\begin{equation}
    R_{\mathrm{non\text{-}C\alpha/bb}}^{\mathrm{bind}}
    =1.53,
    \qquad
    R_{\mathrm{non\text{-}C\alpha/bb}}^{\mathrm{RF3}}
    =1.49,
    \qquad
    R_{\mathrm{non\text{-}C\alpha/bb}}^{\mathrm{valid}}
    =1.66.
\end{equation}

The structural-validity penalty exhibits the strongest latent bias and contributes the largest individual share of the decomposed policy gradient ($31\%$). RF3 min-iPAE has the largest absolute C$\alpha$ backbone-gradient component among the major reward terms, although it remains relatively latent-biased after per-DOF normalization. The diversity reward exhibits a similar latent preference but contributes only approximately $3\%$ under its current weight.

These gradient-level decompositions characterize how optimization pressure is distributed across the coupled flows, but do not by themselves determine the resulting sequence and backbone displacement. We examine these output-level changes next.

\subsection{Output-Level Changes Along the Instrumented $W=8$ Lineage}
\label{app:output_shift_analysis}

We complement the gradient decomposition with measurements of amino-acid composition and C$\alpha$ geometry along the same $W=8$ lineage. Feature shifts are standardized by the pretrained model's own standard deviation, computed separately for each ligand and then averaged across the four small-molecule binder targets. This normalization measures how far each feature moves relative to variability already present in the pretrained distribution.

Sequence composition provides only one observable projection of the non-C$\alpha$ latent flow, which also contains side-chain and other atomistic information. We therefore do not interpret sequence-versus-C$\alpha$ feature displacement as a direct measurement of the latent/backbone gradient ratio.

\begin{figure}[t]
    \centering
    \includegraphics[width=\linewidth]{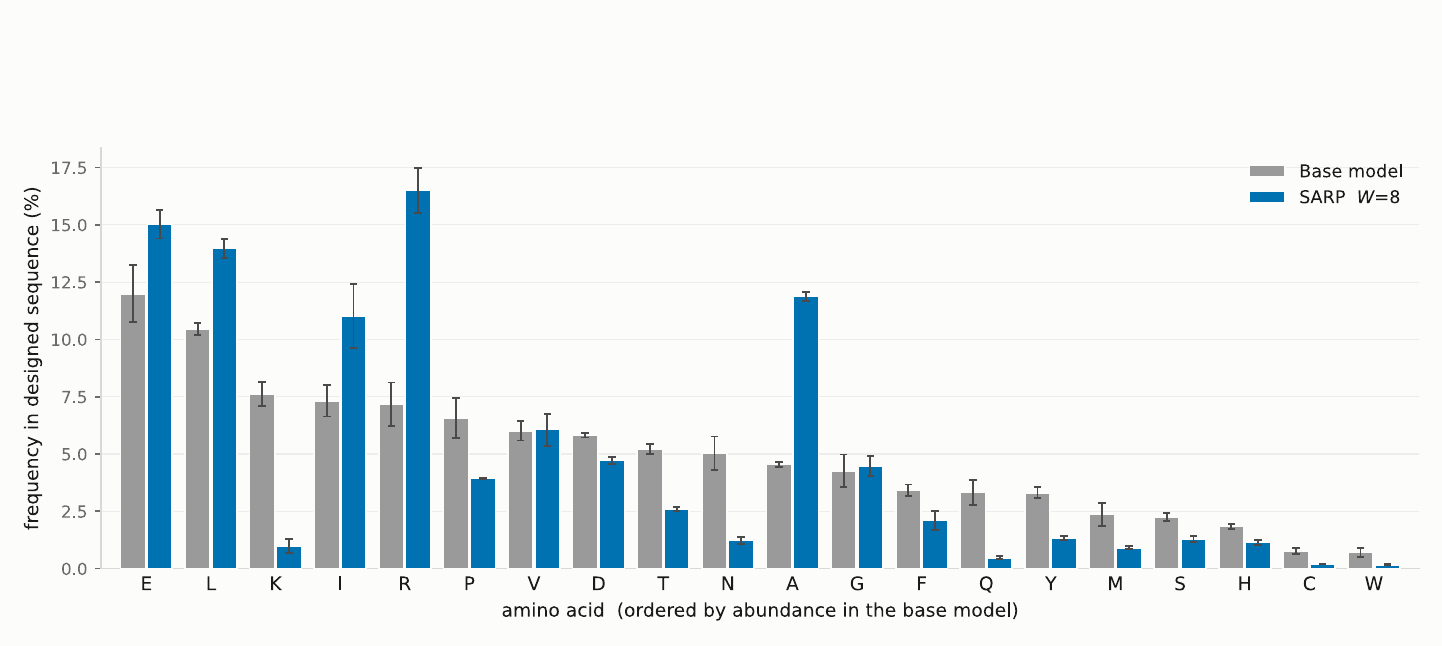}
    \caption{
    \textbf{Amino-acid composition before and after SARP post-training.}
    Mean residue frequencies are shown for the pretrained base model and the later $W=8$ SARP checkpoint (step 177), averaged across four small-molecule binder targets. Error bars indicate variability across ligand targets.
    }
    \label{fig:aa_composition_w8}
\vspace{10pt}
\end{figure}

Table~\ref{tab:app_output_shift} shows the evolution of the $W=8$ lineage. Sequence-associated changes become more pronounced over training. At step 47, within the gradient-probed window, alanine frequency is shifted by $+2.38$ pretrained-model standard deviations and sequence entropy by $-3.63$. At the later checkpoint, the corresponding shifts increase to $+3.48$ for alanine frequency, $-4.35$ for sequence entropy, and $+3.09$ for hydrophobic-residue fraction. In raw composition, mean alanine frequency increases from $4.5\%$ in the pretrained model to $11.9\%$ at the later $W=8$ checkpoint. Figure~\ref{fig:aa_composition_w8} further shows that this shift reflects a broader redistribution of amino-acid usage rather than an isolated change in alanine frequency.

The C$\alpha$ backbone also undergoes substantial reorganization. At the later checkpoint, the fraction of long-range contacts decreases by $1.00$ standard deviations and relative contact order by $0.89$, while the fraction of C$\alpha$ pairs separated by 8--10~\AA{} increases by $1.55$. In contrast, radius of gyration changes by only $-0.04$ standard deviations. Thus, late in training the overall structural scale is nearly preserved while the internal contact topology shifts toward more local packing.

These measurements reinforce an important distinction: gradient norms describe where optimization pressure is applied, and the resulting sequence and backbone changes reflect the coupled effect of reinforcement, endpoint supervision, and the model's joint sequence--structure parameterization.

\begin{table}[t]
\centering
\caption{
\textbf{Output-level changes along the instrumented $W=8$ SARP lineage.}
Values report shifts relative to the pretrained model in units of the pretrained-model standard deviation, computed per ligand and averaged across the four small-molecule binder targets. Step 47 lies within the gradient-probed window, whereas step 177 is the later checkpoint used for the output-level comparison.
}
\label{tab:app_output_shift}
\small
\setlength{\tabcolsep}{6pt}
\begin{tabular}{lrr}
\toprule
\textbf{Feature}
& \textbf{$W{=}8$ @47}
& \textbf{$W{=}8$ @177} \\
\midrule
Long-range contact fraction
& -0.26 & -1.00 \\

Relative contact order
& -0.61 & -0.89 \\

C$\alpha$ distance 6--8~\AA
& +1.68 & +1.32 \\

C$\alpha$ distance 8--10~\AA
& +1.47 & +1.55 \\

C$\alpha$ distance $>20$~\AA
& -1.32 & -0.75 \\

Radius of gyration
& -0.92 & -0.04 \\
\midrule
Alanine fraction
& +2.38 & +3.48 \\

Sequence entropy
& -3.63 & -4.35 \\

Hydrophobic fraction
& +1.27 & +3.09 \\

Helix fraction
& +1.04 & +1.82 \\
\bottomrule
\end{tabular}
\end{table}

\section{Ablation on Beam-Search Scale and Supervision Duration}
\label{app:beam_size}

\begin{figure*}[t]
\centering
\includegraphics[width=0.9\textwidth]{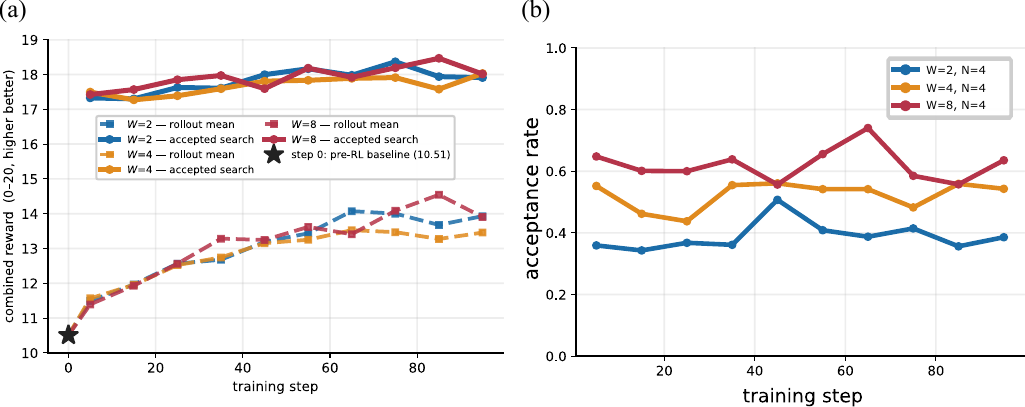}
\caption{
\textbf{Effect of beam-search scale on search-time targets in the small-molecule binder benchmark.}
Search candidates are ranked using the combined score defined in Equation~\ref{eq:sm_binder_search_score}, with higher values indicating better designs. A candidate is accepted for supervision only if its score is at least as high as the best score among the corresponding 32 native rollout samples. All configurations use four search branches. \textbf{(a)} Mean score of the accepted searched candidates during post-training. Because acceptance is defined relative to the rollout maximum, these curves correspond to the selected supervision targets rather than an unconditional average over all search candidates. \textbf{(b)} Fraction of searched candidates that satisfy the acceptance criterion. Increasing search scale generally increases the frequency with which search identifies candidates exceeding the native rollout maximum.
}
\label{fig:combined-reward}
\vspace{10pt}
\end{figure*}

We investigate two coupled design choices in search-augmented post-training: the strength of beam search and the duration of search supervision. We first study beam-search scale on the small-molecule binder benchmark. Across all beam-width configurations, we keep the number of search branches fixed and compare model performance. A search candidate is retained for supervision only if its score $S$ matches or exceeds the largest $S$ among the 32 native rollout samples in the corresponding group (\texttt{acceptance\_threshold}~$=$~\texttt{max\_rollout}). Figure~\ref{fig:combined-reward} characterizes the resulting search-time targets and their acceptance rate, while Table~\ref{tab:bs_ab_perlig_top30} reports downstream generation performance. Increasing beam width generally improves the quality or availability of accepted search targets, but these gains do not translate monotonically to the final generator.

\begin{table}[t]
\centering
\caption{
\textbf{Beam-search width ablation.}
Results are evaluated on the top 30\% of 200 generated samples, ranked using the combined $\Delta G$ and min-iPAE criterion. Each block corresponds to one ligand, and rows compare beam widths $W\in\{2,4,8\}$ with four search branches and search supervision enabled throughout training. Best and second-best results within each ligand are shown in \textbf{bold} and \underline{underlined}, respectively.
}
\label{tab:bs_ab_perlig_top30}

\scriptsize
\setlength{\tabcolsep}{1.5pt}
\renewcommand{\arraystretch}{1.05}

{
\begin{tabular}{lcc|rrrrrr}
\toprule
\multirow{2}{*}{\textbf{Method}}
& \multicolumn{2}{c|}{\textbf{Configuration}}
& \multicolumn{6}{c}{\textbf{Evaluation}} \\
\cmidrule(lr){2-3}
\cmidrule(l){4-9}
& \textbf{RL}
& \makecell{\textbf{Search}\\\textbf{Sup.}}
& \makecell{\textbf{$\Delta G$}\\\textbf{REU} $(\downarrow)$}
& \makecell{\textbf{min-iPAE}\\\textbf{\AA} $(\downarrow)$}
& \makecell{\textbf{pLDDT}\\$(\uparrow)$}
& \makecell{\textbf{scRMSD}\\\textbf{\AA} $(\downarrow)$}
& \makecell{\textbf{ligRMSD}\\\textbf{\AA} $(\downarrow)$}
& \makecell{\textbf{Div.}\\\textbf{meanTM} $(\downarrow)$} \\
\midrule

\rowcolor{tablegray}
\multicolumn{9}{l}{\rule[-1.5mm]{0pt}{5mm}\textit{\textbf{FAD}}} \\

SARP ($W{=}2$)
& \checkmark & \checkmark
& \textbf{-1.05}
& 3.44
& \underline{78.74}
& \textbf{1.134}
& \textbf{8.94}
& \textbf{0.385} \\

SARP ($W{=}4$)
& \checkmark & \checkmark
& \underline{-0.81}
& \textbf{3.28}
& \textbf{78.93}
& \underline{1.191}
& 10.02
& \underline{0.428} \\

SARP ($W{=}8$)
& \checkmark & \checkmark
& -0.24
& \underline{3.38}
& 77.99
& 1.206
& \underline{9.92}
& 0.445 \\

\midrule
\rowcolor{tablegray}
\multicolumn{9}{l}{\rule[-1.5mm]{0pt}{5mm}\textit{\textbf{IAI}}} \\

SARP ($W{=}2$)
& \checkmark & \checkmark
& \textbf{-25.69}
& \underline{4.41}
& \underline{77.27}
& \underline{1.22}
& \textbf{6.53}
& \underline{0.432} \\

SARP ($W{=}4$)
& \checkmark & \checkmark
& \underline{-22.30}
& 4.52
& 76.97
& 1.353
& \underline{7.02}
& \textbf{0.418} \\

SARP ($W{=}8$)
& \checkmark & \checkmark
& -22.24
& \textbf{4.07}
& \textbf{77.84}
& \textbf{1.192}
& 7.89
& 0.447 \\

\midrule
\rowcolor{tablegray}
\multicolumn{9}{l}{\rule[-1.5mm]{0pt}{5mm}\textit{\textbf{OQO}}} \\

SARP ($W{=}2$)
& \checkmark & \checkmark
& \textbf{-16.63}
& \underline{2.77}
& \underline{79.92}
& 1.31
& \textbf{5.47}
& \textbf{0.414} \\

SARP ($W{=}4$)
& \checkmark & \checkmark
& \underline{-14.31}
& 2.98
& \textbf{80.04}
& \underline{1.259}
& \underline{6.53}
& \underline{0.428} \\

SARP ($W{=}8$)
& \checkmark & \checkmark
& -12.89
& \textbf{2.72}
& 79.82
& \textbf{1.239}
& 7.82
& 0.433 \\

\midrule
\rowcolor{tablegray}
\multicolumn{9}{l}{\rule[-1.5mm]{0pt}{5mm}\textit{\textbf{SAM}}} \\

SARP ($W{=}2$)
& \checkmark & \checkmark
& \textbf{-1.20}
& 4.08
& \underline{80.47}
& 1.20
& \textbf{7.01}
& \textbf{0.407} \\

SARP ($W{=}4$)
& \checkmark & \checkmark
& \underline{-0.12}
& \textbf{2.81}
& \textbf{80.64}
& \underline{1.144}
& 7.92
& 0.450 \\

SARP ($W{=}8$)
& \checkmark & \checkmark
& 0.20
& \underline{3.62}
& 80.04
& \textbf{1.138}
& \underline{7.55}
& \underline{0.426} \\

\bottomrule
\end{tabular}
}
\end{table}

We next examine how long the searched endpoints should remain under direct supervision. We vary the duration of Search-SFT under weak ($W=2$) and strong ($W=8$) search under a maximum training budget of 200 optimization steps (Table~\ref{tab:search_stop_ablation}). The effect of supervision duration depends strongly on search scale, particularly for structural diversity. Under weak search, full supervision remains highly competitive and gives the best diversity (meanTM $=0.410$), together with the best min-iPAE, pLDDT, and scRMSD. Turning off Search-SFT at step 90 mainly improves $\Delta G$ ($-12.69$ vs.\ $-11.15$ REU), while turning it off at step 135 gives the lowest ligRMSD ($6.89$ vs.\ $6.99$~\AA). In contrast, under stronger search, persistent supervision produces a much more concentrated generator, with meanTM increasing to $0.438$. Turning off Search-SFT at step 45 reduces meanTM to $0.412$ while also improving $\Delta G$ from $-8.79$ to $-12.02$ REU, pLDDT from $78.92$ to $79.54$, and scRMSD from $1.20$ to $1.14$~\AA. Full supervision retains an advantage only in min-iPAE.

\begin{table}[t]
\centering
\caption{
\textbf{Interaction between beam-search scale and search-supervision duration.} Results are macro-averaged over FAD, IAI, OQO, and SAM on the top 30\% of 200 generations per ligand. ``Full'' keeps search supervision active throughout post-training. Best results within each beam width are shown in \textbf{bold}, and second-best results are \underline{underlined}.
}
\label{tab:search_stop_ablation}

\scriptsize
\setlength{\tabcolsep}{3.0pt}
\renewcommand{\arraystretch}{1.05}

\begin{tabular}{cc|rrrrrr}
\toprule
\textbf{Beam width}
& \makecell{\textbf{SFT}\\\textbf{turn-off}}
& \makecell{\textbf{$\Delta G$} $\downarrow$\\\textbf{REU}}
& \makecell{\textbf{min-iPAE} $\downarrow$\\\textbf{\AA}}
& \makecell{\textbf{pLDDT} $\uparrow$\\\textbf{}}
& \makecell{\textbf{scRMSD} $\downarrow$\\\textbf{\AA}}
& \makecell{\textbf{ligRMSD} $\downarrow$\\\textbf{\AA}}
& \makecell{\textbf{Div.} $\downarrow$\\\textbf{meanTM}} \\
\midrule

\multirow{3}{*}{$W=2$}
& Full
& -11.15
& \textbf{3.67}
& \textbf{79.10}
& \textbf{1.22}
& \underline{6.99}
& \textbf{0.410} \\

& 90
& \textbf{-12.69}
& \underline{4.28}
& \underline{78.55}
& \underline{1.31}
& 7.14
& 0.421 \\

& 135
& \underline{-12.49}
& 4.57
& 77.67
& 1.36
& \textbf{6.89}
& \underline{0.415} \\

\cmidrule(lr){1-8}

\multirow{4}{*}{$W=8$}
& Full
& -8.79
& \textbf{3.45}
& 78.92
& \underline{1.20}
& 8.30
& 0.438 \\

& 45
& \textbf{-12.02}
& 3.94
& \textbf{79.54}
& \textbf{1.14}
& \underline{7.03}
& \textbf{0.412} \\

& 90
& \underline{-11.34}
& \underline{3.73}
& \underline{79.33}
& 1.25
& \textbf{6.82}
& \underline{0.415} \\

& 140
& -10.71
& 4.27
& 78.50
& 1.27
& 7.59
& 0.421 \\
\bottomrule
\end{tabular}
\vspace{10pt}
\end{table}

\begin{figure*}[t]
\centering
\includegraphics[width=\textwidth]{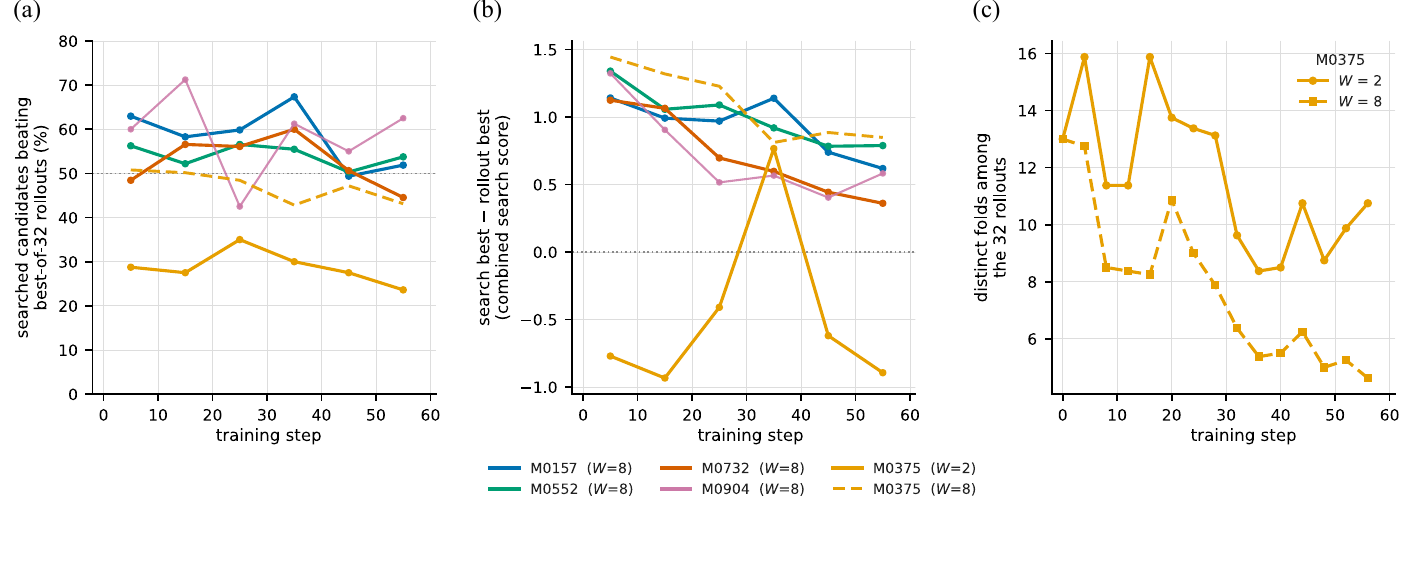}
\caption{
\textbf{Search advantage and diversity dynamics during enzyme post-training.}
\textbf{(a)} Fraction of searched candidates whose reward exceeds the best of the corresponding 32 native rollout samples. Search frequently identifies candidates beyond the native rollout maximum. M0375 uses beam width $W=2$ in the main configuration; the dashed curve shows the same target with $W=8$. \textbf{(b)} Reward margin between the best searched endpoint and the best native rollout. The margin generally decreases over training, indicating that native rollouts progressively approach the quality of search-discovered endpoints. \textbf{(c)} Structural diversity of the 32 native rollouts during post-training on M0375, measured by the number of distinct Foldseek clusters. Wider search supervision ($W=8$) leads to a substantially faster reduction in rollout diversity than $W=2$.
}
\label{fig:search_dynamics}
\vspace{10pt}
\end{figure*}

To further examine the training dynamics underlying this trade-off, we perform a complementary analysis in the enzyme-design setting. Figure~\ref{fig:search_dynamics} compares searched endpoints with the native rollout distribution during post-training. Search frequently identifies candidates that outperform even the best of 32 native rollouts, while the reward margin between the best searched endpoint and the best native rollout generally decreases over training, indicating that the improving policy progressively approaches the quality of search-discovered endpoints. Moreover, on M0375, increasing the beam width from $W=2$ to $W=8$ causes a substantially faster reduction in the structural diversity of the native rollouts. These dynamics are consistent with the duration ablation above: search can provide a useful optimization signal, particularly earlier in training, but stronger and persistent supervision can increasingly concentrate the learned distribution.

Overall, these results show that search scale and supervision duration should not be optimized independently. Stronger search can provide more competitive supervised endpoints, but increasing search strength does not consistently improve downstream generation, and prolonged supervision under strong search can substantially reduce structural diversity. Conversely, weaker search can tolerate longer supervision without the same degree of concentration. The appropriate Search-SFT schedule therefore depends on the strength of the search procedure and the evolving gap between searched endpoints and the current policy's own rollouts.

\section{Ablation on Search-Derived vs.\ Rollout-Derived Endpoint Supervision}
\label{app:rollout_source_ablation}

To isolate the effect of the source of supervised endpoints, we compare SARP against a matched rollout-derived control, denoted SARP-Rollout. SARP uses high-reward endpoints obtained through reward-guided search and SARP-Rollout replaces these targets with high-reward endpoints selected directly from the ordinary on-policy rollout group. All other optimization components, including DGPO, reference regularization, and the endpoint-supervision objective, are unchanged.

SARP-Rollout is intended as a \emph{source-control ablation} rather than as an independently tuned competing method. We therefore match the training horizon and supervision exposure to the corresponding SARP configuration, so that the primary difference is the source of the supervised endpoints. For the small-molecule binder experiments, both variants use full endpoint supervision under the same 200-step optimization horizon. For enzyme design, SARP-Rollout uses the same target-specific total training horizon and the same number of supervised steps as the corresponding SARP run. Because the enzyme horizons are inherited from the SARP runs rather than independently optimized for SARP-Rollout, these results should not be interpreted as the best achievable performance of an independently tuned rollout-distillation method.

\paragraph{Small-molecule binder design.}
Table~\ref{tab:rollout_source_smallmol} compares full-supervision SARP and SARP-Rollout under the same 200-step training horizon. The two endpoint sources yield very similar overall binder quality. SARP-Rollout achieves slightly better binding energy, scRMSD, and pLDDT, whereas search-derived SARP achieves better min-iPAE, ligand RMSD, and structural diversity. In particular, mean structural similarity decreases from $0.426$ for SARP-Rollout to $0.410$ for SARP, indicating modestly greater diversity under search-derived supervision. These results suggest that, for small-molecule binder optimization, endpoint source has relatively little effect on local quality under this training budget, while still affecting the distribution of generated structures.

\begin{table}[t]
\centering
\caption{
Endpoint-source ablation for small-molecule binder design.
SARP-Rollout and SARP use full endpoint supervision under the same
200-step optimization horizon. Results are macro-averaged over
FAD, IAI, OQO, and SAM on the top 30\% of ranked designs.
Best results are shown in bold, and second-best results are underlined.
}
\label{tab:rollout_source_smallmol}
\small
\begin{tabular}{lcccccc}
\toprule
Method
& $\Delta G \downarrow$
& min-iPAE $\downarrow$
& scRMSD $\downarrow$
& ligRMSD $\downarrow$
& pLDDT $\uparrow$
& Div. $\downarrow$ \\
\midrule
Base model
& 1.86
& 5.82
& 3.61
& 9.87
& 69.35
& \textbf{0.351} \\

SARP-Rollout
& \textbf{-11.20}
& \underline{3.88}
& \textbf{1.19}
& \underline{7.32}
& \textbf{79.21}
& 0.426 \\

SARP
& \underline{-11.15}
& \textbf{3.67}
& \underline{1.22}
& \textbf{6.99}
& \underline{79.10}
& \underline{0.410} \\
\bottomrule
\end{tabular}
\end{table}

\paragraph{Enzyme design.}
The distinction becomes substantially larger in the target-specific enzyme setting (Table~\ref{tab:rollout_source_enzyme}). Rollout-derived supervision retains local geometric quality comparable to search-derived supervision: averaged over the five targets, SARP-Rollout achieves catalytic-site RMSD of $1.35$~\AA{} and backbone RMSD of $0.53$~\AA{}, compared with $1.38$~\AA{} and $0.59$~\AA{} for SARP. However, the diversity of successful designs differs markedly. SARP produces $42.2$ unique passing Foldseek clusters per target on average, compared with $21.0$ for SARP-Rollout, while also achieving a higher average pass rate ($69.4\%$ vs.\ $62.2\%$).

Together, the two settings indicate that search-derived supervision is not simply a stronger local fitting signal. Rollout-derived supervision can match or occasionally outperform search-derived supervision on individual geometric metrics, particularly in the small-molecule setting. The larger difference appears in which successful regions of structure space are reinforced: search-derived supervision preserves greater diversity, with the effect becoming especially pronounced on the harder enzyme-design tasks.

\begin{table*}[t]
\centering
\caption{
Endpoint-source ablation for target-specific enzyme design.
SARP-Rollout uses the same total training horizon and endpoint-supervision
duration as the corresponding SARP run. Results use 100 standard
generations without inference-time search. Train \#step is reported as
$a(b)$, where $a$ is the total number of post-training steps and $b$ is
the number of steps with endpoint supervision enabled.
Best results within each target are shown in bold, and second-best results are underlined.
}
\label{tab:rollout_source_enzyme}

\scriptsize
\setlength{\tabcolsep}{1.2pt}
\renewcommand{\arraystretch}{0.85}

\begin{tabular}{llccccccc}
\toprule
Target & Method & Train \#step
& Cat. match $\uparrow$
& Cat. RMSD $\downarrow$
& BB RMSD $\downarrow$
& Lig. clash $\downarrow$
& Pass $\uparrow$
& Unique pass $\uparrow$ \\
\midrule

\multirow{3}{*}{M0732}
& Base model    & --     & \underline{0.998} & 2.95 & 1.49 & \underline{0.008\%} & 20\% & 17 \\
& SARP-Rollout & 60(20) & \textbf{1.000} & \textbf{1.09} & \textbf{0.52} & 0.010\% & \underline{80\%} & \underline{22} \\
& SARP         & 60(20) & \textbf{1.000} & \underline{1.11} & \underline{0.58} & \textbf{0.006\%} & \textbf{89\%} & \textbf{44} \\
\midrule

\multirow{3}{*}{M0157}
& Base model    & --     & \underline{0.999} & 2.74 & 1.77 & \textbf{0.001\%} & 18\% & \underline{17} \\
& SARP-Rollout & 90(30) & \textbf{1.000} & \underline{1.35} & \textbf{0.54} & 0.007\% & \underline{63\%} & \textbf{43} \\
& SARP         & 90(30) & \textbf{1.000} & \textbf{1.34} & \underline{0.58} & \underline{0.003\%} & \textbf{74\%} & \textbf{43} \\
\midrule

\multirow{3}{*}{M0552}
& Base model    & --     & \underline{0.998} & 3.09 & 1.52 & 0.004\% & 11\% & 7 \\
& SARP-Rollout & 90(30) & \textbf{1.000} & \underline{1.42} & \textbf{0.47} & \textbf{0.000\%} & \underline{58\%} & \underline{31} \\
& SARP         & 90(30) & \textbf{1.000} & \textbf{1.36} & \underline{0.57} & \underline{0.003\%} & \textbf{72\%} & \textbf{54} \\
\midrule

\multirow{3}{*}{M0904}
& Base model    & --      & \textbf{1.000} & 2.39 & 1.28 & \textbf{0.000\%} & 21\% & \underline{12} \\
& SARP-Rollout & 140(20) & \underline{0.999} & \textbf{1.06} & \textbf{0.55} & \underline{0.001\%} & \textbf{92\%} & 1 \\
& SARP         & 140(20) & \textbf{1.000} & \underline{1.20} & \underline{0.60} & \textbf{0.000\%} & \underline{88\%} & \textbf{52} \\
\midrule

\multirow{3}{*}{M0375}
& Base model    & --     & \underline{0.999} & 3.18 & 1.49 & 0.011\% & 5\% & 3 \\
& SARP-Rollout & 80(20) & \underline{0.999} & \textbf{1.85} & \textbf{0.56} & \textbf{0.003\%} & \underline{18\%} & \underline{8} \\
& SARP         & 80(20) & \textbf{1.000} & \underline{1.91} & \underline{0.63} & \underline{0.008\%} & \textbf{24\%} & \textbf{18} \\
\midrule

\multirow{3}{*}{Average}
& Base model    & -- & \underline{0.999} & 2.87 & 1.51 & \underline{0.005\%} & 15.0\% & 11.2 \\
& SARP-Rollout & -- & \textbf{1.000} & \textbf{1.35} & \textbf{0.53} & \textbf{0.004\%} & \underline{62.2\%} & \underline{21.0} \\
& SARP         & -- & \textbf{1.000} & \underline{1.38} & \underline{0.59} & \textbf{0.004\%} & \textbf{69.4\%} & \textbf{42.2} \\
\bottomrule
\end{tabular}
\vspace{10pt}
\end{table*}

\paragraph{\rev{Structural novelty of search-derived endpoints.}}
\label{app:search_novelty}

\begingroup
\color{black}
To investigate whether search-derived supervision provides structural information beyond ordinary on-policy sampling, we analyze the structural coverage of reward-accepted search endpoints relative to their corresponding rollout groups. At each training rank-step, we jointly cluster the 32 ordinary rollout endpoints and accepted search endpoints using Foldseek with a TM-score threshold of 0.5. We define the accepted structural novelty as
\begin{equation}
    \mathrm{Novelty}
    =
    \frac{
        |\mathcal{C}_{\mathrm{accepted}}
        \setminus
        \mathcal{C}_{\mathrm{rollout}}|
    }{
        |\mathcal{C}_{\mathrm{accepted}}|
    },
\end{equation}
where $\mathcal{C}_{\mathrm{accepted}}$ and $\mathcal{C}_{\mathrm{rollout}}$ denote the structural clusters occupied by accepted search endpoints and ordinary rollouts, respectively. Clustering is performed independently at each rank-step, and cluster counts are aggregated across evaluated rank-steps. We additionally report the search acceptance rate, defined as the fraction of rank-steps in which the best searched candidate exceeds the best ordinary rollout in reward.

\begin{center}
\small
\setlength{\tabcolsep}{6pt}
\renewcommand{\arraystretch}{1.05}
\begin{tabular}{llcc}
\toprule
Target & Configuration
& Accepted novelty $\uparrow$
& Acceptance rate $\uparrow$ \\
\midrule
M0375 & SARP ($W=2$) & 33.3\% (32/96) & 37.5\% \\
M0552 & SARP ($W=8$) & 78.4\% (69/88) & 82.0\% \\
M0732 & SARP ($W=8$) & 28.4\% (27/95) & 83.6\% \\
M0904 & SARP ($W=8$) & 20.0\% (7/35) & 75.0\% \\
\midrule
SM binder & SARP ($W=2$) & 45.1\% (185/410) & 46.2\% \\
\bottomrule
\end{tabular}
\end{center}

Across three enzyme targets with $W=8$, 47.2\% of reward-accepted search clusters are absent from the corresponding on-policy rollout groups. We observe a similar effect in small-molecule binder training, where 45.1\% of accepted search clusters are absent from concurrent rollouts. These results show that search-derived endpoint supervision provides additional structural coverage beyond selecting high-reward samples already represented in the ordinary rollout group.
\endgroup


\section{Trajectory-Based GRPO Implementation}
\label{sec:grpo_baseline}

For comparison with the trajectory-free DGPO update in Section~\ref{sec:dgpo}, we implement a direct Flow-GRPO-style baseline~\citep{liu2026flow} that treats the base model's generation process as a long-horizon policy trajectory. This baseline uses the same rollout groups and group-relative advantages $A^{(g)}$ defined in Section~\ref{sec:reward_advantage} and it differs only in how the advantages are used to update the policy. Unlike DGPO that operates on re-noised final samples, trajectory-based GRPO requires caching intermediate rollout states and computing old/new policy ratios along the denoising trajectory.

First, we summarize several adaptations to apply GRPO to the coupled, partially latent Complexa-style generator:

\begin{itemize}
    \item \textbf{Dual-modality trajectory.}
    The base model generates each structure through two coupled trajectories, one for explicit $C_{\alpha}$ backbone coordinates and one for non-$C_{\alpha}$ atomic latents. We therefore compute transition probabilities and importance ratios separately for the backbone and latent modalities.

    \item \textbf{Per-modality clipping.}
    We apply PPO clipping separately to the backbone and latent ratios before summing the surrogate losses. This gives each modality its own trust region and prevents excessive drift in one modality from suppressing the learning signal in the other.

    \item \textbf{Shared final-structure advantage.}
    Like DGPO, the same group-relative advantage $A^{(g)}$ is used for both modalities because the rewards are computed on the final all-atom structure and generally depend jointly on backbone placement and non-$C_{\alpha}$ atomic detail.

    \item \textbf{Stochastic-step subset.}
    Importance ratios are computed only on selected stochastic denoising steps. Deterministic ODE tail steps in the default \complexa{} sampler have zero transition noise and are therefore excluded because they do not define stochastic transition probabilities. Flow-GRPO~\citep{liu2026flow} also proposes a fast variant that samples only a single SDE step along the denoising trajectory, uses ODE integration for the remaining steps, and applies the policy update only at that stochastic step. We tested this strategy, but found it less suitable for our protein generation setting: a small number of stochastic steps did not provide sufficient within-group diversity and deviated from the standard \complexa{} inference schedule used for high-quality generation. We therefore compute GRPO updates on selected stochastic steps from the full \complexa{} SDE rollout. 
\end{itemize}

Algorithm~\ref{alg:grpo_training} summarizes the implementation.

\begin{algorithm}[t]
\caption{Trajectory-Based GRPO Training Loop}
\label{alg:grpo_training}
\begin{algorithmic}[1]
\Require Online policy $\theta$, reference policy $\theta_{\mathrm{ref}}$, behavior policy $\theta_{\mathrm{old}}$, design dataset $\mathcal{D}$, group size $G$, integration steps $K=400$, selected stochastic steps $\mathcal{S}$.
\State Initialize $\theta$ from the pretrained base model weights.
\State Set $\theta_{\mathrm{ref}}\leftarrow\theta$ and freeze $\theta_{\mathrm{ref}}$.
\State Set $\theta_{\mathrm{old}}\leftarrow\theta$.
\For{each optimizer step}
    \State Sample a design condition $\mathcal{C}\sim\mathcal{D}$.
    \State Generate $G$ stochastic rollouts from $\theta_{\mathrm{old}}$ under the same condition $\mathcal{C}$.
    \For{each rollout $g=1,\ldots,G$}
        \State Cache the full denoising trajectory $\{\bx_{\tau_k}^{(g,m)}\}_{k=0}^{K}$ for $m\in\{\mathrm{bb},\mathrm{lat}\}$.
        \State Cache behavior log-probabilities $\log\pi_{\theta_{\mathrm{old}}}^{m}$ on selected stochastic steps $k\in\mathcal{S}$.
        \State Decode the final generated structure $\bx_1^{(g)}$.
        \State Compute task rewards and structural penalties on $\bx_1^{(g)}$.
    \EndFor
    \State Compute group-relative advantages $\{A^{(g)}\}_{g=1}^{G}$ from the rollout rewards.
    \For{each selected stochastic step $k\in\mathcal{S}$}
        \For{each rollout $g$ and modality $m\in\{\mathrm{bb},\mathrm{lat}\}$}
            \State Recompute current log-probability $\log\pi_{\theta}^{m}\!\left(\bx_{\tau_{k+1}}^{(g,m)}\mid \bx_{\tau_k}^{(g)}\right)$.
            \State Compute importance ratio
            $
            \rho_k^{(g,m)}
            =
            \exp\!\left(
            \log\pi_{\theta}^{m}
            -
            \log\pi_{\theta_{\mathrm{old}}}^{m}
            \right).
            $
        \EndFor
    \EndFor
    \State Compute the per-modality clipped policy loss $\mathcal{L}_{\mathrm{policy}}$.
    \State Compute the reference regularization $\mathcal{L}_{\mathrm{KL}}$ against $\theta_{\mathrm{ref}}$.
    \State Update $\theta$ by minimizing
    $
    \mathcal{L}_{\mathrm{GRPO}}
    =
    \mathcal{L}_{\mathrm{policy}}
    +
    \beta_{\mathrm{kl}}\mathcal{L}_{\mathrm{KL}}.
    $
    \If{optimizer step is divisible by $N_{\mathrm{old}}$}
        \State Re-synchronize the behavior policy: $\theta_{\mathrm{old}}\leftarrow\theta$.
    \EndIf
\EndFor
\end{algorithmic}
\end{algorithm}

\paragraph{Denoising trajectory as a policy.}
For each design condition $\mathcal{C}$, we generate a group of $G$ samples with the stochastic \complexa{} sampler over the integration schedule
$0=\tau_0<\tau_1<\cdots<\tau_K=1$, where $K=400$. For each sample $g$ and modality $m\in\{\mathrm{bb},\mathrm{lat}\}$, we retain the trajectory $\{\bx_{\tau_k}^{(g,m)}\}_{k=0}^{K}$. 

Intuitively, each stochastic sampler step consists of a deterministic prediction plus injected SDE noise. The deterministic part gives the next state that the sampler would take without additional noise, analogous to an ODE update. The SDE sampler then adds Gaussian noise around this mean, making the realized next state a sample from a Gaussian transition kernel. At each stochastic step, the sampler defines a Gaussian transition whose mean is given by a score-corrected Langevin drift. Specifically, the score associated with the flow-matching velocity is
\begin{equation}
\bs_{\theta}^{m}\!\left(\bx_{\tau_k}^{(g)},\tau_k\right)
=
\frac{
\tau_k\,\bv_{\theta}^{m}\!\left(\bx_{\tau_k}^{(g)},\tau_k\right)
-
\bx_{\tau_k}^{(g,m)}
}{
\alpha_m^2(1-\tau_k)
},
\end{equation}
where $\alpha_m$ is the modality-specific reference scale. The one-step transition mean is then
\begin{equation}
\boldsymbol{\mu}_{\theta}^{m}\!\left(\bx_{\tau_k}^{(g)},\tau_k\right)
=
\bx_{\tau_k}^{(g,m)}
+
\left[
\bv_{\theta}^{m}\!\left(\bx_{\tau_k}^{(g)},\tau_k\right)
+
g_{\tau_k}
\bs_{\theta}^{m}\!\left(\bx_{\tau_k}^{(g)},\tau_k\right)
\right]\Delta\tau_k,
\end{equation}
with $\Delta\tau_k=\tau_{k+1}-\tau_k$ and SDE noise schedule $g_{\tau_k}$. The per-step noise scale is
\begin{equation}
\sigma_{\tau_k}^{m}
=
\sqrt{
2g_{\tau_k}\lambda_{\mathrm{noise}}^{m}\Delta\tau_k
},
\end{equation}
where $\lambda_{\mathrm{noise}}^{m}$ is the modality-specific sampler noise coefficient. The sampled next state is therefore
\begin{equation}
\bx_{\tau_{k+1}}^{(g,m)}
=
\boldsymbol{\mu}_{\theta}^{m}\!\left(\bx_{\tau_k}^{(g)},\tau_k\right)
+
\sigma_{\tau_k}^{m}\boldsymbol{\xi}_k^{(g,m)},
\qquad
\boldsymbol{\xi}_k^{(g,m)}\sim\mathcal{N}(0,I).
\end{equation}
Here $\bx_{\tau_k}^{(g)}=(\bx_{\tau_k}^{(g,\mathrm{bb})},\bx_{\tau_k}^{(g,\mathrm{lat})})$ denotes the full joint state, while $\boldsymbol{\mu}_{\theta}^{m}$ predicts the next-state mean for modality $m$.

The corresponding per-step log-probability is
\begin{equation}
\begin{aligned}
\log\pi_{\theta}^{m}\!\left(
\bx_{\tau_{k+1}}^{(g,m)}
\mid
\bx_{\tau_k}^{(g)}
\right)
&=
\log\mathcal{N}\!\left(
\bx_{\tau_{k+1}}^{(g,m)};
\boldsymbol{\mu}_{\theta}^{m}\!\left(\bx_{\tau_k}^{(g)},\tau_k\right),
(\sigma_{\tau_k}^{m})^2 I
\right) \\
&=
-\frac{d_m^{(g)}}{2}
\log\!\left(2\pi(\sigma_{\tau_k}^{m})^2\right)
-
\frac{
\left\|
\bx_{\tau_{k+1}}^{(g,m)}
-
\boldsymbol{\mu}_{\theta}^{m}\!\left(\bx_{\tau_k}^{(g)},\tau_k\right)
\right\|_{\mathrm{mask}}^2
}{
2(\sigma_{\tau_k}^{m})^2
}.
\end{aligned}
\end{equation}
During rollout, these log-probabilities are cached under the behavior policy $\theta_{\mathrm{old}}$ for selected stochastic steps $\mathcal{S}\subseteq\{0,\ldots,K-1\}$. Deterministic ODE tail steps with $\sigma_{\tau_k}^{m}=0$ are excluded from $\mathcal{S}$ because they do not define stochastic transition probabilities for importance-ratio estimation.

\paragraph{Importance ratios and clipped objective.}
At each selected step $k\in\mathcal{S}$, we compute a per-modality importance ratio
\begin{equation}
\rho_k^{(g,m)}
=
\exp\!\left[
\log\pi_{\theta}^{m}\!\left(
\bx_{\tau_{k+1}}^{(g,m)}
\mid
\bx_{\tau_k}^{(g)}
\right)
-
\log\pi_{\theta_{\mathrm{old}}}^{m}\!\left(
\bx_{\tau_{k+1}}^{(g,m)}
\mid
\bx_{\tau_k}^{(g)}
\right)
\right].
\end{equation}
As in DGPO, we use the same scalar group-relative advantage $A^{(g)}$ for both modalities because the rewards are computed on the final all-atom structure. The trajectory-based GRPO policy loss is the clipped PPO surrogate~\citep{schulman2017proximal}, averaged over selected steps, samples, and modalities:
\begin{equation}
\mathcal{L}_{\mathrm{policy}}
=
-
\mathbb{E}_{k\in\mathcal{S}}
\left[
\frac{1}{G}
\sum_{g=1}^{G}
\sum_{m\in\{\mathrm{bb},\mathrm{lat}\}}
\min\!\left(
\rho_k^{(g,m)}A^{(g)},
\operatorname{clip}\!\left(\rho_k^{(g,m)},1-\epsilon,1+\epsilon\right)A^{(g)}
\right)
\right],
\qquad
\epsilon=0.2 .
\end{equation}
We apply clipping separately to the backbone and latent ratios before summing the surrogate losses. This gives each modality its own trust region, which is useful because the backbone and latent trajectories have different scales and optimization dynamics. If one modality drifts outside the clipping range, only that modality's update is clipped, while the other modality can still receive a learning signal. A joint-ratio alternative would multiply the backbone and latent ratios before clipping, but this can overly couple the two updates: drift in one modality can suppress the update for both, while opposite ratio changes can partially cancel. We therefore use per-modality clipping for the GRPO baseline.

This objective directly increases the probability of trajectory transitions that lead to above-average final samples and decreases the probability of transitions that lead to below-average samples.

\paragraph{Reference regularization.}
We regularize the online policy toward the reference policy using the KL divergence between the Gaussian transition kernels. For equal variances, this reduces to a scaled squared difference between transition means:
\begin{equation}
\mathcal{L}_{\mathrm{KL}}
=
\mathbb{E}_{k\in\mathcal{S}}
\left[
\frac{1}{G}
\sum_{g=1}^{G}
\sum_{m\in\{\mathrm{bb},\mathrm{lat}\}}
\frac{1}{2(\sigma_{\tau_k}^{m})^2}
\left\|
\bmu_{\theta}^{m}\!\left(\bx_{\tau_k}^{(g)},\tau_k\right)
-
\bmu_{\theta_{\mathrm{ref}}}^{m}\!\left(\bx_{\tau_k}^{(g)},\tau_k\right)
\right\|^2
\right].
\end{equation}
The final GRPO baseline objective is
\begin{equation}
\mathcal{L}_{\mathrm{GRPO}}
=
\mathcal{L}_{\mathrm{policy}}
+
\beta_{\mathrm{kl}}\mathcal{L}_{\mathrm{KL}} .
\end{equation}

\paragraph{Engineering details.}
In the real implementation, we maintain two frozen network copies in addition to the online policy $\theta$. The \emph{reference policy} $\theta_{\mathrm{ref}}$ is used in the KL regularizer $\mathcal{L}_{\mathrm{KL}}$ and is initialized from the pretrained weights, then kept fixed throughout training. The \emph{behavior policy} $\theta_{\mathrm{old}}$ is used to evaluate the cached rollout log-probabilities $\log\pi_{\theta_{\mathrm{old}}}^m$ and the resulting importance ratios $\rho_k^{(g,m)}$. It is also initialized from the pretrained weights, but is re-synchronized with the online policy, $\theta_{\mathrm{old}}\leftarrow\theta$, every $N_{\mathrm{old}}=5$ optimizer steps.

Keeping $\theta_{\mathrm{old}}$ close to the online policy limits rollout staleness and helps the clipped surrogate remain a local policy update, while the fixed reference policy provides an anchor that discourages drift away from the pretrained model. In our GRPO experiments, we use $\beta_{\mathrm{kl}}=0.005$ and a learning rate of $3\times 10^{-6}$. This baseline provides a direct trajectory-level group-relative RL comparison to DGPO, but requires storing the 400-step rollout trajectory and evaluating old/new transition probabilities at selected denoising steps. These memory and compute costs are precisely what the trajectory-free DGPO update avoids.

\end{document}